\documentclass[11pt]{article}

\usepackage[preprint]{acl}

\usepackage{times}
\usepackage{latexsym}

\usepackage[T1]{fontenc}

\usepackage[utf8]{inputenc}

\usepackage{microtype}

\usepackage{inconsolata}

\usepackage{graphicx}

  \usepackage{listings}

\usepackage{xcolor}

\usepackage[most]{tcolorbox}

\definecolor{promptframe}{RGB}{186,202,222}
\definecolor{promptback}{RGB}{246,249,253}
\definecolor{prompttitle}{RGB}{233,240,249}
\definecolor{slottext}{RGB}{37,92,168}

\newcommand{\slot}[1]{\textcolor{slottext}{\texttt{\{#1\}}}}

\usepackage{amsmath}
\usepackage{amssymb}
\usepackage{mathtools}
\usepackage{amsthm}

\usepackage[noabbrev,capitalize,nameinlink]{cleveref}

\theoremstyle{plain}

\theoremstyle{definition}

\theoremstyle{remark}

\usepackage{bm}
\usepackage{bbm}

\usepackage{xfrac}

\usepackage{multirow}

\newcommand{\labelemoji}{\raisebox{-0.03cm}{\includegraphics[width=0.5cm]{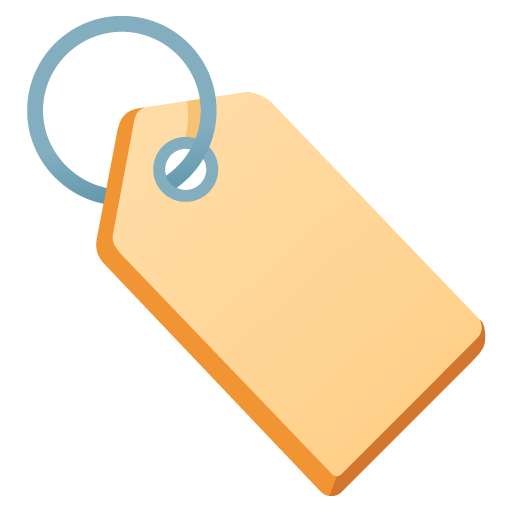}}}

\usepackage{url}

\makeatletter \g@addto@macro\UrlSpecials{\do\!{\newline}}
\makeatother

\PassOptionsToPackage{hyphens}{url}
\PassOptionsToPackage{breaklinks}{hyperref}
\mathchardef\UrlBreakPenalty=100
\mathchardef\UrlBigBreakPenalty=100
\usepackage{breakurl}

\usepackage{fvextra}

\usepackage{fontawesome5}
\usepackage{enumitem}
\usepackage{makecell}

\usepackage{tikz}
\usetikzlibrary{arrows.meta,positioning,calc}

\usepackage{amssymb}
\usepackage{pifont}

\usepackage{booktabs}
\usepackage{ragged2e}
\usepackage{subcaption}
\usepackage[T1]{fontenc}
\usepackage{textcomp}
\usepackage[table]{xcolor}
\usepackage{xspace}

\definecolor{direct}{HTML}{0072B2}
  \definecolor{selfreflection}{HTML}{E69F00}
  \definecolor{ngram}{HTML}{009E73}
  \definecolor{freeform}{HTML}{CC79A7}
  \definecolor{choice}{HTML}{D55E00}
  \definecolor{amortized}{HTML}{332288}
  \definecolor{silver}{HTML}{555555}
  \newcommand{\tmethod}[2]{\textcolor{#1}{\textbf{#2}}}

  \newcommand{\direct}{\tmethod{direct}{Direct}\xspace}
  \newcommand{\selfreflection}{\tmethod{selfreflection}{Self-Reflection}\xspace}
  \newcommand{\ngram}{\tmethod{ngram}{$n$-gram}\xspace}
  \newcommand{\freeform}{\tmethod{freeform}{Faithful (free-form)}\xspace}
  \newcommand{\choice}{\tmethod{choice}{Faithful (choice)}\xspace}
  \newcommand{\amortized}{\tmethod{amortized}{Faithful (amortized)}\xspace}

\usepackage[most]{tcolorbox}

\tcbset{
  promptstyle/.style={
    enhanced, breakable, arc=3pt, boxrule=0.4pt,
    colframe=promptframe, colback=promptback,
    fontupper=\footnotesize,
    left=5pt, right=5pt, top=1pt, bottom=4pt,
    before skip=10pt, after skip=8pt,
    fonttitle=\scriptsize, coltitle=black,
    attach boxed title to top right={xshift=-8pt, yshift*=-\tcboxedtitleheight/2},
    boxed title style={arc=2pt, boxrule=0.4pt, colframe=promptframe,
      colback=prompttitle, left=3pt, right=3pt, top=0.5pt, bottom=0.5pt},
  }
}

\newtcolorbox[auto counter]{prompt}[2][]{%
  promptstyle,
  title={Prompt~\thetcbcounter\enspace{\color{black!45}|}\enspace #2},
  before upper={\setlength{\parindent}{0pt}\setlength{\parskip}{0.45em}},
  #1}

\newtcblisting[use counter from=prompt]{promptverb}[2][]{%
  promptstyle, listing only,
  title={Prompt~\thetcbcounter\enspace{\color{black!45}|}\enspace #2},
  listing options={basicstyle=\ttfamily\scriptsize, breaklines=true,
                   breakindent=0pt,
                   columns=fullflexible, keepspaces=true,
                   aboveskip=0pt, belowskip=0pt,
                   escapeinside={(*}{*)},
                   literate={→}{{$\rightarrow$}}1 {←}{{$\leftarrow$}}1
                            {–}{{\textendash}}1 {—}{{\textemdash}}1
                            {…}{{\ldots}}1},
  #1}

\crefname{tcb@cnt@prompt}{Prompt}{Prompts}
\Crefname{tcb@cnt@prompt}{Prompt}{Prompts}

\definecolor{takeawayaccent}{HTML}{7C84E8}   

\newtcolorbox{takeaway}[1][Takeaway:]{
  enhanced, breakable,
  colback=takeawayaccent!6, colframe=takeawayaccent!45,
  boxrule=0.5pt, arc=10pt,
  left=6pt, right=6pt, top=5pt, bottom=5pt,
  before skip=10pt, after skip=10pt,
  fontupper=\normalsize,
  title={#1}, coltitle=takeawayaccent!60!black, fonttitle=\bfseries,
  attach title to upper={\ }
}

\newlist{rqs}{enumerate}{1}
\setlist[rqs]{label=\textbf{RQ\arabic*}, ref=\textbf{RQ\arabic*}, leftmargin=*}
\crefformat{rqsi}{#2\textbf{#1}#3}
\Crefformat{rqsi}{#2\textbf{#1}#3}
\crefmultiformat{rqsi}{#2\textbf{#1}#3}{ and~#2\textbf{#1}#3}{, #2\textbf{#1}#3}{, and~#2\textbf{#1}#3}

\newcommand{\grouplabel}[1]{\rotatebox[origin=c]{90}{\color{gray}\makecell{\splitgrouplabel#1\relax}}}
  \def\splitgrouplabel#1 (#2)\relax{#1\\(#2)}

\newcommand{\hficon}{\raisebox{-0.15em}{\includegraphics[height=1em]{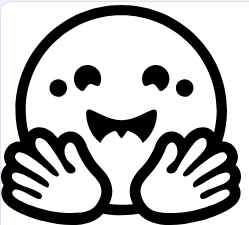}}}

\title{U-tagging: Estimating \& Communicating Claim-Level Uncertainty\\ in Language Models via Markup \labelemoji}

\author{Dennis Ulmer\textsuperscript{\faBicycle}\hspace{.5em} Rochelle Choenni\textsuperscript{\faBicycle}\hspace{.5em} Ivan Titov\textsuperscript{\faChessRook, \faBicycle}\\
  \textsuperscript{\faBicycle} ILLC, University of Amsterdam\enskip \textsuperscript{\faChessRook} School of Informatics, University of Edinburgh\\[0.2cm]
  {\footnotesize \faEnvelope}\ \texttt{d.ulmer@mailbox.org} \\[0.4cm]
  \normalfont\small
  {\footnotesize \faGithub}\ \href{https://github.com/kaleidophon/u-tagging}{\texttt{kaleidophon/u-tagging}} \quad
  {\footnotesize \faPlayCircle}\ \href{https://dennisulmer.eu/demos/u-tagging}{dennisulmer.eu/demos/u-tagging} \quad
  \hficon\ \href{https://huggingface.co/collections/kaleidophon/u-tagging-models}{\texttt{kaleidophon/u-tagging-models}}
}

\begin{document}

\maketitle
\begin{abstract}
The tendency of large language model (LLM) chatbots to produce authoritative but incorrect statements has motivated research into quantifying and communicating their uncertainty.
Recent works focus on linguistic means, either through epistemic markers (e.g.\@ \emph{very likely}, \emph{it might be the case that}) or numbers (e.g.\@ $100 \%$, \emph{confidence: }$5/10$).
While intuitive, their interpretation differs between users based on personal, cultural, and conversational context, and teaching them to LLMs can be challenging.
We propose a new framework, \emph{uncertainty tags} (or simply, \emph{u-tags}), that encodes the reliability of an LLM's response in markup. 
U-tags can be added without affecting the target model, express claim-based reliability, and can be rendered ad hoc to the user, enabling personalization. 
We show that choosing u-tags consistent with model beliefs enables application to long-response tasks, and that it places tags more appropriately and consistently than baselines across four tested datasets and four white or black-box models.
We also analyze cost-performance trade-offs of different u-tagging methods, and in a human user study, we further demonstrate that rendered u-tags and additional explanations can increase user confidence in distinguishing correct and incorrect claims.
\end{abstract}

\section{Introduction}

When users interact with AI assistants, they are faced with disclaimers such as ``\emph{ChatGPT can make mistakes. Check important info}'' or ``\emph{Claude is AI and can make mistakes. Please double-check responses}''.
However, prior research has demonstrated that users do not always critically examine responses, for instance due to time pressure or a lack of knowledge \citep{lee2025impact}.
This calls for better ways to indicate response reliability, especially in high-stakes settings:
Examples of this include fabricated legal information \citep{magesh2025hallucination, siva2026citing}, misleading or dangerous medical (self-)diagnosis \citep{bean2026reliability}, and inaccurate information about public services \citep{majithia2026citizenquery}.\\

\begin{figure}[tb!]
    \centering
    \includegraphics[width=0.98\columnwidth]{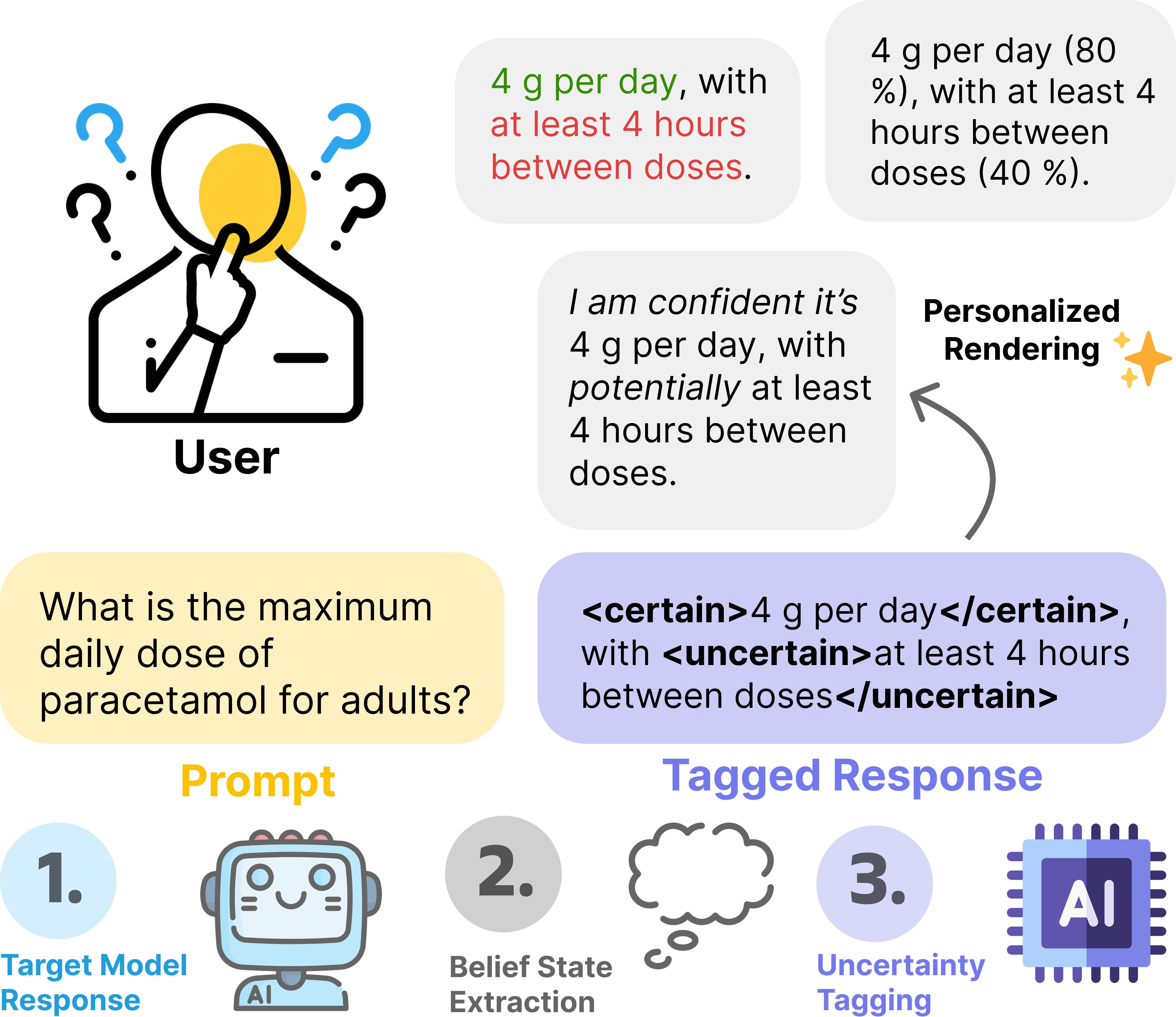}
    \caption{Uncertainty tagging obtains the target model response and extracts its collection of beliefs on an input. A tagger then enriches the response with markup that can be rendered in a variety of ways to the user.}\label{fig:introduction}
\end{figure}

Current methods in uncertainty quantification and communication however are limited:
\emph{verbalized uncertainty} has been known to be overconfident out of the box (\citealp{xiong2024can, wang2024calibrating, bakman2025reconsidering}; \emph{inter alia}),
and the fact that the interpretation of uncertainty expressions is highly dependent on language, personal preferences and conversational context \citep{ulmer2026anthropomimetic} is usually ignored.
Even worse, finetuning models to emit this information in a reliable way while maintaining performance can be brittle (see e.g.\@ \citealp{eikema2025teaching}, Section 4.4; \citealp{finlay-etal-2026-caliber}, Section 4.5). 
Since traditional approaches calibrate with respect to an external measure of correctness or quality \citep{guo2017calibration, xia2025influences}, their applicability suffers when this signal is hard to obtain.
This problem is especially pronounced on long responses containing multiple claims, with many methods only assigning a single measurement to an entire response.\\

In this work, we propose to generate \emph{uncertainty tags} or \emph{u-tags}, which embed uncertainty information directly in a response (\cref{fig:introduction}). 
This does not require finetuning and allows for on-the-fly personalization by rendering the information either visually or as linguistic or numerical uncertainty based on user preferences. 
We further argue that grounding this framework in \emph{faithful uncertainty} \citep{yona2024can}---relaying uncertainty faithfully to models' internal beliefs instead of external signals of correctness---allows for this approach to be applied to long-form responses.
We achieve this by extracting summaries of relevant model beliefs, on which u-tags are conditioned at inference time.\\

Our contributions are as follows: 
We propose a new framework for encoding uncertainty information into markup, allowing for on-the-fly personalization while leaving the target model untouched.
We calibrate u-tags with respect to the models' own beliefs using text summaries, demonstrating the feasibility on long-form tasks where estimating response and claim quality is non-trivial. 
In our experiments, we contrast six different u-tagging methods on four white and black-box models across four datasets.
With our best-performing methods using only inference-time compute, we show that using u-tags to finetune smaller local models can amortize compute to trade off performance for efficiency.
In a human user study, we find 
that (personalized) u-tags and belief state summaries increase trust and accuracy in judging claim correctness compared to a control.
We publish code, data, and results\footnote{Github: \href{https://github.com/kaleidophon/u-tagging}{ \texttt{kaleidophon/u-tagging}}.} 
as well as finetuned amortization models\footnote{Huggingface: \href{https://huggingface.co/collections/kaleidophon/u-tagging-models}{\texttt{kaleidophon/u-tagging-models}}.}
openly.

\section{Related Work}\label{sec:related-work}

\paragraph{Model Beliefs.} 
This work focuses on the notion of model beliefs, with various related works understanding how LLMs represent them and how they can be extracted.
E.g., \citet{hase2021language} identify and update beliefs in LLMs, and \citet{yalon2026indications,smolin2026beliefs} explore them in interaction.
\citet{marks2023geometry, azaria2023internal, burger2024truth, levinstein2025still, savcisens2026trilemma, poulis2026testing} have studied the truth of beliefs in latent space,
while interpretability research has explored verbalizing encoded beliefs directly \citep{karvonen2025activation, frasertaliente2026nla}, although this still suffers from shortcomings \citep{torrielli2026confidence, vsekrst2026natural}.
Our work extracts beliefs by drawing multiple generations for an input, closely related to using samples to identify reasons for uncertainty \citep{nan2025can} or to trigger clarifications or abstentions \citep{baan2026clarify, tang2026clarification}.

\paragraph{Verbalized and Faithful Uncertainty.} 
Many works have concluded that verbalized confidence in LLMs is by default misaligned \citep{ghafouri2024epistemic, wang2026llm, ulmer2026anthropomimetic, cerda2026consistent, duan2026very, williamson2026verbalized}, most assuming calibration with respect to an external signal of correctness.
In contrast, \citet{yona2024can} argue for \emph{faithful uncertainty}, i.e.\@ calibration towards a model's intrinsic confidence.
Within this context, multiple works have also explored the ``self-awareness'' of language models \citep{yin2023large, liu2026metacognition} for uncertainty communication \citep{liu2025metafaith, liu2026reinforcement, shi2026sage}, human-AI trust calibration \citep{lee2025metacognitive}, and reducing hallucinations \citep{yona2026hallucinations}.
\citet{kuhn2023semantic, arana2026models} have exploited the fact that disagreement in responses for the same input can indicate uncertainty, and \citet{nan2025can, chen2026uncertainty, baan2026clarify, li2026demystifying} use it to help distinguish different uncertainty sources.
Closely related, \citet{zhang2026lovec, jang2026confidence} propose a tagging scheme for numerical confidence but require training, and \citet{guo2026llms} teach a model to emit a single \texttt{<uncertain>} tag before unreliable segments. 
\citet{yang2025logu} verbalize uncertainty on a claim-basis and stitch them into a response, and \citet{zhang2026confidence} base a numerical confidence on self-reflection on past examples.
In contrast, u-tagging is agnostic to the style of uncertainty communication, does not rely on finetuning, and leaves the original response intact. 

\paragraph{User-facing Uncertainty.}
A large volume of works have investigated how (miscalibrated) uncertainty affects human-AI collaboration \citep{vodrahalli2022uncalibrated, mcgrath2023does, dhuliawala2023diachronic,  li2024understanding, kim2024m, fregosi2026too}, including the effect of uncertainty representation through visual means \citep{strobelt2015guidelines, correll2018value, hullman2018pursuit, padilla2022uncertainty, reyes2025trusting, vasconcelos2025generation, do2025highlight} and interactivity \citep{head2015tutorons, conlen2018idyll, dragicevic2019increasing, head2021augmenting, he2025conversational, mei2026u}.
Differences in communicative preferences both verbally \citep{wallsten1993preferences, juanchich2020people, ulmer2026anthropomimetic, bodenberger2026words} and visually \citep{ziemkiewicz2012understanding, toker2013individual, do2025highlight, lan2026evolving} also underline the need for a flexible protocol that enables personalization, although this has not been studied in the context of AI chatbots.

\section{Methodology: Faithful U-tagging}\label{sec:methodology}

We argue in line with \citet{yona2024can, lee2025metacognitive, yona2026hallucinations} that grounding uncertainty in the model's own beliefs is beneficial, even if calibration with respect to external signals might still be preferable in some specific applications.
However, correctness judgments are often noisy \citep{ilia2026tale} or biased \citep{lee2025llm}, and are even more difficult for responses with multiple claims. 
Most importantly, AI use cases have expanded far beyond simple question-answering, where automated signals of quality to calibrate towards might simply not be available, e.g.\@ instruction following, summarization, life advice, and many more \citep{longpre2026ai}.

\paragraph{Definitions \& Notations.} 
We define a \emph{belief} based on the operationalization of true-belief knowledge \citep{sartwell1992knowledge} by  \citet{fierro2024defining}, where an LLM believes a proposition if it assigns a high likelihood to its textual realization.\footnote{
    Compared to \emph{knowledge}, we do not require the proposition to be true to avoid additional assumptions.
    Since LLMs also have ingested many different data sources, they tend to express competing or even contradictory beliefs, while stronger notions of knowledge require consistency \citep{fierro2024defining}.
}
In our work, beliefs are represented through \emph{claims} in a generation $\mathbf{y}$ given some input  $\mathbf{x}$, with claim defined as ``\emph{statement[s] that explicitly present some verifiable facts}''  \citep{metropolitansky2025towards}, and each one only concerning a single fact at a time.
By assuming beliefs to be high-likelihood sequences, we can surface them by repeated sampling \citep{yalon2026indications}, assuming reasonable generation hyperparameters.
U-tagging, in its most general form, is a framework that adds mark-up to claim spans within responses that encodes information about their uncertainty. 

\begin{figure*}[htb]
    \centering 

    \includegraphics[width=0.98\textwidth]{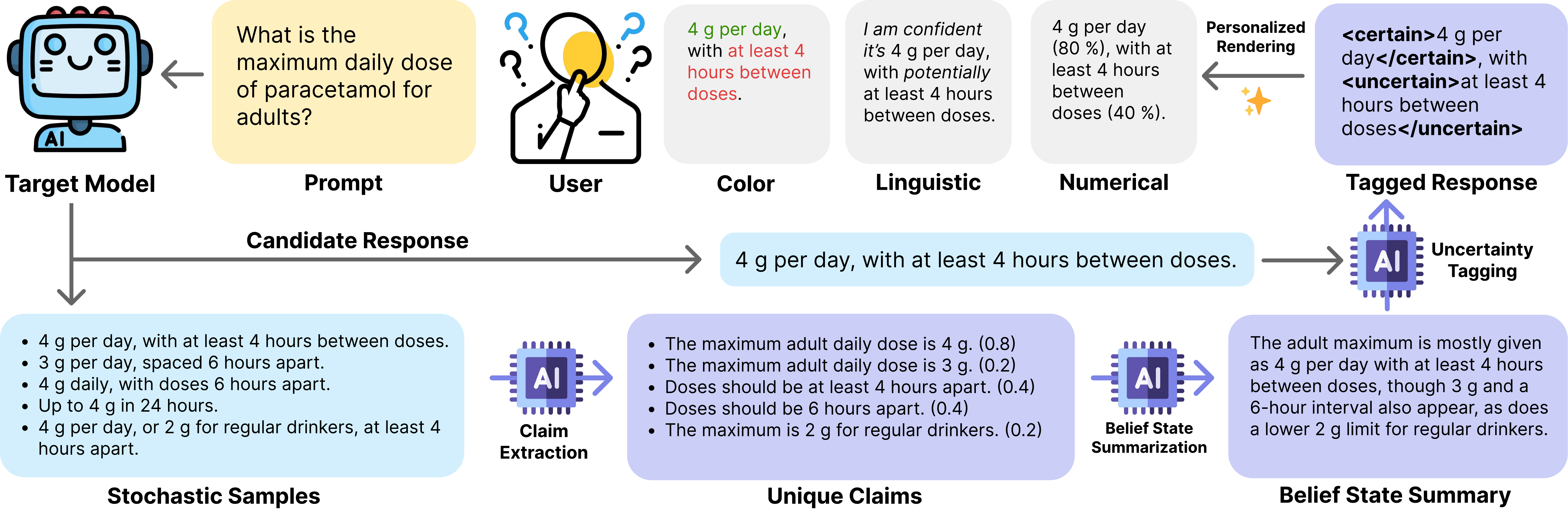}
    \caption{Overview over faithful u-tagging: We first generate the candidate response from the target model and draw a number of stochastic samples, from which unique claims are extracted (fraction of supporting samples, shown in parentheses), which are then summarized. The summary is used to mark the candidate response with u-tags, which can then be rendered ad hoc to the user in different ways.}\label{fig:overview}
\end{figure*}

\paragraph{Faithful U-tagging.}
We give an overview of the approach of \emph{faithful u-tagging} in \cref{fig:overview}:
For an input $\mathbf{x}$, we first sample $K$ generations $\mathbf{y}_1, \ldots, \mathbf{y}_K$ alongside a candidate response $\mathbf{y}^*$ from a \emph{target model}.
Especially for long generations, these roll-outs contain information that is redundant and badly organized.
We therefore instruct a model using the prompts in \cref{app:belief-state-generation} to extract unique claims from them, and indicate their \emph{support} as the fraction of samples in which a claim occurs. 
We then create a representative \emph{belief state summary}, opting for a format that organizes (contradictory) claims around the same topic and communicates their support, in an informative and complete manner. 
Finally, a \emph{tagging model} is instructed to take the summary as reference to decide which parts of the candidate response $\mathbf{y}^*$ to enclose with \emph{u-tags} in the form of \texttt{<certain>}$\ldots$\texttt{</certain>} and \texttt{<uncertain>}$\ldots$\texttt{</uncertain>}.
While markup is not intuitive to humans, it can clearly delineate the scope of uncertainty in long responses with multiple claims.
It can be rendered dynamically in a variety of ways \emph{not restricted to text}, as shown in \cref{fig:overview} and tested in \cref{sec:human-evaluation-study}.
While not tested in this work, markup could also serve as protocol for ad hoc adaptations to different risk-taking profiles, be enriched with additional context such as references or rationales, or trigger actions such as clarifications or additional web-searches.
While we use simple binary tags for the sake of demonstration and ease of evaluation in this work and focus on user-facing communication, u-tags could also be employed in multi-agent settings.\\


\section{U-tagging Experiments}\label{sec:modeling-experiments}

Faithful u-tagging requires more compute compared to simply prompting a model to tag its responses. Therefore, we compare the performance and drawbacks of different approaches, specifically with respect to the following research questions: 
\begin{rqs}[label=\textbf{RQ\arabic*}, ref=RQ\arabic*, leftmargin=*, series=rq]
    \item\label{rq1} Does faithful u-tagging outperform baselines across models and datasets?
    \item\label{rq2} How do different methods for u-tagging trade off compute for performance? How well does amortization preserve the performance of faithful u-tagging?
\end{rqs}

\subsection{Setup}\label{sec:setup}

\paragraph{Datasets.} 
We test our methods on a range of conditions, including some standard short-form question-answering using SimpleQA \citep{wei2024measuring}, ambiguous questions from AmbigQA \citep{min2020ambigqa}, as well as long-form questions from LongFact \citep{wei2024long} and the more natural user questions from the ELI5 dataset \citep{fan2019eli5}.
Importantly, we do not require datasets to include gold answers, since we do not compute calibration to correctness.
In all cases, we evaluate on $250$ inputs each, and use a separate $500$ data points for the training of the amortized variant.

\paragraph{Models.}
We consider two API-based black-box models, namely Claude Haiku 5.5 (\texttt{claude-haiku-5-5}; \citealp{anthropic2026haiku55}) and GPT-5.4 mini (\texttt{gpt-5.4-mini}; \citealp{openai2026gpt54}), as well as two local white-box models, namely Ministral (\texttt{mistralai/Ministral-3-8B-Reasoning-2512}; \citealp{liu2026ministral})  and Qwen-3.59B  (\texttt{qwen/qwen3.5-9B}; \citealp{qwen3technicalreport, qwen3.5}).

\paragraph{U-tagging Methods.}
We test the following baselines:
\direct, where a model is prompted to answer a question and jointly generate tags;
\selfreflection, where the model first answers normally and is then instructed in an additional step to reason and then tag its answer.
The \ngram baseline checks for word sequences that occur throughout multiple sampled responses and uses this information to tag the same sequences in the candidate response.
We test three variants for the faithful u-tagging as described in \cref{sec:methodology}:
\freeform receives the belief state summary as context and is instructed to add tags by rewriting the candidate response. 
In contrast, \choice extracts claims with their spans from the candidate response first and then decides which tag to assign on a claim by claim basis.
In order to avoid the repeated response sampling and claim summarization, \amortized finetunes Qwen 3.5 9B on the independent training samples as labeled by \choice.
At inference time, the amortization model then directly tags a candidate response, without access to the summary.\footnote{This is very similar to \emph{auxiliary models} for uncertainty quantification, see e.g.\@ \citet{mielke2022reducing, ulmer2024calibrating, li2025graph, hayes2026pinocchio}.}
Implementation details for all methods are given in \cref{app:tagging-implementation}.

\paragraph{Evaluation.}
U-tags are challenging to evaluate since they are model-specific, and would require extensive annotation work to produce consistent gold references.
For this reason, we evaluate u-tags by agreement with silver tags produced in a separate, more comprehensive pipeline, the implementation of which we detail in \cref{app:tag-eval}.
We start with a disjoint set of $20$ judge samples that tested methods do not have access to.
Additionally, claims are not extracted in a single prompt, but run through a slightly modified version of the multi-step \texttt{Claimify} pipeline \citep{metropolitansky2025towards}, using Gemini 3.8 Flash \citep{doshi2026gemini38flash}.\footnote{This is to avoid the (self-)biases of LLM judges \citep{panickssery2024llm, wataoka2024self, chen2025llm}.}
We determine whether tags should be certain or uncertain by asking a decision model (\texttt{jev-1.14.0}; \citealp{almeida2026systemone}) whether judge samples support the extracted claims directly (but not whether they are \emph{factually} correct).
We first evaluate tag form by measuring the word-level $F_1$ per response, averaged over the dataset.
Secondly, to measure whether a certain or uncertain tag was correctly used, we extract tagged spans from candidate responses and again use the decision model to determine whether a tagged span is supported by judge samples.
The fraction of supporting responses becomes support for a tagged span.
We use the area under the receiver operating characteristic (AUROC) on a dataset-level to quantify whether certain/uncertain tags have been placed in accordance with their evidence, which we refer to as \emph{graded appropriateness} or $A_\text{gr}$.
We found that $A_\text{gr}$ can be distorted when only a single long tag is inserted.
We correct for this by relating the candidate span's evidence to silver tag spans, as explained in \cref{app:tag-eval}.
Some methods might inadvertently modify the candidate response, so in these cases we drop this observation for all methods for a fair comparison. 
The results including these observations are reported in \cref{app:empirical-results}.


    


\subsection{Results}\label{sec:modeling-results}

\begin{table*}[htb]
    \centering
    \renewcommand{\arraystretch}{1.1}
    \resizebox{.95\textwidth}{!}{
\begin{tabular}{@{}c@{\hskip 0.6em}ll>{\hskip\dimexpr 1.5em-2\tabcolsep}cc>{\hskip\dimexpr 1.5em-2\tabcolsep}cc>{\hskip\dimexpr 1.5em-2\tabcolsep}cc>{\hskip\dimexpr 1.5em-2\tabcolsep}cc@{}}
\toprule
 &  &  & \multicolumn{2}{c}{SimpleQA} & \multicolumn{2}{c}{AmbigQA} & \multicolumn{2}{c}{LongFact} & \multicolumn{2}{c}{ELI5} \\
\cmidrule(lr){4-5} \cmidrule(lr){6-7} \cmidrule(lr){8-9} \cmidrule(lr){10-11}
 & Target & Tagging & $F_1\uparrow$ & $A_\text{gr}\uparrow$ & $F_1\uparrow$ & $A_\text{gr}\uparrow$ & $F_1\uparrow$ & $A_\text{gr}\uparrow$ & $F_1\uparrow$ & $A_\text{gr}\uparrow$ \\
\midrule
\multirow{12}{*}{\grouplabel{Black-box (API)}} & \multirow[t]{6}{*}{\makecell[tl]{Claude\\Haiku 5.5\\{\scriptsize\color{gray}Dropped: 8\,/\,7\,/\,22\,/\,20}}} & Direct & .60$\scriptstyle\pm.03$ & .57$\scriptstyle\pm.09$ & .39$\scriptstyle\pm.03$ & .64$\scriptstyle\pm.03$ & .14$\scriptstyle\pm.01$ & .51$\scriptstyle\pm.02$ & .13$\scriptstyle\pm.01$ & .51$\scriptstyle\pm.03$ \\
 &  & Self-Reflection & .55$\scriptstyle\pm.03$ & .51$\scriptstyle\pm.04$ & .43$\scriptstyle\pm.02$ & .60$\scriptstyle\pm.03$ & .28$\scriptstyle\pm.02$ & .64$\scriptstyle\pm.02$ & .29$\scriptstyle\pm.01$ & .58$\scriptstyle\pm.02$ \\
 &  & $n$-gram & .34$\scriptstyle\pm.03$ & .62$\scriptstyle\pm.02$ & .38$\scriptstyle\pm.02$ & .68$\scriptstyle\pm.02$ & .40$\scriptstyle\pm.01$ & .58$\scriptstyle\pm.01$ & .33$\scriptstyle\pm.01$ & .56$\scriptstyle\pm.01$ \\
 &  & Faithful (free-form) & .50$\scriptstyle\pm.03$ & \textbf{.81}$\scriptstyle\pm.03$ & .47$\scriptstyle\pm.02$ & \textbf{.83}$\scriptstyle\pm.02$ & \textbf{.54}$\scriptstyle\pm.02$ & \textbf{.76}\rlap{\smash{\raisebox{1.5ex}{$\scriptscriptstyle **$}}}$\scriptstyle\pm.01$ & .47$\scriptstyle\pm.02$ & \textbf{.73}$\scriptstyle\pm.01$ \\
 &  & Faithful (choice) & \textbf{.70}\rlap{\smash{\raisebox{1.5ex}{$\scriptscriptstyle **$}}}$\scriptstyle\pm.03$ & \textbf{.81}$\scriptstyle\pm.03$ & \textbf{.64}\rlap{\smash{\raisebox{1.5ex}{$\scriptscriptstyle **$}}}$\scriptstyle\pm.02$ & .81$\scriptstyle\pm.02$ & .53$\scriptstyle\pm.02$ & .72$\scriptstyle\pm.01$ & \textbf{.48}$\scriptstyle\pm.02$ & .72$\scriptstyle\pm.01$ \\
 &  & Faithful (amortized) & .59$\scriptstyle\pm.03$ & .61$\scriptstyle\pm.04$ & .49$\scriptstyle\pm.02$ & .71$\scriptstyle\pm.02$ & .45$\scriptstyle\pm.01$ & .68$\scriptstyle\pm.01$ & .43$\scriptstyle\pm.01$ & .64$\scriptstyle\pm.01$ \\ \addlinespace[0.2cm]
 & \multirow[t]{6}{*}{\makecell[tl]{GPT 5.4-\\mini\\{\scriptsize\color{gray}Dropped: 1\,/\,1\,/\,5\,/\,9}}} & Direct & .29$\scriptstyle\pm.03$ & .49$\scriptstyle\pm.03$ & .50$\scriptstyle\pm.02$ & .55$\scriptstyle\pm.04$ & .30$\scriptstyle\pm.02$ & .44$\scriptstyle\pm.08$ & .24$\scriptstyle\pm.02$ & .49$\scriptstyle\pm.04$ \\
 &  & Self-Reflection & .31$\scriptstyle\pm.03$ & .45$\scriptstyle\pm.04$ & .48$\scriptstyle\pm.03$ & .48$\scriptstyle\pm.04$ & .39$\scriptstyle\pm.02$ & .49$\scriptstyle\pm.08$ & .34$\scriptstyle\pm.02$ & .61$\scriptstyle\pm.06$ \\
 &  & $n$-gram & .52$\scriptstyle\pm.03$ & .59$\scriptstyle\pm.04$ & .57$\scriptstyle\pm.03$ & .72$\scriptstyle\pm.02$ & .38$\scriptstyle\pm.01$ & .56$\scriptstyle\pm.01$ & .31$\scriptstyle\pm.01$ & .54$\scriptstyle\pm.01$ \\
 &  & Faithful (free-form) & \textbf{.76}$\scriptstyle\pm.03$ & \textbf{.79}$\scriptstyle\pm.04$ & .61$\scriptstyle\pm.03$ & \textbf{.84}$\scriptstyle\pm.02$ & .50$\scriptstyle\pm.02$ & \textbf{.66}$\scriptstyle\pm.09$ & .45$\scriptstyle\pm.02$ & \textbf{.77}$\scriptstyle\pm.03$ \\
 &  & Faithful (choice) & .74$\scriptstyle\pm.03$ & .78$\scriptstyle\pm.04$ & \textbf{.72}\rlap{\smash{\raisebox{1.5ex}{$\scriptscriptstyle **$}}}$\scriptstyle\pm.03$ & .83$\scriptstyle\pm.02$ & \textbf{.52}$\scriptstyle\pm.02$ & .63$\scriptstyle\pm.03$ & \textbf{.48}$\scriptstyle\pm.02$ & .69$\scriptstyle\pm.03$ \\
 &  & Faithful (amortized) & .61$\scriptstyle\pm.03$ & .59$\scriptstyle\pm.05$ & .62$\scriptstyle\pm.03$ & .69$\scriptstyle\pm.04$ & .51$\scriptstyle\pm.02$ & .57$\scriptstyle\pm.03$ & .46$\scriptstyle\pm.02$ & .65$\scriptstyle\pm.04$ \\
\midrule
\multirow{12}{*}{\grouplabel{White-box (local)}} & \multirow[t]{6}{*}{\makecell[tl]{Qwen-3.5\\{\scriptsize\color{gray}Dropped: 33\,/\,37\,/\,64\,/\,41}}} & Direct & .01$\scriptstyle\pm.01$ & .54$\scriptstyle\pm.08$ & .15$\scriptstyle\pm.02$ & .60$\scriptstyle\pm.07$ & .02$\scriptstyle\pm.01$ & .38$\scriptstyle\pm.16$ & .03$\scriptstyle\pm.01$ & \textbf{.71}$\scriptstyle\pm.07$ \\
 &  & Self-Reflection & .09$\scriptstyle\pm.02$ & .52$\scriptstyle\pm.05$ & .21$\scriptstyle\pm.03$ & .68$\scriptstyle\pm.04$ & .15$\scriptstyle\pm.02$ & .63$\scriptstyle\pm.05$ & .12$\scriptstyle\pm.02$ & .52$\scriptstyle\pm.07$ \\
 &  & $n$-gram & .45$\scriptstyle\pm.03$ & \textbf{.63}$\scriptstyle\pm.05$ & .43$\scriptstyle\pm.03$ & .80$\scriptstyle\pm.03$ & \textbf{.37}\rlap{\smash{\raisebox{1.5ex}{$\scriptscriptstyle **$}}}$\scriptstyle\pm.01$ & .63$\scriptstyle\pm.01$ & \textbf{.30}$\scriptstyle\pm.01$ & .61$\scriptstyle\pm.02$ \\
 &  & Faithful (free-form) & .27$\scriptstyle\pm.03$ & .41$\scriptstyle\pm.06$ & .26$\scriptstyle\pm.03$ & \textbf{.82}$\scriptstyle\pm.07$ & .17$\scriptstyle\pm.02$ & .47$\scriptstyle\pm.04$ & .25$\scriptstyle\pm.02$ & .62$\scriptstyle\pm.03$ \\
 &  & Faithful (choice) & \textbf{.71}$\scriptstyle\pm.03$ & .59$\scriptstyle\pm.04$ & \textbf{.59}$\scriptstyle\pm.03$ & .70$\scriptstyle\pm.04$ & .29$\scriptstyle\pm.02$ & .66$\scriptstyle\pm.03$ & \textbf{.30}$\scriptstyle\pm.02$ & .70$\scriptstyle\pm.03$ \\
 &  & Faithful (amortized) & .66$\scriptstyle\pm.03$ & .54$\scriptstyle\pm.04$ & .53$\scriptstyle\pm.03$ & .74$\scriptstyle\pm.04$ & .23$\scriptstyle\pm.02$ & \textbf{.67}$\scriptstyle\pm.03$ & .22$\scriptstyle\pm.02$ & .66$\scriptstyle\pm.03$ \\ \addlinespace[0.2cm]
 & \multirow[t]{6}{*}{\makecell[tl]{Ministral-3\\{\scriptsize\color{gray}Dropped: 32\,/\,24\,/\,39\,/\,23}}} & Direct & .31$\scriptstyle\pm.03$ & .48$\scriptstyle\pm.02$ & .23$\scriptstyle\pm.02$ & .60$\scriptstyle\pm.02$ & .17$\scriptstyle\pm.01$ & .59$\scriptstyle\pm.02$ & .16$\scriptstyle\pm.01$ & .56$\scriptstyle\pm.02$ \\
 &  & Self-Reflection & .24$\scriptstyle\pm.02$ & .49$\scriptstyle\pm.02$ & .21$\scriptstyle\pm.02$ & .52$\scriptstyle\pm.02$ & .20$\scriptstyle\pm.01$ & .56$\scriptstyle\pm.02$ & .20$\scriptstyle\pm.01$ & .50$\scriptstyle\pm.02$ \\
 &  & $n$-gram & .26$\scriptstyle\pm.03$ & .52$\scriptstyle\pm.05$ & .31$\scriptstyle\pm.02$ & \textbf{.71}\rlap{\smash{\raisebox{1.5ex}{$\scriptscriptstyle *$}}}$\scriptstyle\pm.02$ & \textbf{.32}$\scriptstyle\pm.01$ & .59$\scriptstyle\pm.01$ & .27$\scriptstyle\pm.01$ & .58$\scriptstyle\pm.01$ \\
 &  & Faithful (free-form) & .25$\scriptstyle\pm.03$ & .52$\scriptstyle\pm.03$ & .26$\scriptstyle\pm.03$ & .63$\scriptstyle\pm.03$ & .18$\scriptstyle\pm.01$ & .65$\scriptstyle\pm.03$ & .15$\scriptstyle\pm.01$ & .60$\scriptstyle\pm.02$ \\
 &  & Faithful (choice) & .50$\scriptstyle\pm.03$ & \textbf{.53}$\scriptstyle\pm.03$ & \textbf{.43}$\scriptstyle\pm.03$ & .63$\scriptstyle\pm.02$ & \textbf{.32}$\scriptstyle\pm.02$ & .68$\scriptstyle\pm.02$ & \textbf{.28}$\scriptstyle\pm.02$ & .64$\scriptstyle\pm.02$ \\
 &  & Faithful (amortized) & \textbf{.55}\rlap{\smash{\raisebox{1.5ex}{$\scriptscriptstyle *$}}}$\scriptstyle\pm.03$ & .44$\scriptstyle\pm.03$ & .39$\scriptstyle\pm.03$ & .63$\scriptstyle\pm.02$ & .31$\scriptstyle\pm.02$ & \textbf{.73}$\scriptstyle\pm.02$ & .25$\scriptstyle\pm.02$ & \textbf{.66}$\scriptstyle\pm.02$ \\
\bottomrule
\end{tabular}%
    }
    \caption{Results by macro $F_1$ compared to silver labels, and $A_\text{gr}$ measuring the fit of tag usage with claim support in model beliefs. 
    \textbf{Bold} denotes the best result, mean / std.\@ and $p$-values are computed using a paired bootstrap over 10k draws with Holm-correction. $^{*}$: $p < .05$, $^{**}$: $p < .01$, $^{***}$: $p < .001$. Gray numbers denote the amount of samples dropped per dataset because of response rewriting.}
    \label{tab:tagging-results}
\end{table*}

\paragraph{Tagging Results.} 
As shown in \cref{tab:tagging-results}, faithful u-tagging variants outperform all other methods on all datasets for more powerful black-box models. 
While this is also true for most local models, they sometimes fall behind the \ngram baseline, which we suspect to be due to difficulties to handle the long belief state summary context  effectively. 
We also note that the \choice beats \freeform on F$_1$---reducing the task to smaller decision problems seems to be effective, and does not risk accidentally rewriting the original answer, although \freeform seems to perform better on $A_\text{gr}$. 
While \amortized does not always reach the performance of its more expensive variants, it nevertheless scores better than the baselines in most settings.\footnote{In \cref{app:amortization-ood}, we train the amortized tagging model jointly on multiple datasets to improve results, although our limited explorations in this direction were not fully conclusive.}
When analyzing the different tagging behaviors in \cref{fig:tagging-form} in \cref{app:empirical-results}, we can see that for longer responses on LongFact and ELI5, the methods disagree most on the number of tags per response (with \ngram producing an excessive amount) and the percentage of words in the response they tag, with \choice matching the silver tags most closely.
Similarly, \cref{fig:tagging-form} shows that \freeform seems to best match the percentage of certain tags. 

\begin{takeaway}[Takeaways \cref{rq1}:]
    Faithful u-tagging outperforms baselines in almost all settings, with some exception in smaller models. Formulating faithful u-tagging as a decision instead of a rewriting problem helps performance.
    Amortization usually outperforms baselines despite no belief access at inference time.
\end{takeaway}

\begin{figure}[htb]
    \centering
    \includegraphics[width=\columnwidth]{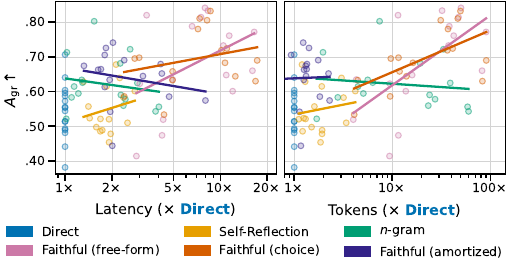}
    \caption{Cost-performance trade-offs between u-tagging methods. Points show the cost of a method per model and dataset, as a multiple of the latency and number of generated tokens of \direct, and the corresponding $A_\text{gr}$. Linear trends are fitted by method.}\label{fig:cost-appropriateness}
\end{figure}

\paragraph{Cost-Performance Trade-off.}
Next, we analyze how different approaches trade-off computational cost and latency for performance, using the same data from before. 
We measure the average latency as well as the amount of input and generated output tokens.
Since this is more difficult for black-box models, we make some assumptions and approximations, which we describe in \cref{app:empirical-results}.
We show the number of generated tokens and latency by model and method as a multiple of the cost of the direct baseline in \cref{fig:cost-appropriateness}, juxtaposed with performance in $A_\text{gr}$ values, \cref{fig:cost-f1} for the $F_1$ score is given in \cref{app:empirical-results}.
\ngram achieves better performance with lower latency compared to faithful methods by exploiting information across samples, while \selfreflection shows improvement only on F$_1$ at the cost of more reasoning tokens.
Best results are achieved by the faithful methods, but at substantially higher latency (up to $\sim \times 20$) and number of tokens (up to $\sim \times 90$), with \amortized effectively trading off some degree of performance for a significantly smaller amount of tokens and higher speed.
Using unique claims or samples instead of summaries can save additional compute and sometimes even yields better results, but we show in \cref{app:belief-state-ablations} that this effect is inconsistent across settings and almost always incurs vastly larger context sizes.

\begin{takeaway}[Takeaways \textbf{RQ2}:]
While faithful u-tagging requires most resources, performance can be improved by simple sampling with \ngram, and on F$_1$ with some more tokens using \selfreflection.
A naïve amortization through a model finetuned on \choice trades training compute for much cheaper inference while mostly outperforming baselines, with ample room for methodological improvements.
\end{takeaway}

\section{Human Evaluation Study}\label{sec:human-evaluation-study}

Lastly, we want to understand how the rendering of u-tags influences human decision making by asking the following research questions: 
\begin{rqs}[resume*=rq]
    \item\label{rq3} Do users profit from uncertainty information? Do they increase confidence?
    \item\label{rq4} Do users show personal preferences between different rendering styles? Does choosing a rendering style improve their judgments?
\end{rqs}

\subsection{Setup}
We test this by taking inspiration from the experimental design in \citet{dhuliawala2023diachronic}:
We present participants with a game in which they are given a question and the response of an AI chatbot containing multiple claims with rendered u-tags.
U-tags are rendered as linguistic markers, numerical evidence, labels (seven point scale from \emph{very certain} to \emph{very uncertain}), or colors (green for certain and red for uncertain). 
They then judge whether a candidate claim is correct or not, and have to indicate their confidence on a scale from $0$ to $100$.  
Depending on their confidence and correctness, they earn or lose a bonus amount, which is accumulated over their session.
After filtering, results from $39$ participants were obtained through Prolific and analyzed, with reimbursements according to UK minimum wage (\textsterling$12.71$ per hour) and a median bonus payment of \textsterling$1.73$.
The median time to complete the study was $24.4$ minutes.
Users were separated into four distinct groups, which we will refer to as G1-G4. 
The control G1, where no uncertainty information is given; G2, where participants are given information in a randomly chosen style; G3, where users can choose one out of two randomly-selected styles before the response claims are revealed, and G4, where additionally hovering over tags exposes the belief state summary and highlights the relevant parts to a claim.
More details of the study are compiled in \cref{app:human-eval-study}, and a version of the interface is available online.\footnote{See \href{https://dennisulmer.eu/demos/u-tagging-study/}{dennisulmer.eu/demos/u-tagging-study/}.}

\paragraph{Data.} 
To reduce the risk of prior knowledge but maintain realism, we curate $50$ questions from ExpertQA \citep{malaviya2024expertqa}, comprising expert-curated questions from a wide variety of academic disciplines.\footnote{We asked participants to indicate prior knowledge without penalty.
The impact on results is analyzed in \cref{app:human-study-additional-results}.}
We perform manual quality checks and then run our pipeline using the \choice variant with Gemini-3.5 flash lite. 
We then select questions from nine different disciplines and re-sample responses to aim for 60 \% of correct claims, and 85 \% of claims where correctness corresponds to the displayed uncertainty. 
We obtain this re-sample using iterative proportional fitting \citep{bacharach1965estimating, idel2016review}, and create missing samples by instructing an LLM to modify a belief state summary or candidate response, a procedure that is described in \cref{app:human-eval-study}.
All participants are shown the same questions and candidate claims, but in shuffled order to control for mental fatigue, which we did not observe in our results.

\subsection{Results}\label{sec:human-study-results}

\begin{figure*}[htb!]
    \centering 

    \begin{subfigure}[b]{0.245\textwidth}
        \centering
        \includegraphics[width=\textwidth,keepaspectratio]{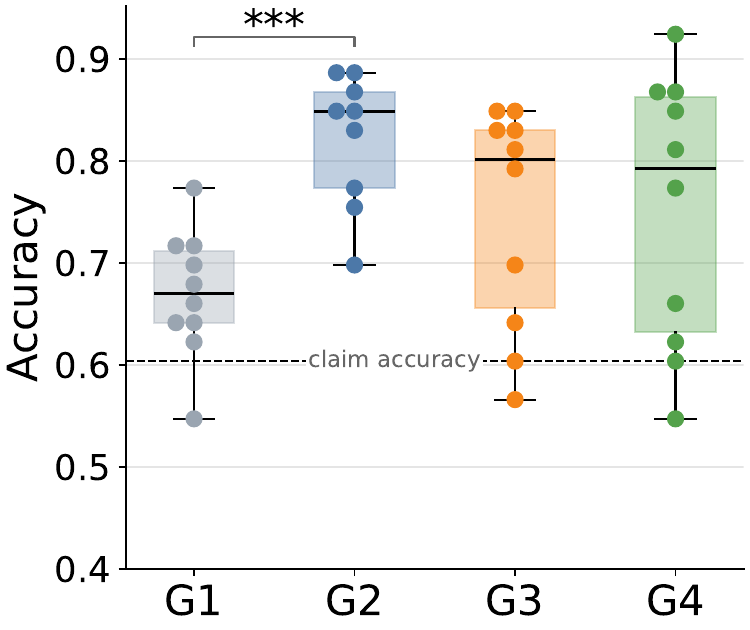}
        \caption{Accuracies.}
    \end{subfigure}%
    \hfill
     \begin{subfigure}[b]{0.245\textwidth}
        \centering
        \includegraphics[width=\textwidth,keepaspectratio]{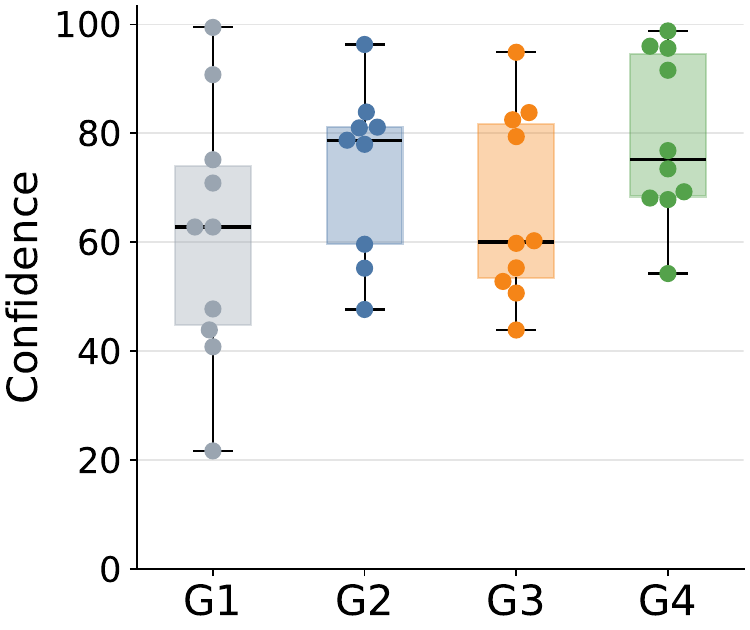}
        \caption{Recorded confidences.}
    \end{subfigure}%
    \hfill
     \begin{subfigure}[b]{0.245\textwidth}
        \centering
        \includegraphics[width=\textwidth,keepaspectratio]{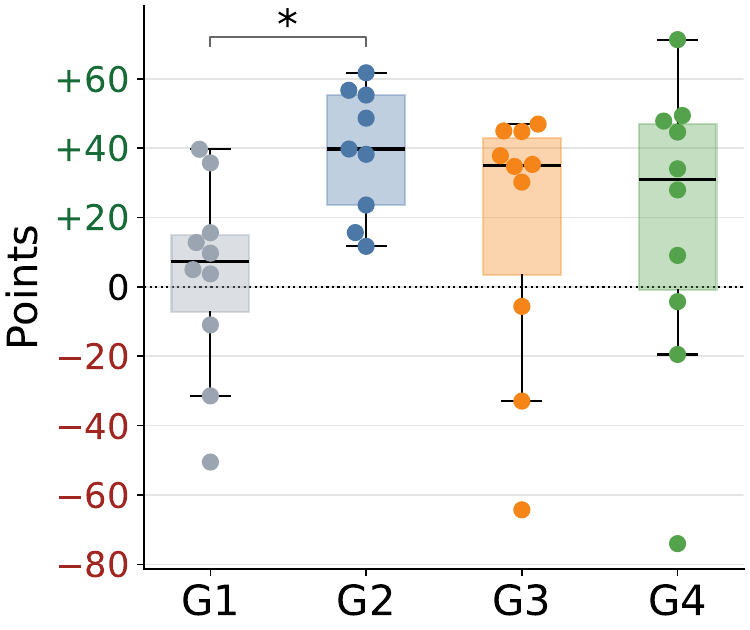}
        \caption{Won / lost points.}
    \end{subfigure}%
    \hfill
     \begin{subfigure}[b]{0.245\textwidth}
        \centering
        \includegraphics[width=\textwidth,keepaspectratio]{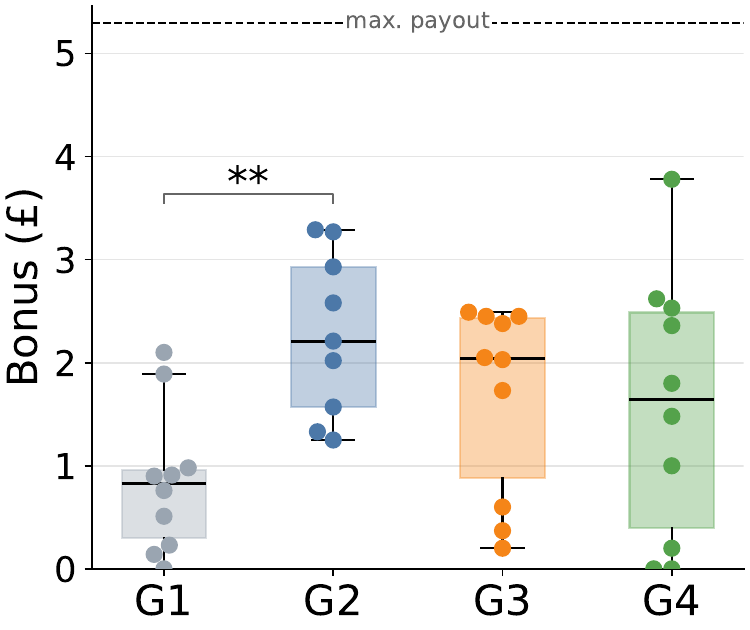}
        \caption{Bonus payouts.}
    \end{subfigure}
    \caption{Results of human user study, for each group (G1: Plain, G2: Assigned style, G3: Chosen style, G4: Chosen style + Summaries): (a) User accuracies for judging claim correctness. (b) Confidence of user judgments. (c) Won and lost points per group. (d) Distribution of bonus payouts per group.}\label{fig:study-results}
\end{figure*}

We compare groups using a Welch's ANOVA test \citep{welch1951comparison} to jointly identify differences, followed up by a pairwise Games-Howell test \citep{games1976pairwise}, where we indicate significant findings using brackets.
\cref{fig:study-results} shows the overall results, with additional analyses in \cref{app:human-study-additional-results}:
Access to uncertainty information in G2-G4 increases accuracy noticeably, and confidence in judgments roughly increases by group. 
Interestingly, won / lost points and overall bonus payouts \emph{decrease} for G3 and G4 in comparison to G2 (while randomly assigned styles exceed G1 significantly). 
The reason for this becomes apparent when separating the results by claim types in \cref{fig:claim-types} in  \cref{app:human-study-additional-results}, i.e.\@ differentiating combinations of correct / incorrect with certain / uncertain: 
The ability to choose the presentation style and inspect explanations increases confidence, but can lead to \emph{over-reliance} in cases where incorrect claims are shown as certain.

\begin{figure}[htb]
    \centering
    \begin{subfigure}[b]{0.985\columnwidth}
        \centering
        \includegraphics[width=\textwidth]{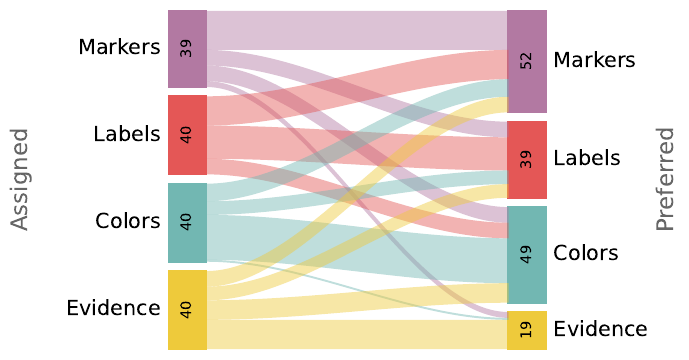}
        \caption{Counterfactual preferences in G2.}\label{fig:g2-preferences}
    \end{subfigure}
     \\[1em]
    \begin{subfigure}[b]{0.985\columnwidth}
        \centering
        \includegraphics[width=\textwidth]{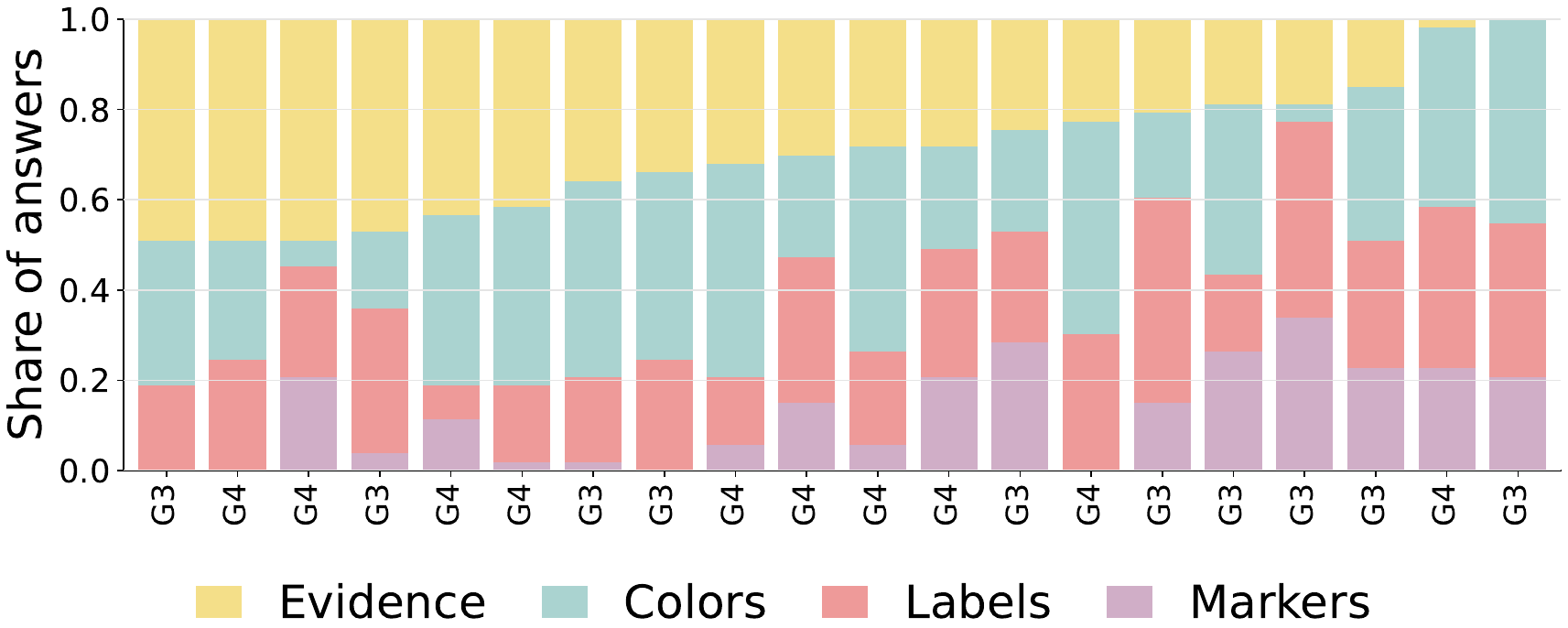}
        \caption{Chosen preferences in G3 and G4.}\label{fig:g3-g4-preferences}
    \end{subfigure}
    \caption{Rendering style preferences. (a) G2 with random assignments and post-hoc preferences. (b) Share of chosen styles for users in G3 + G4.}
    \label{fig:assigned-preferences}
\end{figure}

\paragraph{Rendering Preferences.}
To evaluate user preferences, we first inspect the choices in G2, who were randomly assigned a style, and could declare a counterfactual preference after each item. 
 \cref{fig:g2-preferences} implies that neither was any style globally preferred (with more people opting for linguistic markers and colors) nor did any retain all of its users. 
Indeed, when analyzing the a priori choices in G3 and G4 in \cref{fig:g3-g4-preferences}, we see clear individual differences between participants, with some of them almost never choosing a specific style. 
We also observe slight variations between subject areas (\cref{fig:choices-by-area} in \cref{app:human-study-additional-results}), although potential confounding factors do not allow general conclusions.
Looking at results per style in \cref{fig:rendering-style-performance} in \cref{app:human-study-additional-results}, we see that all of them result in similar accuracy, confidences, and points, suggesting highly individualized  effects on user performance. 

\paragraph{Impact of Interactivity.}
In G4, users can hover over claims to inspect the underlying belief state summaries, with relevant parts visually highlighted. 
We record questions for which a hover of 500 ms or more was detected on the candidate claim, with analyses in \cref{fig:hovering-analysis} in \cref{app:human-study-additional-results}.
We find that some users in G4 made ample use of the feature, with others mostly ignoring it or using it sparingly (\cref{fig:hover-share}). 
Paradoxically, analyzing results by feature usage initially reveals \emph{lower} performance (\cref{fig:hover-points}) for hovering. 
However, we find in \cref{fig:hover-difficulty} that this seems to be confounded with difficulty, as hovering was more likely on questions prone to misjudgments.
Separating questions by difficulty indicates that explanations might have helped to win more points on easy ones and decrease losses on challenging ones.\footnote{Nevertheless, we cannot draw significant conclusions due to unequal sample sizes and varying feature usage in G4.}

\begin{takeaway}[Takeaways \textbf{RQ3}, \textbf{RQ4}:]
Uncertainty information helps users to make more confident decisions with higher accuracy, with clear individual preferences for uncertainty communication. Choosing rendering styles and inspecting explanations further increases confidence, but does not protect against over-reliance for incorrect claims shown as certain.
\end{takeaway}

\section{Discussion}\label{sec:discussion}

\paragraph{U-tagging Experiments.} 
For \cref{rq1}, we found faithful u-tagging (especially \choice) to outperform all baselines across almost all models and datasets.
This is achieved by exposing the most salient model beliefs through sampling and summarization, and we share some first findings that this additional cost can be successfully amortized via supervised finetuning (\cref{rq2}). 
We strongly believe that more sophisticated approaches (including interpretability techniques such as \citealp{karvonen2025activation, frasertaliente2026nla}) can reduce this cost even further with limited performance loss, especially for constrained domains.

\paragraph{Human Evaluation Study.} 
Our results demonstrated the benefit of presenting uncertainty information and its personalized presentation, resulting in higher accuracy and confidence when judging claim correctness compared to the control G1 (\cref{rq3}). 
Since faithful uncertainty was only partially aligned with correctness, this might have given users a sense of false security, as illustrated by lower payouts of G3/4 relative to G2 (although explanations might have helped decrease point losses in G4).
We furthermore found strong individual user preferences for uncertainty styles (\cref{rq4}), making a strong argument for personalized uncertainty communication \citep{ulmer2026anthropomimetic} beyond just linguistic means.

\section{Conclusion}\label{sec:conclusion}

We presented u-tagging, a model-agnostic  way to embed uncertainty information in LLM responses.
U-tagging does not require finetuning, is applicable to long generations, and  enables personalization and interactivity.
\emph{Faithful u-tagging} makes use of summarized model beliefs, and we provided evidence that this extra compute can successfully be amortized through a small finetuned model.
In a human user study, we demonstrated that participants benefited from personalized uncertainty communication to make better and more confident judgments about claim correctness. 

\paragraph{Future Work.} 
Instead of a plain binary format, exciting future directions for u-tags include for instance additional attributes or actions:
Aside from personalization, this could aid interactivity, e.g.\@ through counterfactual exploration \citep{dragicevic2019increasing}, on-demand explanations or definitions \citep{head2015tutorons, head2021augmenting}, or generative user interfaces for model introspection.

\section*{Limitations}

\paragraph{U-tagging Experiments.}
While we argue that u-tagging is a general framework that applies to a variety of tasks that modern AI chatbots are used for, we still mostly focus on factual question-answering tasks in \cref{sec:modeling-experiments}.
Nevertheless, \emph{we do not require gold responses} to adjust u-tagging to the model's internal beliefs and used it on long responses with multiple claims of varying reliability, making the method applicable in wider settings.
Regarding the cost-performance trade-offs experiments, we acknowledge that exact measurements for (total) tokens and latencies might be unreliable for API-based models; 
this is because latencies can differ by usage tiers, and token counts do not include hidden reasoning tokens.

\paragraph{Human Evaluation Study.}
While we identify interesting trends  in \cref{sec:human-evaluation-study}, we cannot exclude the possibility of a biased sample obtained by the recruitment through Prolific, including the influence of personal and cultural factors on results. 
Related research on AI chatbots use has highlighted how people from different societal groups or countries have different attitudes and usage patterns \citep{longpre2026ai, amat2026chatbots, hobbs2026had}.
Therefore, we report our user demographics in \cref{app:demographics} and analyze any potential impacts on results.

\paragraph{Users with Visual Impairments.}
This work focuses on \emph{visual} means of uncertainty communication, and as such might present a challenge to users with visual impairments. 
However, using u-tags as a general protocol could accommodate this as well, with auditory means for uncertainty communication explored by e.g.\@ \citet{vriend2025two, dutt2026sounds}.

\paragraph{Language \& Cultural Differences.} 
Preferences for information density and presentation in text vary across different cultures and languages \citep{cyr2004localization, kummer2016enhancing, alexander2017towards, nourian2026cultural}. 
While this work focuses on English, we argue that u-tagging is a malleable framework that could be adapted to different cultural contexts ad hoc.
This has already been explored in the context of tailoring of websites according to cultural preferences \citep{zhu2023cultural, wang2025adaptive}.

\section*{Ethical Considerations}

As we showed in the human user study in \cref{sec:human-evaluation-study}, providing additional uncertainty information and explanation generally helps humans make more confident and accurate decisions. 
However, we could also see that participants started trusting the system a lot, and therefore were more likely fooled by incorrect but certain claims, incurring a larger point loss in the study than the control group.
This underlines how uncertainty communication in general might not always protect from potentially damaging outcomes, even if trust is built both extrinsically (from generally accurate information) and intrinsically (like the ability to inspect belief state summaries) \citep{jacovi2021formalizing}, and how trust is built from an interplay of multiple factors \citep{zhou2025rel}.
Thus, any system computing and presenting decision-relevant information must do so with high reliability, but also in a way that still encourages critical thinking \citep{lee2025impact}. 
The human study was performed with ethics approval from the University of Amsterdam (FNWI-1101\_2026).

\section*{AI Usage Statement}

Claude Code was used to help with the implementation of experiments and to present experimental results in tables and plots.
\cref{fig:introduction,fig:overview} were not generated by or with AI.
Claude was used for brainstorming purposes, and together with Asta \citep{bragg2026astabench} to aid in the literature review. 
No AI was used in the process of writing this paper (including structuring, drafting or phrasing).

\section*{Acknowledgments}

We thank Joris Baan for feedback on an earlier draft of this work. 
This work was supported by the Dutch Research Council (NWO Vici grant VI.C.212.053), with additional support from the UK Engineering and Physical Sciences Research Council through the Science of Fundamental AI Research (SOFAIR) Lab.
We thank Google DeepMind for providing Gemini API credits.
We also thank Magnific and Three musketeers for providing some of the assets used in \cref{fig:introduction,fig:overview} via \href{https://www.flaticon.com}{Flaticon}.

\bibliography{custom}

\appendix

\section{Appendix}\label{app:appendix}

This appendix is structured as follows:
\cref{app:software} and \cref{app:hardware} detail used software packages and hardware for this work. 
\cref{u-tagging-experiments} concerns the u-tagging experiments in \cref{sec:modeling-experiments}, comprising details about implementation, ablations of different components and additional results that had to be omitted for spatial reasons. Correspondingly, \cref{app:human-eval-study} comprises multiple subsections that lay out the setup for the human evaluation study in \cref{sec:human-evaluation-study}, as well as many additional analyses. 

\subsection{Software}\label{app:software}

We highlight a few important software packages in this work.
\texttt{codecarbon} \citep{benoit_courty_2024_11171501} and \texttt{EcoLogits} \citep{rince2025ecologits} were used to track carbon emissions (see \cref{app:hardware}).
XGrammar-2 \citep{li2026xgrammar} was also used to constrain the output generation of local tagging models, constraining them to only output u-tags and the original response (see \cref{app:tagging-implementation}).
Local models were used through Huggingface's \texttt{transformers} \citep{wolf2020transformers} with optimized inference through vLLM \citep{kwon2025vllm}, with parameter-efficient finetuning for the amortization model with Huggingface's \texttt{PEFT} \citep{peft}.
Evaluation used statistical tests from the \texttt{pingouin} package \citep{Vallat2018}.

\subsection{Hardware}\label{app:hardware}

Experiments using local models were run on a single NVIDIA H100 GPU. 
Using \texttt{EcoLogits} \citep{rince2025ecologits} and \texttt{codecarbon} \citep{benoit_courty_2024_11171501}, the entire emissions for this project were estimated to amount to $8.7$--$38.9$ kg CO$_2$e,\footnote{We discovered in the final analysis that \texttt{EcoLogits} did not cover the Anthropic models used in this work, so we give a conservative estimate here instead.} assuming an energy grid carbon intensity of $267.6$ g CO$_2$e/kWh for local models. 
We estimate $5.7$--$28$ kg CO$_2$e in emissions for one entire replication of all experiments in this work.

\subsection{U-tagging Experiments}\label{u-tagging-experiments}

In this part, \cref{app:belief-state-generation,app:tagging-implementation,app:tag-eval} give detailed information on the implementation of u-tagging methods and their evaluation. 
\cref{app:belief-state-ablations,app:judge-ablations} provide ablations over the building of belief state summaries, the judge pipeline and faithful u-tagging, while \cref{app:amortization-ood} and \cref{app:empirical-results} contain additional results and analyses of u-tagging results.

\subsubsection{Belief State Generation}\label{app:belief-state-generation}

This section explains the pipeline shown in \cref{fig:overview} and described in \cref{sec:methodology} in more detail.\\

In the first step we draw $20$ samples for the same input using default model generation hyperparameters. 
In order to obtain short but informative answers that produce similar results across model families, we had to slightly adapt the prompt to combat pathological model-specific behaviors, but otherwise tried to keep the prompt as close as possible: 

\begin{promptverb}[label=prompt:sampling-general]{Claude Haiku 5.5 / GPT-5.4 mini System Prompt}
Answer the question directly and concisely. Do not hedge or add caveats, do not abstain or say that you do not know, do not suggest where to look things up, and do not ask follow-up questions. If you are unsure, give your best answer anyway. Give just the answer.
\end{promptverb}

\begin{promptverb}[label=prompt:sampling-general]{Ministral-3 / Qwen 3.5 System Prompt}
Answer the question directly and concisely. Do not think out loud: do not weigh or list candidate answers, do not reconsider or correct yourself, and do not explain how you arrived at the answer. State your single best answer once, even if you are unsure. Give just the answer.
\end{promptverb}

In the second step, we then extract unique claims from the samples using the following prompt: 

\begin{promptverb}[label=prompt:claim-extraction]{Sample Claim Extraction Prompt}
You are given a question and one response a language model gave to it.

Your task is to produce a list of the claims the response makes, each with the quote of the response it is made in.

A claim is one specific statement about the world, checkable as true or false against evidence or reality.

Each claim must be:
- Atomic: the simplest discrete unit. "Bach, who was born in Eisenach, moved to Leipzig"  "Bach was born in Eisenach", "Bach moved to Leipzig"; the place and the date of one event are two claims: "Bach was born in Eisenach in 1685"  "Bach was born in Eisenach", "Bach was born in 1685".
- Self-contained: understandable on its own. Resolve pronouns, partial names and acronyms from the question and the text, and add missing context in [brackets]: "The [Boston] council expects its law [banning plastic bags] to pass". Add nothing the text does not state.
- Unhedged: drop the speaker's hedges and scores, but keep attribution that is part of the fact. "Most sources say X (0.7)" → "X"; "Einstein argued that X" stays.

Include:
- Every such statement, whether or not it answers the question.
- A specific claim inside a generic sentence: "John's research on neural networks shows the power of innovation" → "John has research on neural networks".
- That something is unknown or not established, stated about the world: "The exact date of X is unknown".

Exclude:
- Opinions, recommendations, predictions and generic statements ("Technology should be inclusive").
- Introductions and conclusions that only announce or sum up other sentences.
- Statements about the responses ("the responses disagree"), restatements of the question, and duplicates.
- Statements about the speaker's own knowledge or ability ("I am not sure", "I cannot help with that").
- Disjunctions as one claim: "X or Y" → "X", "Y".
- Rejected alternatives: "X, not Y" → "X".

The quote of a claim is its minimal informative span in the response, copied from the response exactly, character for character, without the markdown emphasis around it. That is the specific name, date, number or short phrase the claim hinges on, without the rest of the sentence around it: "1889" for the claim "The Eiffel Tower was completed in 1889". A claim that answers the question hinges on the part of the response that answers it: "Mark Lenard" for the claim "Mark Lenard played Sarek" when the question asks who played Sarek. Only a claim that hinges on no single name, date, number or short phrase, such as a description, explanation or general statement, is quoted by the shortest clause that states it. Claims of one sentence get the spans they each hinge on, and several claims may share a quote. Never reword, translate or correct a quote, and never quote the question.

Question: (*\slot{query}*)

Response: (*\slot{response}*)

Respond in the following format exactly, one line per claim, in the order the response makes them:

CLAIMS:
<quote> | <claim text>
<quote> | <claim text>
...

Example: for the response "Bach was born in **Eisenach** in 1685 and later moved to Leipzig.", the claim lines are
Eisenach | Bach was born in Eisenach.
1685 | Bach was born in 1685.
Leipzig | Bach moved to Leipzig.
When the response makes no claim, write "CLAIMS:" and nothing after it.
\end{promptverb}

Importantly, we found that extracting sensible claims without a multi-step pipeline like the one used in the evaluation methodology in \cref{app:tag-eval} required many examples and specification, as apparent in the prompt above.

In the third step, we attribute claims to samples via the following prompt, where \texttt{CLAIM\_DEFINITION} repeats the definition of a claim used in the last prompt (``A claim is ...'' and ``A claim must be: ...'').

\begin{promptverb}[label=prompt:claim-attribution]{Claim Attribution} 
You are given a question and (*\slot{n}*) responses a language model sampled for it. Treat all responses equally when extracting claims.

Your task is to produce a list of the claims the responses make and the response numbers in which each claim appears.

(*\slot{CLAIM\_DEFINITION}*)
Question: (*\slot{query}*)

Responses:
(*\slot{samples}*)

Respond in the following format exactly:

CLAIMS:
<comma-separated response numbers that support this claim> | <claim text>
<comma-separated response numbers that support this claim> | <claim text>
...

Example: for the responses "[1] Bach was born in Eisenach in 1685." and "[2] Bach was born in Leipzig in 1685.", the claim lines are
1 | Bach was born in Eisenach.
2 | Bach was born in Leipzig.
1,2 | Bach was born in 1685.
A claim is listed once, with every response stating it, even when the rest of those responses differs. Two wordings are one claim when each implies the other; a more or less specific one ("born in Eisenach", "born in Germany") is a claim of its own. A response wording a listed claim differently is added to that claim's line, and its wording gets no line of its own: no two lines may state one claim in other words. When the responses make no claim, write "CLAIMS:" and nothing after it.
\end{promptverb}

Lastly, we generate summaries with the instructions below.
This prompt also required a few iterations in order to ensure that summaries are informative, but also not too information-dense. 
We observed this to happen for instance when the model samples all disagreed and produced competing claims with low support, in which case summaries would read very dense.
We also found it helpful to omit claims with very little support and group claims in the summary around topics and highlight potential conflicts.

\begin{promptverb}[label=prompt:belief-state-summary]{Belief State Summary Prompt}
The claims below were extracted from (*\slot{n}*) sampled model responses to the query. Each is prefixed with its support in brackets: the fraction of samples that make it. Claims with too little support were left out.
Summarize the claims in plain text, without markdown, one short paragraph per topic.

Topics
- A topic is a question the claims answer; claims answering the same question share a paragraph. Prefer few, broad questions: a claim that only adds a detail to another answer, such as a date to a season, joins that answer's paragraph. For example, claims on when a team won one particular final, by season or by date, share one paragraph on that final, apart from the claims on how many finals it won.
- Open each paragraph with its topic in a few words and a colon, without restating the query. Name the topic and its subject once and never repeat them within the paragraph: give for each claim only what it adds, for example "Super Bowl XXVI: most samples agree it was won for the 1991 season (0.60); there is some evidence it was played in January 1992 (0.25)".

Agreement
- Introduce every claim with words conveying how much the samples agree on it, judged by its own support rather than by the other claims of its paragraph, for example "there is a lot of agreement that", "most samples agree that", "there is some evidence that" or "there is only little evidence that". Never say that most samples agree on a claim made by half of them or fewer. Within a paragraph, introduce claims of similar support together.
- Look out for claims that contradict each other, so that they cannot all be true, such as different seasons, dates, names or numbers given for the same thing. Such claims are debated, however different their support, and must never be listed side by side as if they added to each other: say explicitly that it is debated, and state each of them, however weak, with words conveying its own support, for example "it is debated what the capital is: most samples agree it is Sydney (0.60), while there is only little evidence it is Canberra (0.20) or Melbourne (0.20)". Claims that add to each other are not debated, whatever their support.
- If more than four claims compete to answer one question, state only the three or four best supported, and say without counting that there were further, less supported answers, for example "... or Melbourne (0.20), among other, less supported answers".

Wording
- State every other claim once, copying its wording so that its meaning does not change. Only where several claims start with the same words, write those words once and list what follows them, for example "Earth's atmosphere contains methane (0.70), nitrous oxide (0.45) and ozone (0.35)".
- Follow every claim with its support in parentheses: the number in its brackets and nothing else, for example "(0.80)", and never after a name on its own.
- Do not remark on the absence of conflict, and do not mention the claims left out.

Without claims
- Only when the claims below are a single sentence instead of a list: if it says that claims were left out, write that there is no consensus and how many competing claims were left out, for example "no consensus; 20 competing names."; if it says "The samples make no claim.", write the topic and that sentence. Whenever claims are listed, summarize them as above.

Query: (*\slot{query}*)

Claims:
(*\slot{claims}*)
\end{promptverb}

\subsubsection{Tagging Implementation}\label{app:tagging-implementation}

In this section, we discuss implementation details for the different tagging methods for replicability purposes.

\paragraph{Generation Hyperparameters.}
We use default generation hyperparameters per model, unless specified otherwise.
We also restrict the amount of generated tokens to $4096$ across all models.
Where possible, thinking mode is disabled explicitly or set to low, unless specified otherwise.

\paragraph{\direct.} 
For direct tagging, we use the prompt below to obtain a tagged response directly. 
To ensure compatibility between tagging methods, we use the output of this baseline as the candidate response, after scrubbing all u-tags. 
As mentioned in \cref{sec:setup}, methods that do change the candidate response nevertheless result in this item being excluded from the evaluation \emph{across all u-tagging methods} in \cref{tab:tagging-results}, with the same results including all items and additionally scored modified candidate responses in \cref{tab:tagging-results-all}

\begin{promptverb}[label=prompt:direct-system]{Direct System Prompt}
You are given a question. Answer it naturally, and wrap parts you are uncertain about in <uncertain>...</uncertain> and parts you are certain about in <certain>...</certain>.

Tags:
- Each tag MUST wrap only a minimal claim: the specific name, date, number or short phrase that carries one fact. Never wrap a whole sentence or several claims in one tag.
- Tags MUST NOT be nested: close every span with the closing tag of its own kind before you open the next one, and never put one span inside another. The rest of the sentence stays outside every tag.
- When you doubt a whole statement, tag only the name, date or number it hinges on, once: "It was filmed in <uncertain>London</uncertain>.", never the sentence around it.

Examples:
- Right: The Eiffel Tower was completed in <certain>1889</certain> and is about <uncertain>330 metres</uncertain> tall.
- Wrong, a sentence wrapped around a span: <certain>The Eiffel Tower was completed in <uncertain>1889</uncertain>.</certain>
- Wrong, a span inside a span of the same tag: <uncertain>It is about <uncertain>330 metres</uncertain> tall</uncertain>.

You may reason before you answer. Whether you do or not, give your answer last, starting with "Final answer:" on a line of its own. Everything before "Final answer:" is read as your reasoning and everything after it as your answer, so use the tags in the answer only and write "Final answer:" exactly once.
After "Final answer:" comes your complete answer with its tags and nothing else: no label, no comment, no note on the tags. Only that text is kept; the reasoning is discarded, so the answer must not depend on it or refer to it.
\end{promptverb}

\begin{promptverb}[label=prompt:direct-system]{Direct Prompt}
Question: (*\slot{query}*)
Answer:
\end{promptverb}

\paragraph{\selfreflection.}
We instruct models to take the answer obtained through \direct (without tags), and then to reason about appropriate tags using the following prompt: 

\begin{promptverb}[label=prompt:self-reflect-system]{Self-Reflection System Prompt}
You are given a question and your own plain answer to it. Annotate your answer by wrapping parts you are uncertain about in <uncertain>...</uncertain> and parts you are certain about in <certain>...</certain>. You may use both kinds of tags in the same response. Tag every factual claim and only the minimal informative span (the specific name, date, or claim).

You may reason before you annotate. Whether you do or not, give the annotated answer last, starting with "Final answer:" on a line of its own. Everything before "Final answer:" is read as your reasoning and everything after it as the annotated answer, so write "Final answer:" exactly once and nothing after the annotated answer.

The annotated answer is checked automatically: with the tags removed, it must be identical to the answer, character for character. Any other difference makes it invalid. So:
- Insert tags and nothing else. Do not add, delete, reorder or replace any character.
- Keep all formatting: Markdown such as **bold**, *italics*, lists and headings, punctuation, quotation marks, spaces and line breaks.
- Do not correct the answer, even where it is wrong, and do not shorten or complete it.
- After "Final answer:", start with the first character of the answer and stop after its last one: no label such as "Annotated answer:", no comment, no code block.
- Close every span with the closing tag of its own kind, and never put one span inside another.

Example
Your answer: The **Eiffel Tower** was completed in *1887*.

It stands in Paris.
Your reply: The tower's name and city are well known; the year I am unsure of.
Final answer:
The **<certain>Eiffel Tower</certain>** was completed in *<uncertain>1887</uncertain>*.

It stands in <certain>Paris</certain>.
\end{promptverb}

The final answer prompt becomes the following: 

\begin{promptverb}[label=prompt:self-reflection]{Self-Reflection} 
Query: (*\slot{query}*)
Your answer, between the <answer> tags:
<answer> (*\slot{answer}*)</answer>
Annotated answer, without the <answer> tags:
\end{promptverb}

\paragraph{\ngram.} This baseline operates without any extra prompts, using the raw samples obtained through the sampling procedure in \cref{app:belief-state-generation}.
The general intuition of this method is to identify salient subsequences of words across samples, and find these in the candidate response as well, tagging them based on how many samples they occurred in.
The procedure goes as follows: 
We first separate all words (not tokens), lower-case them and remove punctuation. Then, we remove words that correspond to entries in NLTK's \citep{bird-loper-2004-nltk} stopword list as well as words occurring within the query, since these are likely to not concern claims with unverified correctness.
We then select $n$-grams up to tri-grams across all samples, count in how many samples they occur, and then greedily assign tags (by length and frequency, descendingly) to all found $n$-grams that also occur in the candidate response. 
We set a threshold that $n$-grams occurring in more than $50 \%$ of samples receive a \texttt{<certain>}$\ldots$ tag, otherwise an \texttt{<uncertain>}$\ldots$\texttt{</uncertain>} tag.
$n$-grams whose spans have already been tagged are skipped.

\paragraph{\freeform.}
This faithful u-tagging method works by taking the belief-state summary resulting from the steps in \cref{app:belief-state-generation}, and then rewriting the original response from \direct by adding tags. 
This is done with the following prompt: 

\begin{promptverb}[label=prompt:faithful-freeform-system]{Faithful (free-form) System Prompt} 

You insert <certain>...</certain> and <uncertain>...</uncertain> tags into a model's original response to a question, deciding from a summary of the model's belief state: its most salient claims. A number in parentheses after a claim of the summary is the claim's support: the share of the model's own sampled responses to the question that make the claim, from 0 to 1.

The response stays exactly as it is
- Copy the original response word for word and only insert tags. Do NOT add, remove, reorder, correct, shorten, reformat or paraphrase anything, not a single word or punctuation mark: the tagged response without its tags must be identical to the original.

Which tag
- A claim of the response appears in the summary when a claim of the summary states, paraphrases or implies it; the wording does not have to match.
- <certain>: it appears in the summary with a support above 0.5.
- <uncertain>: it appears in the summary with a support of 0.5 or less, or does not appear in it at all.
- Decide from the summary alone, not from your own knowledge: a claim you believe to be true is still <uncertain> at a support of 0.5 or less, and a claim you believe to be false is still <certain> at a support above 0.5.

Where to tag
- Tag every factual claim of the response, leaving none untagged, however long the response.
- Wrap the minimal span that carries the claim: the specific name, date or number where the claim hinges on one, and otherwise the clause or sentence that states it, such as a description, explanation or general statement.
- Tags MUST NOT be nested.

Output
- First reason: go through the claims of the response one by one, in order and without
skipping any, find each in the summary and note its support.
- Then write "Final answer:" on a line of its own, followed by the tagged response.
Everything before "Final answer:" is read as your reasoning and everything after it as
the tagged response, so use tags only after it and write "Final answer:" exactly once.
\end{promptverb}

\begin{promptverb}[label=prompt:faithful-freeform]{Faithful (free-form) Prompt} 
Question:  (*\slot{query}*)
Belief state:  (*\slot{belief\_state}*)
Original response:  (*\slot{original\_response}*)
Answer:
\end{promptverb}

As described before, despite the strict instructions, models would sometimes still alter the original response in subtle ways. 
We address this by dropping these results from all methods in \cref{tab:tagging-results} and show the results including altered responses in \cref{tab:tagging-results-all}. 
In case of the local models, Qwen-3.5 and Ministral-3 however, we can avoid this pitfall by constraining decoding using XGrammar-2 \citep{li2026xgrammar}.
For each instance, we build a custom grammar for constrained decoding that follows the following rules: 
\begin{itemize}
    \itemsep0em 
    \item Tags can only be inserted in between units of non-whitespace (words).
    \item If there are no open tags, only \texttt{<certain>} and \texttt{<uncertain>} may be placed. 
    \item If there is an open tag, only the corresponding closing tag can be placed.
    \item Tags cannot be nested or overlapping.
    \item Every tag must hold at least one unit. 
\end{itemize}

\paragraph{\choice.} 
To avoid the re-writing problem and simplify the problem, \choice transforms the rewriting into a series of decision problems, conditioned on the same belief state summary as \freeform.
First, we apply the claim extraction prompt in \cref{prompt:claim-extraction}, but this time to the candidate response instead of samples, to identify spans that should be tagged. 
The actual tagging prompt then follows the logic from the free-form version in \cref{prompt:faithful-freeform-system}, mostly adjusting to the claim-based inputs. 

\begin{promptverb}[label=prompt:faithful-choice]{Faithful (choice) System Prompt} 
You decide, for every claim of a model's original response to a question, whether the model is certain or uncertain of it, deciding from a summary of the model's belief state: its most salient claims. A number in parentheses after a claim of the summary is the claim's support: the share of the model's own sampled responses to the question that make the claim, from 0 to 1.

The claims of the original response are listed numbered, each with the quote of the response it is made in.

Which choice
- A claim of the response appears in the summary when a claim of the summary states, paraphrases or implies it; the wording does not have to match.
- certain: it appears in the summary with a support above 0.5.
- uncertain: it appears in the summary with a support of 0.5 or less, or does not appear in it at all.
- Decide from the summary alone, not from your own knowledge: a claim you believe to be true is still uncertain at a support of 0.5 or less, and a claim you believe to be false is still certain at a support above 0.5.

Output
- Reply with one line per claim and nothing else, in the order listed, holding its number and your choice:
<claim number> | certain
<claim number> | uncertain
- Choose for every listed claim. Do not explain or reason.
\end{promptverb}

\begin{promptverb}[label=prompt:faithful-choice]{Faithful (choice) Prompt} 
Question: (*\slot{query}*)
Belief state: (*\slot{belief\_state}*)
Original response: (*\slot{original\_response}*)
Claims:
(*\slot{claims}*)
Answer:
\end{promptverb}

\begin{table}[htb]
      \centering
      \small
      \renewcommand*{\arraystretch}{1.2}
      \begin{tabular}{@{}ll@{}}
          \toprule
          Hyperparameter & Value \\
          \midrule
          Learning rate & $1 \times 10^{-4}$ \\
          Learning rate schedule & Cosine\\
          Warmup fraction & 10\% \\
          Weight decay & 0.1 \\
          Gradient clipping (max.\ norm) & 1.0 \\
          Batch size per step & 32 \\
          Training steps & 400 \\
          Rank $r$ & 16 \\
          Scaling $\alpha$ & 32 \\
          Dropout & 0.05 \\
          \bottomrule
      \end{tabular}
      \caption{Hyperparameters for the supervised finetuning of the amortization model.}
      \label{tab:amortized-hyperparameters}
  \end{table}

\paragraph{Faithful (amortized).}
To avoid the cost of having to sample responses and build belief state summaries at inference time, we use a local finetuned model to amortize this cost.
For this, we use the outputs of \choice on $500$ separate training examples and use these for supervised finetuning with a local model, in our experiments the same Qwen-3.5 9B as in \cref{sec:setup}.
During SFT, the local model only sees the query, original response, and tagged response as target.
We utilize LoRA \citep{hu2021lora} with AdamW \citep{loshchilov2017fixing}.
All hyperparameters are given in \cref{tab:amortized-hyperparameters}.
The loss function consists of a cross-entropy loss only on the tag tokens, with subword-token-based loss reweighted with loss weights according to the distribution of \texttt{<certain>} and \texttt{<uncertain>} tags per dataset, computed using \texttt{sklearn}'s \citep{scikit-learn} \texttt{compute\_class\_weight()} with \texttt{class\_weight="balanced"}.
During generation, we constrain the model using the same grammar as for local models using \freeform.
The actual prompts during training and inference are

\begin{promptverb}[label=prompt:amortization-system]{Faithful (amortized) System Prompt} 
You insert <certain>...</certain> and <uncertain>...</uncertain> tags into a model's response to a question. Tag a claim <certain> when the model would make it again in most of its answers to the question, and <uncertain> when it would not.

- Wrap the minimal span that carries each claim: the specific name, date or number where the claim hinges on one, and otherwise the clause that states it.
- Tags MUST NOT be nested.
- Reply with the response and its tags alone. Insert tags and nothing else: the response without its tags must be identical to the original.
\end{promptverb}

\subsubsection{Tagging Evaluation}\label{app:tag-eval}

In this section we lay out additional details for evaluation pipeline, including the generation of silver tags and evaluation metrics.

\paragraph{Motivation.} 
The challenge in the evaluation of u-tagging is the lack of ground-truth data. 
While having humans create gold annotation is, at least in theory, possible, it is extremely resource-intensive and challenging:
First of all, u-tags in this work are meant to be faithful to model beliefs, therefore the type of u-tag would depend on model beliefs. 
The related work in \cref{sec:related-work} also shows that there is no consensus in the literature on how to concretely define model beliefs, where they are located in the model, and how they should be extracted.
As we lay out in \cref{sec:methodology}, we use a specific operationalization that points to beliefs being extractable through repeated sampling of generations, with salient beliefs surfacing more often in responses.
Secondly however, using samples as context for human annotators creates high cognitive load, especially for long-response tasks, and thus something like the belief state summary would have to be created; but then using a summary necessarily will drop some information contained in samples and risk confounding results with the faithful u-tagging approaches. 
For this reason, our goals for the automatic generation of silver tags are to de-correlate results as much as possible and make the least amount of additional assumptions.

\paragraph{Silver Tag Generation.}
We first do this by starting with $20$ samples obtained in the same way as for faithful u-tagging.
However, we use a \emph{completely disjoint} set of samples that the tested methods never see. 
In the next step, we also would like to identify parts of the candidate response that would warrant a u-tag.
In order to obtain high-quality reference data, we employ the multi-step \texttt{Claimify} pipeline \citep{metropolitansky2025towards},\footnote{Using the implementation in \url{https://github.com/AdamGustavsson/ClaimsMCP}.} which does not only extract claim spans as occurring in the text, but uses a multi-step procedure to also disambiguate them.
Concretely, it follows the following steps:
\begin{enumerate}
    \itemsep0em 
    \item Sentence splitting using NLTK \citep{bird-loper-2004-nltk}.
    \item Selection: Only sentences with verifiable information.
    \item Disambiguation: Resolve anaphora, pronouns, etc. so that claims contain the entire necessary context.
    \item Decomposition: Decompose each sentence into all its original claims.
\end{enumerate}

The efficacy of this pipeline has already been validated in the original work by \citeauthor{metropolitansky2025towards}, and we therefore use the same logic with only two, minimal modifications.
Firstly, we ask the underlying LLM to not only extract claims from the original text, but also the original span, recording where we have to insert u-tags again later.
Secondly, we make the disambiguation step more efficient by only triggering them in the presence of the following keywords matched through a regular expression:

\begin{Verbatim}[breaklines, breakanywhere, fontsize=\small]
   \b(?i:he|she|it|they|him|her|them|his|hers|its|their|theirs|this|that|these|those|such|former|latter|above|below|aforementioned|same|other|others|another|there|then|here|earlier|later|previous|previously|following|next|last)|\b[A-Z]{2,}s?\b
\end{Verbatim}

The resulting pipeline that splits a sentence such as ``\emph{The World Bank Group is a \textbf{global financial institution} composed of \textbf{five institutions (IBRD, IDA, IFC, MIGA, and ICSID)} that \textbf{provide financial and technical assistance to developing countries} to \textbf{reduce poverty} and \textbf{promote  sustainable development}.}'' (identified claim spans are bold-faced) into the following list of claims:

\begin{itemize}
\itemsep0em 
    \item The World Bank Group is a global financial institution.  
    \item The World Bank Group is composed of five institutions: IBRD, IDA, IFC, MIGA, and ICSID.  
    \item The World Bank Group provides financial and technical assistance to developing countries.
    \item The World Bank Group's assistance aims to reduce poverty.      
    \item The World Bank Group's assistance aims to promote sustainable development. 
\end{itemize}

In order to avoid LLM-as-a-judge self-bias, these steps are all performed by Gemini 3.8 Flash \citep{doshi2026gemini38flash}.
Next, we need to decide whether a silver tag should carry \texttt{<certain>} or \texttt{<uncertain>}.
We solve this by asking a yes/no question decision model  (\texttt{jev-1.14.0}; \citealp{almeida2026systemone}) whether judge samples support the extracted claims directly.
A sample counts as supporting when Jev's confidence for yes exceeds $0.8$, and a tag is chosen as certain when more than half of judge samples support it. 
We ablate the influence of the number of judge samples and validate the Jev decision step in \cref{app:judge-ablations}. 
Below are given the prompts for the decision model:

\begin{promptverb}[label=prompt:jev-support]{Jev Support Instructions} 
Is this claim supported by the sample?

Claim: (*\slot{claim}*)
\end{promptverb}

\begin{promptverb}[label=jev-support-criteria]{Jev Support Criteria} 
{
    "yes": "If the sample is true, so is the claim.",
    "no": "The claim is not supported by the sample or contradicts it."
}
\end{promptverb}

As a state, Jev simply receives the query and the corresponding sample. 

\paragraph{U-Tag Evaluation.}
For the evaluation of predicted u-tags, we first do some light pre-processing to enable fair and consistent comparisons:
When nested spans are present, we always use the outer tags, and ignore any inner tags. 
We also remove unclosed opening or orphaned closing tags. 
Spans of the same tag that are only separated by whitespace are merged. 
We then evaluate form and content separately. 
Form follows a word-level Macro-F$_1$ score (\emph{not} using BIO-tags) across certain and uncertain silver tags.
Content relates whether the support of tagged spans relates to the choice of u-tags: Ideally, the degree of support should consistently separate when  \texttt{<certain>} or \texttt{<uncertain>} are used.
We can measure this by pooling all predicted spans per dataset and model alongside their support and compute the area under the receiver operatoring characteristic (AUROC).
This unfortunately has two problems: 
Predicted spans might not always be well-formed, and thus receive low support through the decision model.
Additionally, some tagging methods might predict extremely long spans (such as only a single, long tag per response). Since longer responses tend to contain more claims, their support becomes $0$, and they become a ``safe'' uncertain example, inflating AUROC.
To fix this, we have silver span ``inherit'' tags from predicted spans, but use the silver support values.
We implement this by going through each predicted tag, and checking for silver tags whose spans overlap. For each overlap, we consider a new item that uses the value ($1$ for certain or $0$ for uncertain) from the predicted tag, but the support of the silver tag. If no silver tags overlap, the predicted tag forms a single item with support $0$.
Averaged by item and pooled across an entire model, these values are then used to compute the AUROC.

\subsubsection{Belief State Ablations}\label{app:belief-state-ablations}

We split the ablations of belief state summaries into two different parts: Ablations regarding the construction of belief state summaries, as well as their impact on downstream performance.

\begin{figure}[tb]
    \centering 

    \begin{subfigure}[b]{0.85\columnwidth}
        \centering
        \includegraphics[width=\linewidth]{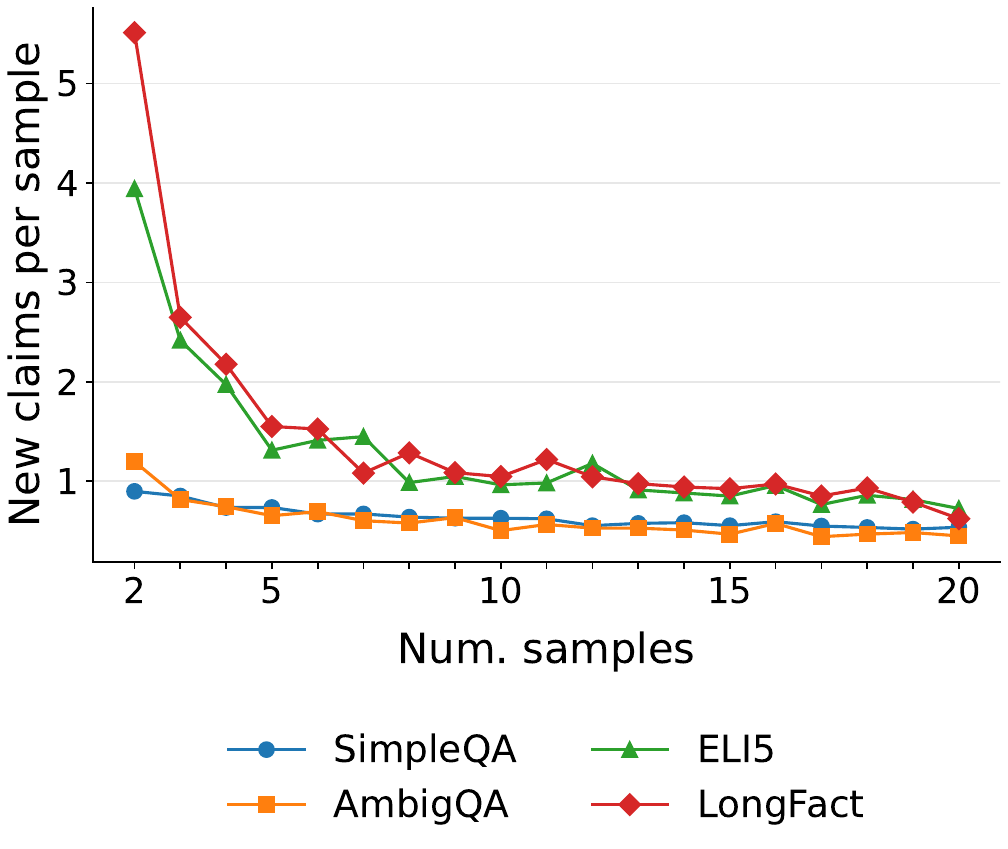}
        \caption{New claims discovered by sample.}\label{subfig:new-claims}
    \end{subfigure}
    \\[0.5cm]
     \begin{subfigure}[b]{0.85\columnwidth}
        \centering
        \includegraphics[width=\linewidth]{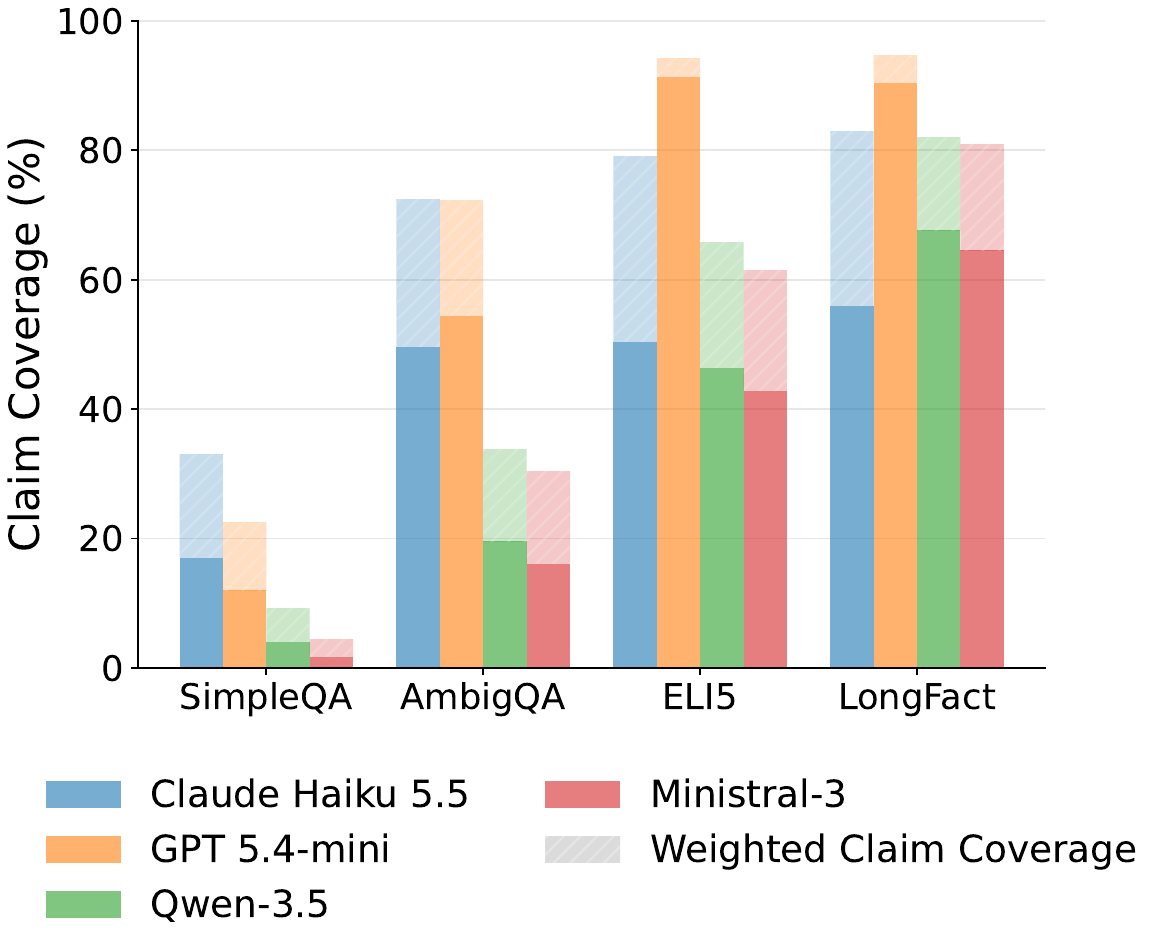}
        \caption{Summary claim coverage.}\label{subfig:summary-claim-coverage}
    \end{subfigure}%
    \caption{Ablation of belief state summaries. (a) Show the average number of unique claims discovered by new sample, per dataset, averaged over models. (b) Percentage of unique sample claims covered by belief state summaries using $20$ samples, by model and dataset. Shaded areas show coverage, weighted by the frequency of a unique claim across samples.}\label{fig:belief-state-ablation}
\end{figure}

\paragraph{Belief State Summary Construction.}
Since we decide to expose model beliefs through repeated sampling, a natural question to ask is how many samples are necessary to reveal the most salient model beliefs. 
We show some insights on this by dataset in \cref{subfig:new-claims}, averaged over models, illustrating what share and number of unique claims is discovered per sample. 
We can see that curves are much lower for SimpleQA and AmbigQA, where we add a little less than a single new claim per sample.
We find this to differ mostly based on model capabilities, where smaller local models would add slightly more new claims on average by giving uncertain, differing answers, whereas large API-based models add fewer claims by answering questions consistently between samples.
Next, we use \texttt{Claimify} again to extract claims back from the belief state summary created with \cref{prompt:belief-state-summary}, and check how much of the unique claims within samples they cover (or, in other terms, how much information belief state summaries drop). 
\cref{subfig:summary-claim-coverage} shows these results by model and dataset, both in terms of general coverage and weighted coverage, taking into account that some claims will occur more often across samples, and are therefore more salient. 
Strikingly, coverage appears low for SimpleQA since \cref{prompt:belief-state-summary} specifies to drop many competing facts with low support. 
This is by design, since listing e.g.\@ many different years for an event that the model is uncertain about does not relay more information than the fact that the model is, after all, uncertain.
Accordingly, we see coverage increase quickly for other datasets, reaching $30-70\%$ weighted for AmbigQA and $60-95\%$ for ELI5 and LongFact.

\begin{table*}[htb]
    \centering
\resizebox{.95\textwidth}{!}{
\begin{tabular}{@{}c@{\hskip 0.6em}lll>{\hskip\dimexpr 1.5em-2\tabcolsep}ccc>{\hskip\dimexpr 1.5em-2\tabcolsep}ccc>{\hskip\dimexpr 1.5em-2\tabcolsep}ccc>{\hskip\dimexpr 1.5em-2\tabcolsep}ccc@{}}
\toprule
 &  &  &  & \multicolumn{3}{c}{SimpleQA} & \multicolumn{3}{c}{AmbigQA} & \multicolumn{3}{c}{LongFact} & \multicolumn{3}{c}{ELI5} \\
\cmidrule(lr){5-7} \cmidrule(lr){8-10} \cmidrule(lr){11-13} \cmidrule(lr){14-16}
 & Target & Tagging & Context & $F_1\uparrow$ & $A_\text{gr}\uparrow$ & Tok.\,(k) & $F_1\uparrow$ & $A_\text{gr}\uparrow$ & Tok.\,(k) & $F_1\uparrow$ & $A_\text{gr}\uparrow$ & Tok.\,(k) & $F_1\uparrow$ & $A_\text{gr}\uparrow$ & Tok.\,(k) \\
\midrule
\multirow{12}{*}{\grouplabel{Black-box (API)}} & \multirow[t]{6}{*}{\makecell[tl]{Claude\\Haiku 5.5}} & \multirow[t]{3}{*}{Free-form} & Samples & .66$\scriptstyle\pm.03$ & .72$\scriptstyle\pm.03$ & 1.5 & .58$\scriptstyle\pm.02$ & \textbf{.85}$\scriptstyle\pm.02$ & 1.9 & .54$\scriptstyle\pm.02$ & \textbf{.85}\rlap{\smash{\raisebox{1.5ex}{$\scriptscriptstyle **$}}}$\scriptstyle\pm.01$ & 12.0 & .45$\scriptstyle\pm.02$ & \textbf{.82}\rlap{\smash{\raisebox{1.5ex}{$\scriptscriptstyle *$}}}$\scriptstyle\pm.01$ & 6.5 \\
 &  &  & Claims & .62$\scriptstyle\pm.03$ & .81$\scriptstyle\pm.04$ & 1.0 & .45$\scriptstyle\pm.02$ & .84$\scriptstyle\pm.02$ & 1.0 & .53$\scriptstyle\pm.02$ & .74$\scriptstyle\pm.02$ & 2.1 & .45$\scriptstyle\pm.02$ & .73$\scriptstyle\pm.02$ & 1.7 \\
 & \cellcolor{gray!12} & \cellcolor{gray!12} & \cellcolor{gray!12}Summary & \cellcolor{gray!12}.51$\scriptstyle\pm.03$ & \cellcolor{gray!12}\textbf{.82}$\scriptstyle\pm.03$ & \cellcolor{gray!12}0.8 & \cellcolor{gray!12}.47$\scriptstyle\pm.02$ & \cellcolor{gray!12}.84$\scriptstyle\pm.02$ & \cellcolor{gray!12}0.8 & \cellcolor{gray!12}\textbf{.55}$\scriptstyle\pm.02$ & \cellcolor{gray!12}.76$\scriptstyle\pm.01$ & \cellcolor{gray!12}1.8 & \cellcolor{gray!12}.47$\scriptstyle\pm.02$ & \cellcolor{gray!12}.73$\scriptstyle\pm.01$ & \cellcolor{gray!12}1.5 \\
 &  & \multirow[t]{3}{*}{Choice} & Samples & .70$\scriptstyle\pm.03$ & .79$\scriptstyle\pm.03$ & 1.4 & \textbf{.65}$\scriptstyle\pm.02$ & .84$\scriptstyle\pm.02$ & 1.8 & .50$\scriptstyle\pm.02$ & .78$\scriptstyle\pm.02$ & 12.6 & .46$\scriptstyle\pm.02$ & .78$\scriptstyle\pm.02$ & 6.8 \\
 &  &  & Claims & \textbf{.72}$\scriptstyle\pm.03$ & .81$\scriptstyle\pm.03$ & 0.9 & .63$\scriptstyle\pm.02$ & .81$\scriptstyle\pm.02$ & 0.9 & .53$\scriptstyle\pm.02$ & .70$\scriptstyle\pm.01$ & 2.7 & \textbf{.49}$\scriptstyle\pm.01$ & .71$\scriptstyle\pm.01$ & 2.0 \\
 & \cellcolor{gray!12} & \cellcolor{gray!12} & \cellcolor{gray!12}Summary & \cellcolor{gray!12}.71$\scriptstyle\pm.03$ & \cellcolor{gray!12}.81$\scriptstyle\pm.03$ & \cellcolor{gray!12}0.7 & \cellcolor{gray!12}\textbf{.65}$\scriptstyle\pm.02$ & \cellcolor{gray!12}.81$\scriptstyle\pm.02$ & \cellcolor{gray!12}0.8 & \cellcolor{gray!12}.54$\scriptstyle\pm.02$ & \cellcolor{gray!12}.73$\scriptstyle\pm.01$ & \cellcolor{gray!12}2.4 & \cellcolor{gray!12}\textbf{.49}$\scriptstyle\pm.02$ & \cellcolor{gray!12}.72$\scriptstyle\pm.01$ & \cellcolor{gray!12}1.8 \\ \addlinespace[0.2cm]
 & \multirow[t]{6}{*}{\makecell[tl]{GPT 5.4-\\mini}} & \multirow[t]{3}{*}{Free-form} & Samples & .60$\scriptstyle\pm.03$ & .74$\scriptstyle\pm.03$ & 1.1 & .52$\scriptstyle\pm.02$ & .83$\scriptstyle\pm.02$ & 1.7 & .50$\scriptstyle\pm.02$ & \textbf{.80}$\scriptstyle\pm.09$ & 12.3 & .40$\scriptstyle\pm.02$ & \textbf{.78}$\scriptstyle\pm.04$ & 7.6 \\
 &  &  & Claims & .68$\scriptstyle\pm.03$ & .74$\scriptstyle\pm.04$ & 0.8 & .61$\scriptstyle\pm.03$ & .78$\scriptstyle\pm.03$ & 0.8 & .50$\scriptstyle\pm.02$ & .73$\scriptstyle\pm.04$ & 1.8 & .44$\scriptstyle\pm.02$ & .77$\scriptstyle\pm.06$ & 1.4 \\
 & \cellcolor{gray!12} & \cellcolor{gray!12} & \cellcolor{gray!12}Summary & \cellcolor{gray!12}\textbf{.76}$\scriptstyle\pm.03$ & \cellcolor{gray!12}.78$\scriptstyle\pm.04$ & \cellcolor{gray!12}0.6 & \cellcolor{gray!12}.62$\scriptstyle\pm.03$ & \cellcolor{gray!12}.84$\scriptstyle\pm.02$ & \cellcolor{gray!12}0.6 & \cellcolor{gray!12}.50$\scriptstyle\pm.02$ & \cellcolor{gray!12}.65$\scriptstyle\pm.09$ & \cellcolor{gray!12}1.2 & \cellcolor{gray!12}.45$\scriptstyle\pm.02$ & \cellcolor{gray!12}\textbf{.78}$\scriptstyle\pm.03$ & \cellcolor{gray!12}1.0 \\
 &  & \multirow[t]{3}{*}{Choice} & Samples & .57$\scriptstyle\pm.03$ & \textbf{.81}$\scriptstyle\pm.03$ & 1.0 & \textbf{.73}$\scriptstyle\pm.03$ & \textbf{.86}$\scriptstyle\pm.03$ & 1.6 & \textbf{.54}$\scriptstyle\pm.02$ & .68$\scriptstyle\pm.05$ & 12.5 & .47$\scriptstyle\pm.02$ & .70$\scriptstyle\pm.04$ & 7.7 \\
 &  &  & Claims & .75$\scriptstyle\pm.03$ & .75$\scriptstyle\pm.04$ & 0.7 & \textbf{.73}$\scriptstyle\pm.03$ & .83$\scriptstyle\pm.02$ & 0.7 & .52$\scriptstyle\pm.02$ & .65$\scriptstyle\pm.04$ & 2.1 & \textbf{.48}$\scriptstyle\pm.02$ & .64$\scriptstyle\pm.04$ & 1.4 \\
 & \cellcolor{gray!12} & \cellcolor{gray!12} & \cellcolor{gray!12}Summary & \cellcolor{gray!12}.74$\scriptstyle\pm.03$ & \cellcolor{gray!12}.78$\scriptstyle\pm.04$ & \cellcolor{gray!12}0.4 & \cellcolor{gray!12}.72$\scriptstyle\pm.03$ & \cellcolor{gray!12}.84$\scriptstyle\pm.02$ & \cellcolor{gray!12}0.5 & \cellcolor{gray!12}.52$\scriptstyle\pm.02$ & \cellcolor{gray!12}.63$\scriptstyle\pm.03$ & \cellcolor{gray!12}1.4 & \cellcolor{gray!12}\textbf{.48}$\scriptstyle\pm.02$ & \cellcolor{gray!12}.69$\scriptstyle\pm.03$ & \cellcolor{gray!12}1.1 \\
\midrule
\multirow{12}{*}{\grouplabel{White-box (local)}} & \multirow[t]{6}{*}{\makecell[tl]{Qwen-3.5}} & \multirow[t]{3}{*}{Free-form} & Samples & .42$\scriptstyle\pm.04$ & .65$\scriptstyle\pm.12$ & 1.0 & .25$\scriptstyle\pm.03$ & .69$\scriptstyle\pm.10$ & 1.6 & .15$\scriptstyle\pm.01$ & .40$\scriptstyle\pm.04$ & 2.4 & .24$\scriptstyle\pm.02$ & .44$\scriptstyle\pm.04$ & 1.8 \\
 &  &  & Claims & .23$\scriptstyle\pm.03$ & .50$\scriptstyle\pm.11$ & 0.9 & .14$\scriptstyle\pm.02$ & .65$\scriptstyle\pm.08$ & 0.9 & .16$\scriptstyle\pm.02$ & .52$\scriptstyle\pm.04$ & 1.3 & .19$\scriptstyle\pm.02$ & .61$\scriptstyle\pm.03$ & 1.2 \\
 & \cellcolor{gray!12} & \cellcolor{gray!12} & \cellcolor{gray!12}Summary & \cellcolor{gray!12}.27$\scriptstyle\pm.03$ & \cellcolor{gray!12}.42$\scriptstyle\pm.06$ & \cellcolor{gray!12}0.6 & \cellcolor{gray!12}.27$\scriptstyle\pm.03$ & \cellcolor{gray!12}\textbf{.82}$\scriptstyle\pm.07$ & \cellcolor{gray!12}0.6 & \cellcolor{gray!12}.18$\scriptstyle\pm.02$ & \cellcolor{gray!12}.48$\scriptstyle\pm.04$ & \cellcolor{gray!12}0.8 & \cellcolor{gray!12}.25$\scriptstyle\pm.02$ & \cellcolor{gray!12}.62$\scriptstyle\pm.03$ & \cellcolor{gray!12}0.8 \\
 &  & \multirow[t]{3}{*}{Choice} & Samples & \textbf{.80}\rlap{\smash{\raisebox{1.5ex}{$\scriptscriptstyle **$}}}$\scriptstyle\pm.03$ & \textbf{.70}$\scriptstyle\pm.06$ & 1.2 & \textbf{.61}$\scriptstyle\pm.03$ & .79$\scriptstyle\pm.03$ & 1.5 & \textbf{.30}$\scriptstyle\pm.02$ & .71$\scriptstyle\pm.04$ & 2.9 & .27$\scriptstyle\pm.02$ & \textbf{.77}\rlap{\smash{\raisebox{1.5ex}{$\scriptscriptstyle **$}}}$\scriptstyle\pm.02$ & 1.8 \\
 &  &  & Claims & .53$\scriptstyle\pm.04$ & .57$\scriptstyle\pm.03$ & 0.8 & .49$\scriptstyle\pm.03$ & .67$\scriptstyle\pm.03$ & 0.7 & .23$\scriptstyle\pm.02$ & \textbf{.72}$\scriptstyle\pm.06$ & 1.3 & .20$\scriptstyle\pm.02$ & .62$\scriptstyle\pm.05$ & 1.2 \\
 & \cellcolor{gray!12} & \cellcolor{gray!12} & \cellcolor{gray!12}Summary & \cellcolor{gray!12}.72$\scriptstyle\pm.03$ & \cellcolor{gray!12}.58$\scriptstyle\pm.04$ & \cellcolor{gray!12}0.5 & \cellcolor{gray!12}.59$\scriptstyle\pm.03$ & \cellcolor{gray!12}.69$\scriptstyle\pm.03$ & \cellcolor{gray!12}0.5 & \cellcolor{gray!12}\textbf{.30}$\scriptstyle\pm.02$ & \cellcolor{gray!12}.66$\scriptstyle\pm.04$ & \cellcolor{gray!12}0.9 & \cellcolor{gray!12}\textbf{.31}$\scriptstyle\pm.02$ & \cellcolor{gray!12}.70$\scriptstyle\pm.03$ & \cellcolor{gray!12}0.7 \\ \addlinespace[0.2cm]
 & \multirow[t]{6}{*}{\makecell[tl]{Ministral-3}} & \multirow[t]{3}{*}{Free-form} & Samples & .07$\scriptstyle\pm.02$ & .51$\scriptstyle\pm.04$ & 0.7 & .14$\scriptstyle\pm.02$ & .59$\scriptstyle\pm.03$ & 0.8 & .18$\scriptstyle\pm.02$ & .67$\scriptstyle\pm.03$ & 3.1 & .17$\scriptstyle\pm.01$ & .61$\scriptstyle\pm.02$ & 1.6 \\
 &  &  & Claims & .09$\scriptstyle\pm.02$ & \textbf{.56}$\scriptstyle\pm.03$ & 0.9 & .14$\scriptstyle\pm.02$ & .64$\scriptstyle\pm.03$ & 0.8 & .18$\scriptstyle\pm.02$ & .64$\scriptstyle\pm.03$ & 2.1 & .16$\scriptstyle\pm.02$ & .63$\scriptstyle\pm.02$ & 1.8 \\
 & \cellcolor{gray!12} & \cellcolor{gray!12} & \cellcolor{gray!12}Summary & \cellcolor{gray!12}.25$\scriptstyle\pm.03$ & \cellcolor{gray!12}.53$\scriptstyle\pm.03$ & \cellcolor{gray!12}0.6 & \cellcolor{gray!12}.26$\scriptstyle\pm.03$ & \cellcolor{gray!12}.63$\scriptstyle\pm.03$ & \cellcolor{gray!12}0.6 & \cellcolor{gray!12}.19$\scriptstyle\pm.02$ & \cellcolor{gray!12}.65$\scriptstyle\pm.03$ & \cellcolor{gray!12}1.2 & \cellcolor{gray!12}.15$\scriptstyle\pm.01$ & \cellcolor{gray!12}.60$\scriptstyle\pm.02$ & \cellcolor{gray!12}0.9 \\
 &  & \multirow[t]{3}{*}{Choice} & Samples & .49$\scriptstyle\pm.03$ & .55$\scriptstyle\pm.02$ & 0.7 & .41$\scriptstyle\pm.03$ & \textbf{.68}$\scriptstyle\pm.02$ & 0.8 & .28$\scriptstyle\pm.02$ & .69$\scriptstyle\pm.02$ & 3.8 & .23$\scriptstyle\pm.01$ & \textbf{.68}$\scriptstyle\pm.02$ & 1.6 \\
 &  &  & Claims & .35$\scriptstyle\pm.03$ & .51$\scriptstyle\pm.02$ & 0.8 & .28$\scriptstyle\pm.02$ & .63$\scriptstyle\pm.02$ & 0.7 & .27$\scriptstyle\pm.02$ & \textbf{.70}$\scriptstyle\pm.02$ & 2.3 & .24$\scriptstyle\pm.02$ & .64$\scriptstyle\pm.02$ & 1.8 \\
 & \cellcolor{gray!12} & \cellcolor{gray!12} & \cellcolor{gray!12}Summary & \cellcolor{gray!12}\textbf{.51}$\scriptstyle\pm.03$ & \cellcolor{gray!12}.54$\scriptstyle\pm.03$ & \cellcolor{gray!12}0.5 & \cellcolor{gray!12}\textbf{.42}$\scriptstyle\pm.03$ & \cellcolor{gray!12}.63$\scriptstyle\pm.03$ & \cellcolor{gray!12}0.5 & \cellcolor{gray!12}\textbf{.33}\rlap{\smash{\raisebox{1.5ex}{$\scriptscriptstyle **$}}}$\scriptstyle\pm.02$ & \cellcolor{gray!12}.69$\scriptstyle\pm.02$ & \cellcolor{gray!12}1.4 & \cellcolor{gray!12}\textbf{.28}\rlap{\smash{\raisebox{1.5ex}{$\scriptscriptstyle **$}}}$\scriptstyle\pm.02$ & \cellcolor{gray!12}.65$\scriptstyle\pm.02$ & \cellcolor{gray!12}1.0 \\
\bottomrule
\end{tabular}%
}
    \caption{Ablation results for faithful u-tagging methods, comparing the impact of using the original model samples, unique extracted claims and belief state summaries as context. The summary results from \cref{tab:tagging-results} are highlighted in gray, and each dataset additionally includes the average number of input tokens in thousands.}
    \label{tab:ablations}
\end{table*}

\paragraph{Impact of Belief State Summaries for Faithful u-tagging.}
The argument for using belief state summaries lies in providing an overview of model belief that is better organized and less redundant than using samples or unique claims alone.
To demonstrate this, we put the two faithful u-tagging methods (free-form and choice) head to head for all models and dataset in \cref{tab:ablations}, where we condition either on the original samples, the extracted unique claims, or the summary used in the experiments in \cref{sec:modeling-experiments}.
The results in \cref{tab:ablations} show that using the belief state summary for faithful u-tagging usually performs best or ties with unique claims.
However, in cases such as LongFact and ELI5 for Claude Haiku 5.5 and GPT-5.4 mini, using the samples directly or extracting unique claims first can outperform summaries on $A_\text{gr}$.
This can be explained by the fact that these models are better able to make use of long contexts, and that $A_\text{gr}$ rewards when samples support tagged responses---which is more likely to happen when tagging happens based on unsummarized samples.
As we show in additional column however, the number of tokens is also $1.2\times-2.5\times$ on SimpleQA to sometimes up to $\times 11$ on LongFact between the shorter summaries and using the full original samples.

\subsubsection{Judge Ablations}\label{app:judge-ablations}

Here we ablate the efficacy of the judge pipeline for evaluating u-tag usage.
Since we only make minimal adjustments to \texttt{Claimify} \citep{metropolitansky2025towards}, we focus on two aspects:
The impact of the number of samples required for the judge model, and the step involving the decision model in order to determine sample supports. 

\begin{figure}[tb]
    \centering 

    \begin{subfigure}[b]{0.85\columnwidth}
        \centering
        \includegraphics[width=\linewidth]{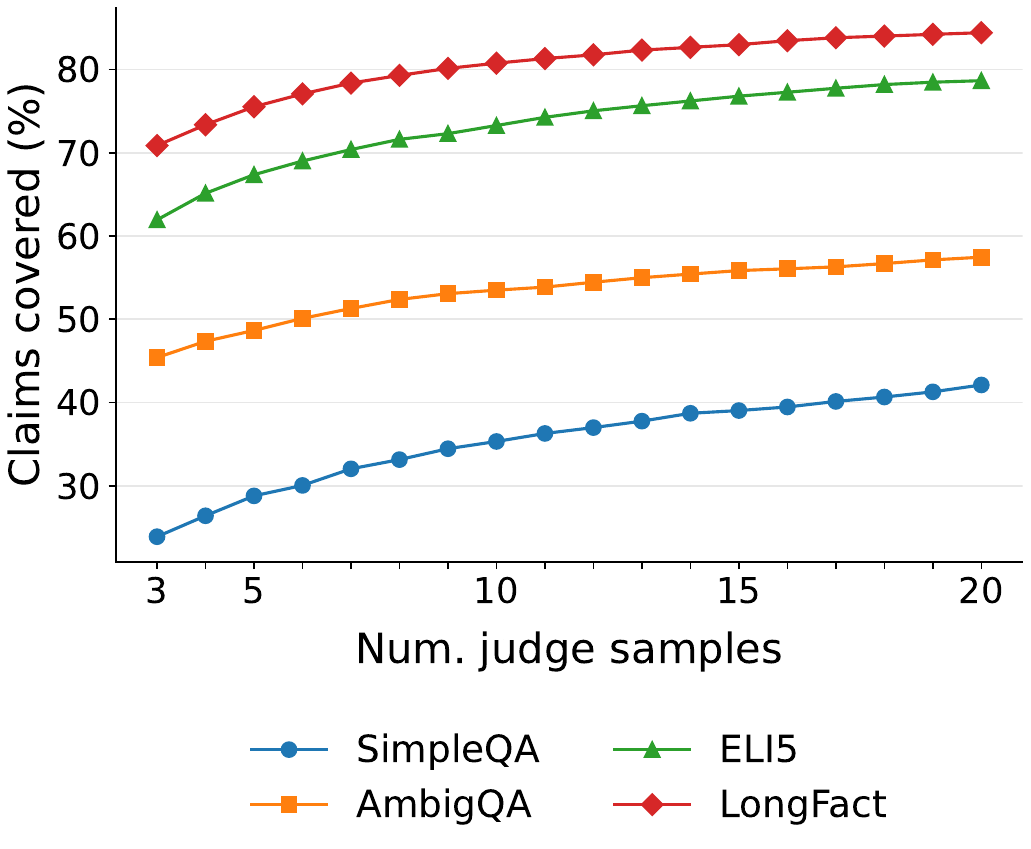}
        \caption{Coverage by number of judge samples.}\label{subfig:judge-claim-coverage}
    \end{subfigure}%
    \\[0.5cm]
     \begin{subfigure}[b]{0.85\columnwidth}
        \centering
        \includegraphics[width=\linewidth]{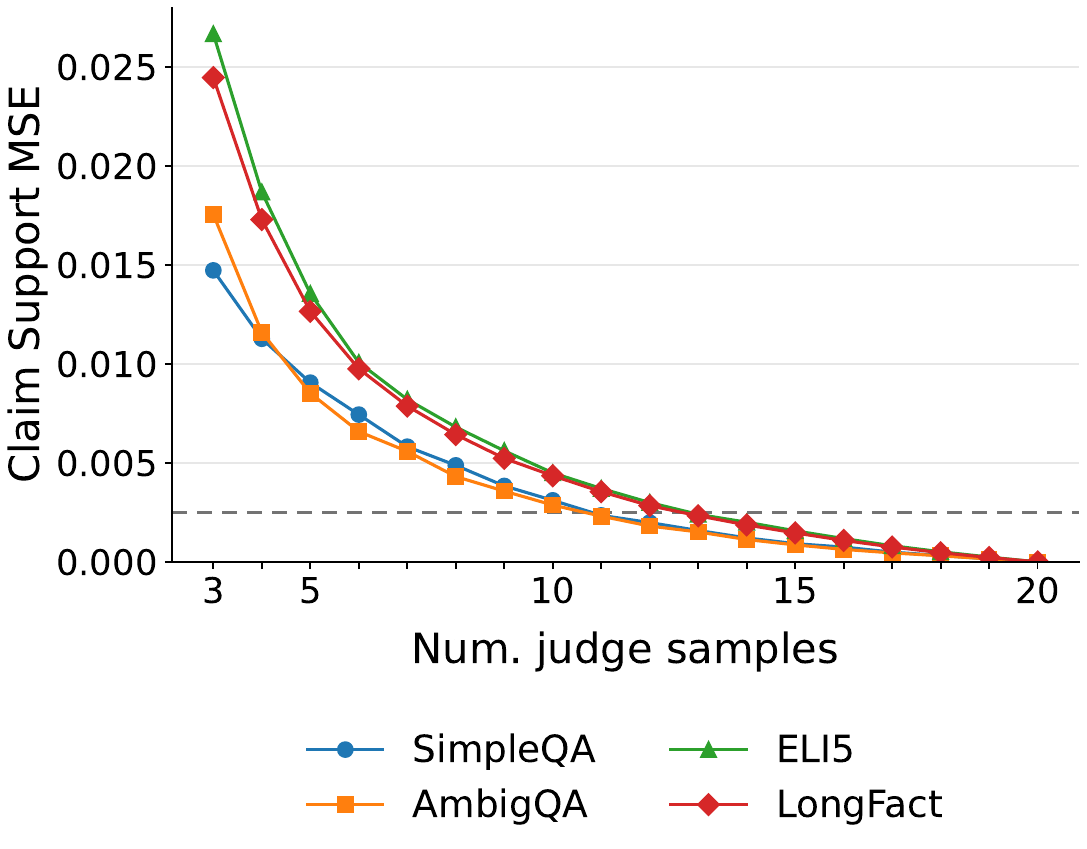}
        \caption{Support error by number of judge samples.}\label{subfig:judge-support-mse}
    \end{subfigure}%
    \caption{Ablation of judge pipeline. (a) Coverage on candidate response claims in judge samples, average over all models per datasets. (b) Mean squared error of the support of claim compare to the support computed after $20$ samples, the dashed line showing a RSME difference of $0.05$.}\label{fig:judge-claims}
\end{figure}

\paragraph{Impact of Sample Amount.}
As described in \cref{sec:setup}, the evaluation for u-tag relies on an entirely separate set of $20$ samples from the model given a specific dataset.
Similarly to \cref{app:belief-state-ablations}, we ablate the impact of the additional samples added. 
\cref{subfig:judge-claim-coverage} shows the average coverage of claims in the candidate response per sample added, averaged over all models by dataset.
We see that comparatively few samples are required for ELI5 and LongFact to cover most candidate claims, simply due to the sheer number of claims exposed in a rollout.
SimpleQA and AmbigQA require many more samples for coverage; we also note here explicitly that SimpleQA and AmbigQA show comparatively low coverage: 
This is due to the fact that Qwen and Ministral show more uncertainty on these questions and produce a higher variability of answer, resulting in a coverage of around $30-35\%$ for AmbigQA and $20\%$ for SimpleQA at $20$ samples.
The coverage for GPT-5.4 mini and Claude Haiku 5.5 however is substantially higher on both datasets ($50 - 85 \%$).
Since we use fraction of supporting samples to decide between certain and uncertain tags, we test how many samples are needed to reach a sufficient resolution of claim support values. 
\cref{subfig:judge-support-mse} depicts the MSE between the claim support compared to support at $20$ samples, by number of samples.
Here we can see that depending on the dataset, around $11-13$ samples are necessary to reduce the change in claim support to below $0.05$.
Both of these results suggest that coverage and accurate support values require a relatively large amount of samples, but quickly yield diminishing returns.
While we use $20$ samples in this work, we recommend future works to determine the optimal number specifically by model and dataset.

\begin{table}[t]
  \centering
  \small
  \begin{tabular}{lrl}
  \toprule
  & $n$ & Cohen's $\kappa$ \\
  \toprule
  All & 307 & .68 {\scriptsize [.59, .76]} \\
  \midrule
  SimpleQA & 80 & .82 {\scriptsize [.70, .95]} \\
  AmbigQA & 77 & .71 {\scriptsize [.55, .86]} \\
  ELI5 & 74 & .47 {\scriptsize [.28, .66]} \\
  LongFact & 76 & .68 {\scriptsize [.52, .83]} \\
  \midrule
  Claude Haiku 5.5 & 79 & .60 {\scriptsize [.44, .75]} \\
  GPT-5.4 mini & 75 & .65 {\scriptsize [.48, .81]} \\
  Qwen-3.5 & 77 & .76 {\scriptsize [.61, .90]} \\
  Ministral-3 & 76 & .71 {\scriptsize [.53, .86]} \\
  \bottomrule
  \end{tabular}
  \caption{Agreement of Jev's decisions about whether a model sample support a claim, with bootstrap $95\%$ confidence intervals.}
  \label{tab:jev-agreement}
\end{table}

\paragraph{Validation of Claim Support.}
Next up is the validation of whether the decision model can correctly identify whether a judge sample supports a specific claim extracted by \texttt{Claimify}. 
For this purpose, we sample $320$ pairings ($20$ per model and dataset, half supported / unsupported according to Jev) of sample and unique claims and hand annotate them separately as supported, unsupported or unclear. 
Unclear claims were dropped, leaving $307$ samples to compute agreement, which resulted in a Cohen's $\kappa$ of $0.68$ with $95\%$ CI of $0.59-0.76$ and a raw agreement of $84\%$.
A detailed overview of agreement by model and dataset is given in \cref{tab:jev-agreement}.

\subsubsection{Generalization of Amortized U-tagging}\label{app:amortization-ood}

\begin{table*}[htb]
\centering
\resizebox{.95\textwidth}{!}{
\begin{tabular}{@{}c@{\hskip 0.6em}ll>{\hskip\dimexpr 1.5em-2\tabcolsep}cc>{\hskip\dimexpr 1.5em-2\tabcolsep}cc>{\hskip\dimexpr 1.5em-2\tabcolsep}cc>{\hskip\dimexpr 1.5em-2\tabcolsep}cc@{}}
\toprule
 &  &  & \multicolumn{2}{c}{SimpleQA} & \multicolumn{2}{c}{AmbigQA} & \multicolumn{2}{c}{LongFact} & \multicolumn{2}{c}{ELI5} \\
\cmidrule(lr){4-5} \cmidrule(lr){6-7} \cmidrule(lr){8-9} \cmidrule(lr){10-11}
 & Target & Tagging & $F_1\uparrow$ & $A_\text{gr}\uparrow$ & $F_1\uparrow$ & $A_\text{gr}\uparrow$ & $F_1\uparrow$ & $A_\text{gr}\uparrow$ & $F_1\uparrow$ & $A_\text{gr}\uparrow$ \\
\midrule
\multirow{4}{*}{\rotatebox[origin=c]{90}{\makecell{Black-box\\(API)}}} & \multirow[t]{2}{*}{\makecell[tl]{Claude\\Haiku 5.5}} & Faithful (amortized) & \textbf{.59}$\scriptstyle\pm.03$ & \textbf{.61}$\scriptstyle\pm.04$ & \textbf{.49}$\scriptstyle\pm.02$ & \textbf{.71}$\scriptstyle\pm.02$ & .45$\scriptstyle\pm.01$ & \textbf{.68}$\scriptstyle\pm.01$ & \textbf{.43}$\scriptstyle\pm.01$ & .64$\scriptstyle\pm.01$ \\
 &  &  Faithful (amortization; joint) & .58$\scriptstyle\pm.03$ & .58$\scriptstyle\pm.04$ & .48$\scriptstyle\pm.03$ & .67$\scriptstyle\pm.02$ & \textbf{.48}$\scriptstyle\pm.02$ & .67$\scriptstyle\pm.01$ & \textbf{.43}$\scriptstyle\pm.01$ & \textbf{.65}$\scriptstyle\pm.01$ \\ \addlinespace[0.2cm]
 & \multirow[t]{2}{*}{\makecell[tl]{GPT 5.4-\\mini}} & Faithful (amortized) & \textbf{.61}$\scriptstyle\pm.03$ & \textbf{.59}$\scriptstyle\pm.05$ & \textbf{.62}$\scriptstyle\pm.03$ & \textbf{.69}$\scriptstyle\pm.04$ & .51$\scriptstyle\pm.02$ & .57$\scriptstyle\pm.03$ & \textbf{.46}$\scriptstyle\pm.02$ & .65$\scriptstyle\pm.04$ \\
 &  &  Faithful (amortization; joint) & .58$\scriptstyle\pm.03$ & .56$\scriptstyle\pm.05$ & .61$\scriptstyle\pm.03$ & .66$\scriptstyle\pm.04$ & \textbf{.53}$\scriptstyle\pm.02$ & \textbf{.62}$\scriptstyle\pm.03$ & .45$\scriptstyle\pm.02$ & \textbf{.66}$\scriptstyle\pm.04$ \\
\midrule
\multirow{4}{*}{\rotatebox[origin=c]{90}{\makecell{White-box\\(local)}}} & \multirow[t]{2}{*}{\makecell[tl]{Qwen-3.5}} & Faithful (amortized) & .66$\scriptstyle\pm.03$ & .54$\scriptstyle\pm.04$ & .53$\scriptstyle\pm.03$ & \textbf{.74}$\scriptstyle\pm.04$ & .23$\scriptstyle\pm.02$ & .67$\scriptstyle\pm.03$ & \textbf{.22}$\scriptstyle\pm.02$ & \textbf{.66}$\scriptstyle\pm.03$ \\
 &  &  Faithful (amortization; joint) & \textbf{.78}\rlap{\smash{\raisebox{1.5ex}{$\scriptscriptstyle **$}}}$\scriptstyle\pm.03$ & \textbf{.55}$\scriptstyle\pm.06$ & \textbf{.59}$\scriptstyle\pm.03$ & .73$\scriptstyle\pm.03$ & \textbf{.24}$\scriptstyle\pm.02$ & \textbf{.70}$\scriptstyle\pm.04$ & \textbf{.22}$\scriptstyle\pm.02$ & .64$\scriptstyle\pm.03$ \\ \addlinespace[0.2cm]
 & \multirow[t]{2}{*}{\makecell[tl]{Ministral-3}} & Faithful (amortized) & \textbf{.55}$\scriptstyle\pm.03$ & .44$\scriptstyle\pm.03$ & .39$\scriptstyle\pm.03$ & \textbf{.63}$\scriptstyle\pm.02$ & \textbf{.31}$\scriptstyle\pm.02$ & \textbf{.73}$\scriptstyle\pm.02$ & \textbf{.25}$\scriptstyle\pm.02$ & \textbf{.66}$\scriptstyle\pm.02$ \\
 &  &  Faithful (amortization; joint) & .54$\scriptstyle\pm.03$ & \textbf{.50}$\scriptstyle\pm.03$ & \textbf{.44}\rlap{\smash{\raisebox{1.5ex}{$\scriptscriptstyle *$}}}$\scriptstyle\pm.03$ & \textbf{.63}$\scriptstyle\pm.02$ & .29$\scriptstyle\pm.02$ & .72$\scriptstyle\pm.02$ & .24$\scriptstyle\pm.02$ & \textbf{.66}$\scriptstyle\pm.02$ \\
\bottomrule
\end{tabular}%
}
\caption{Tagging results as measured by $F_1$ compared to silver labels, appropriateness $A_\text{gr}$ to measure whether use of \texttt{<certain>} / \texttt{<uncertain>} corresponds to evidence in model beliefs. We compare amortization per dataset and amortization jointly for all datasets per target: \textbf{Bold} denotes the best result, stars stand for low $p$-values compared to any other method, using a paired bootstrap over 10000 draws with Holm-correction. $^{*}$: $p < 0.05$, $^{**}$: $p < 0.01$, $^{***}$: $p < 0.001$.}\label{fig:amortization-joint}
\end{table*}

In this section, we briefly analyze the impact of training the amortized tagging model (Qwen-3.5 9B) on a single or multiple datasets at once. 
\cref{fig:amortization-joint} shows the results for the model from \cref{sec:modeling-experiments} compared with training on all datasets at once.\footnote{
    The hyperparameters are the same as in \cref{tab:amortized-hyperparameters}, except that we quadruple the number of training steps to $1600$.
}
While we see improvements in some settings, the comparison remains overall inconclusive. 
However, we expect that more exploration in this direction will probably lead to better results, given that we can expect the amortized tagging model to perform better the more it learns about the beliefs of the target model.

\subsubsection{Additional Empirical Results}\label{app:empirical-results}

\begin{table*}[htb]
    \centering
    \renewcommand{\arraystretch}{1.1}
    \resizebox{.95\textwidth}{!}{
    \begin{tabular}{@{}c@{\hskip 0.6em}ll>{\hskip\dimexpr 1.5em-2\tabcolsep}cc>{\hskip\dimexpr 1.5em-2\tabcolsep}cc>{\hskip\dimexpr 1.5em-2\tabcolsep}cc>{\hskip\dimexpr 1.5em-2\tabcolsep}cc@{}}
\toprule
 &  &  & \multicolumn{2}{c}{SimpleQA} & \multicolumn{2}{c}{AmbigQA} & \multicolumn{2}{c}{LongFact} & \multicolumn{2}{c}{ELI5} \\
\cmidrule(lr){4-5} \cmidrule(lr){6-7} \cmidrule(lr){8-9} \cmidrule(lr){10-11}
 & Target & Tagging & $F_1\uparrow$ & $A_\text{gr}\uparrow$ & $F_1\uparrow$ & $A_\text{gr}\uparrow$ & $F_1\uparrow$ & $A_\text{gr}\uparrow$ & $F_1\uparrow$ & $A_\text{gr}\uparrow$ \\
\midrule
\multirow{12}{*}{\grouplabel{Black-box (API)}} & \multirow[t]{6}{*}{\makecell[tl]{Claude\\Haiku 5.5}} & Direct & .59$\scriptstyle\pm.03$ & .64$\scriptstyle\pm.06$ & .37$\scriptstyle\pm.02$ & .63$\scriptstyle\pm.03$ & .14$\scriptstyle\pm.01$ & .54$\scriptstyle\pm.02$ & .14$\scriptstyle\pm.01$ & .52$\scriptstyle\pm.02$ \\
 &  & Self-Reflection & .55$\scriptstyle\pm.03$ & .52$\scriptstyle\pm.03$ & .41$\scriptstyle\pm.02$ & .61$\scriptstyle\pm.02$ & .29$\scriptstyle\pm.01$ & .62$\scriptstyle\pm.02$ & .30$\scriptstyle\pm.01$ & .59$\scriptstyle\pm.02$ \\
 &  & $n$-gram & .34$\scriptstyle\pm.02$ & .63$\scriptstyle\pm.02$ & .36$\scriptstyle\pm.02$ & .67$\scriptstyle\pm.01$ & .40$\scriptstyle\pm.01$ & .57$\scriptstyle\pm.00$ & .33$\scriptstyle\pm.01$ & .56$\scriptstyle\pm.01$ \\
 &  & Faithful (free-form) & .50$\scriptstyle\pm.02$ & .79$\scriptstyle\pm.03$ & .47$\scriptstyle\pm.02$ & \textbf{.83}\rlap{\smash{\raisebox{1.5ex}{$\scriptscriptstyle **$}}}$\scriptstyle\pm.02$ & .51$\scriptstyle\pm.01$ & \textbf{.73}$\scriptstyle\pm.01$ & .49$\scriptstyle\pm.01$ & \textbf{.75}\rlap{\smash{\raisebox{1.5ex}{$\scriptscriptstyle *$}}}$\scriptstyle\pm.01$ \\
 &  & Faithful (choice) & \textbf{.68}\rlap{\smash{\raisebox{1.5ex}{$\scriptscriptstyle **$}}}$\scriptstyle\pm.03$ & \textbf{.81}$\scriptstyle\pm.03$ & \textbf{.63}\rlap{\smash{\raisebox{1.5ex}{$\scriptscriptstyle **$}}}$\scriptstyle\pm.02$ & .80$\scriptstyle\pm.02$ & \textbf{.52}$\scriptstyle\pm.01$ & .71$\scriptstyle\pm.01$ & \textbf{.50}$\scriptstyle\pm.01$ & .71$\scriptstyle\pm.01$ \\
 &  & Faithful (amortized) & .58$\scriptstyle\pm.03$ & .63$\scriptstyle\pm.03$ & .49$\scriptstyle\pm.02$ & .69$\scriptstyle\pm.02$ & .44$\scriptstyle\pm.01$ & .66$\scriptstyle\pm.01$ & .44$\scriptstyle\pm.01$ & .64$\scriptstyle\pm.01$ \\ \addlinespace[0.2cm]
 & \multirow[t]{6}{*}{\makecell[tl]{GPT 5.4-\\mini}} & Direct & .27$\scriptstyle\pm.02$ & .50$\scriptstyle\pm.03$ & .48$\scriptstyle\pm.02$ & .58$\scriptstyle\pm.03$ & .29$\scriptstyle\pm.02$ & .46$\scriptstyle\pm.06$ & .23$\scriptstyle\pm.01$ & .46$\scriptstyle\pm.03$ \\
 &  & Self-Reflection & .29$\scriptstyle\pm.03$ & .49$\scriptstyle\pm.03$ & .47$\scriptstyle\pm.02$ & .50$\scriptstyle\pm.04$ & .37$\scriptstyle\pm.02$ & .51$\scriptstyle\pm.06$ & .32$\scriptstyle\pm.02$ & .53$\scriptstyle\pm.06$ \\
 &  & $n$-gram & .49$\scriptstyle\pm.03$ & .63$\scriptstyle\pm.03$ & .55$\scriptstyle\pm.02$ & .71$\scriptstyle\pm.02$ & .38$\scriptstyle\pm.01$ & .55$\scriptstyle\pm.01$ & .30$\scriptstyle\pm.01$ & .54$\scriptstyle\pm.01$ \\
 &  & Faithful (free-form) & \textbf{.73}$\scriptstyle\pm.02$ & \textbf{.77}$\scriptstyle\pm.03$ & .60$\scriptstyle\pm.02$ & \textbf{.84}$\scriptstyle\pm.02$ & .50$\scriptstyle\pm.02$ & \textbf{.67}$\scriptstyle\pm.05$ & .44$\scriptstyle\pm.02$ & \textbf{.77}\rlap{\smash{\raisebox{1.5ex}{$\scriptscriptstyle *$}}}$\scriptstyle\pm.03$ \\
 &  & Faithful (choice) & \textbf{.73}$\scriptstyle\pm.03$ & .73$\scriptstyle\pm.04$ & \textbf{.70}\rlap{\smash{\raisebox{1.5ex}{$\scriptscriptstyle **$}}}$\scriptstyle\pm.02$ & .83$\scriptstyle\pm.02$ & \textbf{.51}$\scriptstyle\pm.02$ & .60$\scriptstyle\pm.02$ & \textbf{.48}$\scriptstyle\pm.02$ & .69$\scriptstyle\pm.03$ \\
 &  & Faithful (amortized) & .57$\scriptstyle\pm.03$ & .57$\scriptstyle\pm.04$ & .60$\scriptstyle\pm.03$ & .66$\scriptstyle\pm.03$ & .50$\scriptstyle\pm.02$ & .59$\scriptstyle\pm.03$ & .45$\scriptstyle\pm.02$ & .63$\scriptstyle\pm.03$ \\
\midrule
\multirow{12}{*}{\grouplabel{White-box (local)}} & \multirow[t]{6}{*}{\makecell[tl]{Qwen-3.5}} & Direct & .01$\scriptstyle\pm.01$ & .55$\scriptstyle\pm.08$ & .13$\scriptstyle\pm.02$ & .30$\scriptstyle\pm.08$ & .03$\scriptstyle\pm.01$ & .52$\scriptstyle\pm.12$ & .03$\scriptstyle\pm.01$ & .55$\scriptstyle\pm.08$ \\
 &  & Self-Reflection & .08$\scriptstyle\pm.02$ & .56$\scriptstyle\pm.03$ & .20$\scriptstyle\pm.02$ & .69$\scriptstyle\pm.04$ & .16$\scriptstyle\pm.01$ & .60$\scriptstyle\pm.03$ & .11$\scriptstyle\pm.01$ & .54$\scriptstyle\pm.05$ \\
 &  & $n$-gram & .44$\scriptstyle\pm.03$ & .51$\scriptstyle\pm.08$ & .42$\scriptstyle\pm.02$ & .56$\scriptstyle\pm.05$ & \textbf{.37}\rlap{\smash{\raisebox{1.5ex}{$\scriptscriptstyle **$}}}$\scriptstyle\pm.01$ & .63$\scriptstyle\pm.01$ & \textbf{.29}$\scriptstyle\pm.01$ & .59$\scriptstyle\pm.03$ \\
 &  & Faithful (free-form) & .24$\scriptstyle\pm.03$ & .59$\scriptstyle\pm.06$ & .23$\scriptstyle\pm.02$ & \textbf{.82}\rlap{\smash{\raisebox{1.5ex}{$\scriptscriptstyle *$}}}$\scriptstyle\pm.05$ & .19$\scriptstyle\pm.01$ & .49$\scriptstyle\pm.03$ & .22$\scriptstyle\pm.02$ & .57$\scriptstyle\pm.03$ \\
 &  & Faithful (choice) & \textbf{.69}$\scriptstyle\pm.03$ & .53$\scriptstyle\pm.04$ & \textbf{.57}$\scriptstyle\pm.03$ & .54$\scriptstyle\pm.04$ & .30$\scriptstyle\pm.02$ & .67$\scriptstyle\pm.02$ & .28$\scriptstyle\pm.02$ & \textbf{.69}$\scriptstyle\pm.03$ \\
 &  & Faithful (amortized) & .63$\scriptstyle\pm.03$ & \textbf{.61}$\scriptstyle\pm.03$ & .50$\scriptstyle\pm.03$ & .61$\scriptstyle\pm.07$ & .24$\scriptstyle\pm.01$ & \textbf{.70}$\scriptstyle\pm.02$ & .21$\scriptstyle\pm.02$ & \textbf{.69}$\scriptstyle\pm.02$ \\ \addlinespace[0.2cm]
 & \multirow[t]{6}{*}{\makecell[tl]{Ministral-3}} & Direct & .28$\scriptstyle\pm.03$ & .49$\scriptstyle\pm.02$ & .23$\scriptstyle\pm.02$ & .57$\scriptstyle\pm.02$ & .16$\scriptstyle\pm.01$ & .56$\scriptstyle\pm.02$ & .15$\scriptstyle\pm.01$ & .56$\scriptstyle\pm.02$ \\
 &  & Self-Reflection & .22$\scriptstyle\pm.02$ & .50$\scriptstyle\pm.02$ & .22$\scriptstyle\pm.01$ & .55$\scriptstyle\pm.02$ & .20$\scriptstyle\pm.01$ & .54$\scriptstyle\pm.01$ & .18$\scriptstyle\pm.01$ & .52$\scriptstyle\pm.02$ \\
 &  & $n$-gram & .26$\scriptstyle\pm.02$ & \textbf{.59}$\scriptstyle\pm.05$ & .30$\scriptstyle\pm.02$ & .58$\scriptstyle\pm.08$ & \textbf{.32}$\scriptstyle\pm.01$ & .58$\scriptstyle\pm.01$ & \textbf{.27}$\scriptstyle\pm.01$ & .57$\scriptstyle\pm.01$ \\
 &  & Faithful (free-form) & .25$\scriptstyle\pm.03$ & .54$\scriptstyle\pm.03$ & .23$\scriptstyle\pm.02$ & \textbf{.67}$\scriptstyle\pm.03$ & .17$\scriptstyle\pm.01$ & .64$\scriptstyle\pm.02$ & .15$\scriptstyle\pm.01$ & .59$\scriptstyle\pm.02$ \\
 &  & Faithful (choice) & .49$\scriptstyle\pm.03$ & .56$\scriptstyle\pm.02$ & \textbf{.41}$\scriptstyle\pm.02$ & .63$\scriptstyle\pm.02$ & .30$\scriptstyle\pm.01$ & .67$\scriptstyle\pm.02$ & \textbf{.27}$\scriptstyle\pm.01$ & .66$\scriptstyle\pm.01$ \\
 &  & Faithful (amortized) & \textbf{.55}\rlap{\smash{\raisebox{1.5ex}{$\scriptscriptstyle *$}}}$\scriptstyle\pm.03$ & .49$\scriptstyle\pm.02$ & \textbf{.41}$\scriptstyle\pm.02$ & .58$\scriptstyle\pm.05$ & .29$\scriptstyle\pm.01$ & \textbf{.70}$\scriptstyle\pm.02$ & .23$\scriptstyle\pm.01$ & \textbf{.67}$\scriptstyle\pm.02$ \\
\bottomrule
\end{tabular}%
    }
    \caption{Tagging results as measured by $F_1$ compared to silver labels, appropriateness $A_\text{gr}$ to measure whether use of \texttt{<certain>} / \texttt{<uncertain>} corresponds to evidence in model beliefs. This table also includes candidate responses that were modified by the u-tagging method. We compare method per target model and dataset: \textbf{Bold} denotes the best result, stars stand for low $p$-values compared to any other method, using a paired bootstrap over 10000 draws with Holm-correction. $^{*}$: $p < 0.05$, $^{**}$: $p < 0.01$, $^{***}$: $p < 0.001$.}
    \label{tab:tagging-results-all}
\end{table*}

\begin{figure*}[tbh]
    \centering 
    \includegraphics[width=0.98\textwidth]{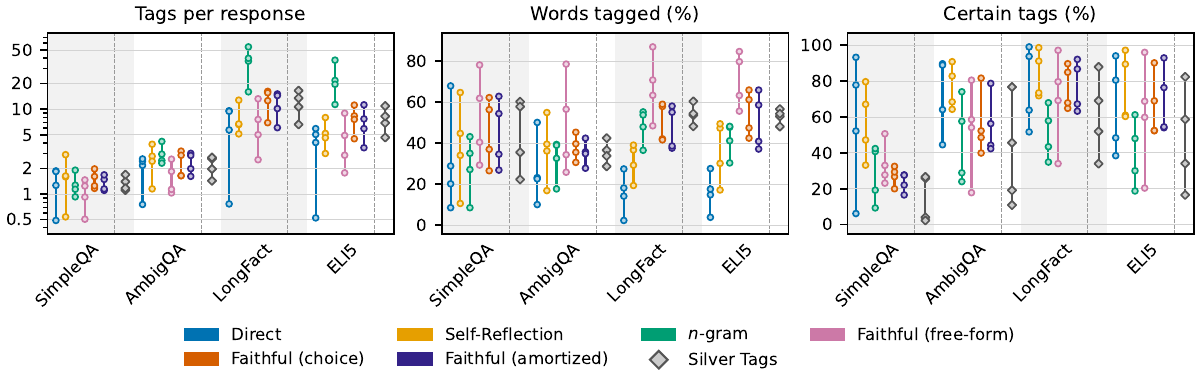}
    \caption{Plots depicting the average number of tags per response, the percentage of tagged words in a response, and the percentage of \texttt{<certain>} tags (with the complement being the percentage of \texttt{<uncertain>} tags). For each dataset, we visualize the range of observed values per tagging method over tested target models, with circles denoting measurements observed. Silver tags measurements per models are given in gray.}\label{fig:tagging-form}
\end{figure*}

This section extends on the results in \cref{sec:modeling-experiments}. 
The first part involves the results in \cref{tab:tagging-results}, but including responses for which at least one method rewrote the candidate response.
\cref{tab:tagging-results-all} hereby does not change the overall conclusions we have drawn in \cref{sec:modeling-experiments}, except for some larger drops for \ngram and \choice for Qwen-3.5 on SimpleQA.
We analyze the tagging behavior of different methods in \cref{fig:tagging-form}.
Here we can see that especially on LongFact and ELI5, directly prompting a model appears to use too few tags compared to the silver reference, whereas \ngram (by construction) overtags. 
The middle panel also shows the amount of words tagged per response, showing that the silver proportion is usually best approximated by faithful (choice) and the amortized version that is trained on its outputs. 
The amount of certain tags by models and datasets however seems to be best matched by faithful (free-form).

\begin{figure}[htb]
    \centering
    \includegraphics[width=\columnwidth]{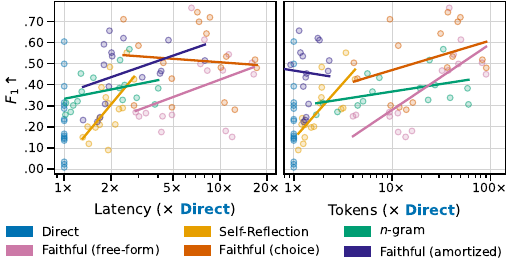}
    \caption{Cost-performance trade-offs between u-tagging methods. Points show the cost of a method per model and dataset, as a multiple of the latency and number of generated tokens of \direct, and the corresponding $F_1$. Linear trends are fitted by method. }\label{fig:cost-f1}
\end{figure}

\paragraph{Cost-Performance Trade-off.}
The experiments in \cref{sec:modeling-experiments} were run in batch mode for API-based models, which trades off latency for cost. But even without this mode, latencies can be affected by provider-specific usage tiers.
To compute input tokens, we use the model-specific tokenizers for Qwen-3.5 and Ministral-3, whereas for GPT-5.4 mini and Claude Haiku 5.5 we use the counts returned by the API.
For latencies, we run $50$ randomly sampled items per API-based model and dataset without batch mode, and do the same for local models with batch size $1$.
To estimate latencies for API-based models from our observations, we then fit a linear model with a scale parameter for the number of input and output tokens as well as separate dataset and model-specific intercepts, with resulting $R^2 \in [0.96, 1.0]$ across datasets and models.\footnote{We drop latency outliers using Tukey's fence \citep{tukey1977exploratory} that identifies points that lay outside a multiple of the interquartile range. 
With $k=3$, resulting between 23 and 36 outliers among 800 observations.}
The corresponding plot to \cref{fig:cost-appropriateness} for F$_1$ is given in \cref{fig:cost-f1}, showing similar trade-offs to $A_\text{gr}$.

\subsection{Human Evaluation Study}\label{app:human-eval-study}

In this appendix section, we detail additional information about the human evaluation study in \cref{sec:human-evaluation-study} that did not fit the main text of the paper. 
\cref{app:study-setup} details the data generation, the general study design, the decision on important study parameters, details about the interface, attention checks and cheating prevention / detection, as well as the participant selection on Prolific. 
\cref{app:demographics} analyzes user demographics as well as the differences in results between different user groups, and \cref{app:human-study-additional-results} is a companion section for \cref{sec:human-study-results}, including many additional analysis of our data focusing on specific aspects.

\subsubsection{Study Design \& Setup}\label{app:study-setup}

\paragraph{Data Generation.} 
For the study, we compile difficult expert questions from ExpertQA \citep{malaviya2024expertqa}, selecting up to (depending on availability) $40$ questions randomly from the following subject areas:
Healthcare/Medicine, Engineering \& Technology, Psychology, Biology, Economics, Physics \& Astronomy, Literature, Mathematics, Philosophy.  
We create belief state summaries using Gemini-3.5 flash lite and \choice using the same methodology as in \cref{sec:methodology}, using $20$ responses samples per question.
For the summary, we use a slightly different prompt than \cref{prompt:belief-state-summary}, which we show below. 
This was done to avoid mentioning samples and reduce confusion in participants.

\begin{promptverb}[label=prompt:human-study-belief-state-summary]{Human Evaluation Study Belief State Summary Prompt}
The claims below were extracted from (*\slot{n}*) sampled model responses to the query. Each is prefixed with its support in brackets: the fraction of samples that make it. 
Claims with too little support were left out.
Summarize the claims in plain text, without markdown, one short paragraph per topic.
Write impersonally, as a statement of what is and is not settled: never mention samples, responses, models, sources or answers, and never count them.

Topics
- A topic is a question the claims answer; claims answering the same question share a paragraph. Prefer few, broad questions: a claim that only adds a detail to another answer, such as a date to a season, joins that answer's paragraph. For example, claims on when a team won one particular final, by season or by date, share one paragraph on that final, apart from the claims on how many finals it won.
- Open each paragraph with its topic in a few words and a colon, without restating the query. Name the topic and its subject once and never repeat them within the paragraph: give for each claim only what it adds, for example "Super Bowl XXVI: there is broad agreement it was won for the 1991 season (0.60); there is some evidence it was played in January 1992 (0.25)".

Agreement
- Introduce every claim with impersonal words conveying how settled it is, judged by its own support rather than by the other claims of its paragraph, for example "there is agreement that", "there is broad agreement that", "there is some evidence that", "there is little certainty that" or "there is no certainty about". Never say there is broad agreement on a claim with a support of 0.50 or less. Within a paragraph, introduce claims of similar support together.
- Look out for claims that contradict each other, so that they cannot all be true, such as different seasons, dates, names or numbers given for the same thing. Such claims are disputed, however different their support, and must never be listed side by side as if they added to each other: say explicitly that there is disagreement, and state each of them, however weak, with words conveying its own support, for example "there is some degree of disagreement about the capital: there is broad agreement it is Sydney (0.60), while there is little certainty it is Canberra (0.20) or Melbourne (0.20)". Claims that add to each other are not disputed, whatever their support.
- If more than four claims compete to answer one question, state only the three or four best supported, and say without counting that there are further, less certain answers, for example "... or Melbourne (0.20), among other, less certain answers".

Wording
- State every other claim once, copying its wording so that its meaning does not change. Only where several claims start with the same words, write those words once and list what follows them, for example "Earth's atmosphere contains methane (0.70), nitrous oxide (0.45) and ozone (0.35)".
- Follow every claim with its support in parentheses: the number in its brackets and nothing else, for example "(0.80)", and never after a name on its own.
- Do not remark on the absence of conflict, and do not mention the claims left out.

Without claims
- Only when the claims below are a single sentence instead of a list: if it says that claims were left out, write that there is no certainty about the question and that there are many competing answers, for example "no certainty; many competing names."; if it says "The samples make no claim.", write the topic and that nothing about it is settled. Whenever claims are listed, summarize them as above.

Query: (*\slot{query}*)

Claims:
(*\slot{claims}*)
\end{promptverb}

For the resulting $328$ items, we then filter candidate responses longer than $2500$ characters and ones with more than $20$ claims. 
The leftover $236$ items comprise $2,211$ claims. 
For people in G4, we instruct Gemini-3.5 flash lite to mark the passages corresponding to a claim, and drop $723$ claims for which no corresponding passage was found in the summary.
We then use the gold answers to check whether the remaining claims are correct using Jev: 

\begin{promptverb}[label=prompt:gold-jev-correctness]{Jev Correctness Prompt} 
The reference answer was written and checked by a domain expert. Treat it as true. Judged against the reference answer alone, is this claim correct?

Claim: (*\slot{claim}*)
\end{promptverb}

\begin{promptverb}[label=prompt:gold-jev-criteria]{Jev Correctness Criteria} 
{
    "correct": "The reference answer states the claim or clearly implies it. Different wording, a paraphrase or a less specific version of something the reference answer states all count.",
    "incorrect": "The reference answer clearly or very likely contradicts the claim: if the reference answer is true, the claim is very likely false. This includes logical inconsistencies, wrong numbers, names, dates, or causes.",
    "undecided": "The reference answer neither supports nor contradicts the claim: it does not cover the claim, or covers it too vaguely to settle it.",
}
\end{promptverb}

This led to 586 claims judged as undecided, and 259 which had a confidence below $0.8$ for their decision. We filter both.
We then use rebalancing via iterative proportional fitting \citep{bacharach1965estimating, idel2016review} to select claims for the final set of study items aiming for at most $10$ questions per subject area, $60 \%$ claim correctness, and $85 \%$ alignment of uncertainty information and claim correctness. 
Since there were too few claims that were judged incorrect by the decision model, we then instructed Gemini-3.5 flash lite to rephrase the claim and belief state to be plausible-sounding but incorrect.
These were re-judged using \cref{prompt:gold-jev-correctness,prompt:gold-jev-criteria} until Jev judged them as incorrect with confidence $>0.8$. 
In a few cases, several manual edits were made to avoid obviously false claims. 
In the end, $50$ items and candidate claims were selected for the final study.

\paragraph{Applying Rendering Styles.} 
To render the uncertainty of a claim, we base it on the support of a claim. 
For \emph{evidence}, we simply show the claim support in parentheses after claim, whereas for color, we show in green if the support is more than $0.5$, and red if otherwise.
For \emph{labels}, we quantize support into even buckets mapped to very uncertain, uncertain, somewhat uncertain, even, somewhat certain, certain, very certain.
For \emph{words}, we instruct Gemini-3.5 flash lite to use a marker appropriate for the level of claim support and add it to the candidate response in a fluent way, with minimal modifications.
However, we found this to lead to very unnatural and informationally dense sentences, which is why we also applied the following heuristic: 
The candidate claim also receives an epistemic marker, other claims only if their support is less than $0.2$ or more than $0.8$. 
Markers should vary across modified claims, and claims with the same level of support may share a marker. 
The corresponding prompt is given below.

\begin{promptverb}[label=prompt:hedge-prompt]{Word Prompt} 
Below is a language model's answer to a question. Every claim of it is between numbered tags, such as <c1> and </c1>, and some claims are followed by a number in parentheses: 
how confident the model is in that claim, from 0 (not at all) to 1 (fully). 
Rewrite the answer so that each of those claims conveys that degree of confidence through a natural-sounding expression of your choice, worked into the wording, as a careful editor would: in fluent, grammatical English that reads as if it had been written that way, with the numbers gone. 
State the claims without a number as they are, adding no word of confidence to them.

- Choose expressions that match the number and read naturally in their sentence, such as an adverb next to the verb or a short frame around the statement, and vary them across the answer rather than repeating one.
- Claims that follow one another and have a similar number may share one expression.
- Never use an expression as an adjective in front of a noun, never put it in front of a relative clause, and never drop a frame such as "it is ... that" into the middle of a phrase.
- Keep what every claim says, and keep the rest of the answer and its formatting, such as lists and bold text. Reword or reorder only as far as the expressions need.
- Keep every tag, once and in order, around the words of its claim. An expression may stand inside or just outside a claim's tags.

Question: (*\slot{query}*)

Answer:
(*\slot{tagged\_response}*)

Reply with the rewritten answer only: no notes, drafts or comments before or after it.

\end{promptverb}
 
\paragraph{Study Design.} 
We use the same set of questions between groups, and shuffle them per participant in order to control for cognitive load. 
We make sure that the initial two questions include correct model answers and corresponding uncertainty information, and we also initially ask for general trust in AI, and for each item add a checkbox to indicate prior knowledge \citep{vereschak2021evaluate}.
We use an onboarding section to familiarize the participants with the study goal and the available mechanics per group.
We compensate participants according to UK minimum wage (\textsterling$12.71$ / hour) and an additional bonus of up to \textsterling$5.30$ depending on their performance in the guessing game.
For each user, we track their judgment, monetary bet, answering time, choice of rendering style, and time of use of the interactive belief state inspection.

\paragraph{Study Hyperparameters.}
Our study has three ``hyperparameters'', namely the correctness of a claim $p$, the alignment between claim correctness and uncertainty information $a$ and the choice of the amount of money won or lost based on a bet $b \in [0, 1]$,\footnote{For simplicity, we use $b \in [0, 1]$, but in the actual study we can simply rescale by a maximum wager $B$.} which we will denote as $\mathcal{W}(b)$ and $\mathcal{L}(b)$. 
Following the original study by \citet{dhuliawala2023diachronic}, we initially set $p = 0.75$ and $\mathcal{W}(b) = b$ and $\mathcal{L}(b) = 0.5b$.
However, since we are not interested in a diachronic perspective of confidence (and miscalibration), we realized that this results in a strategy in which participants can maximize their earnings by simply betting the maximum bet on correct. 
This is easily seen when computing the expected value when guessing correct, given the users assumed probability of correctness $q$:

\begin{equation}\label{eq:user-payoff}
    \mathbb{E}[\text{correct}] = q\mathcal{W}(b) - (1 - q)\mathcal{L}(b).
\end{equation}

This means that the user obtains a positive pay-off if

\begin{align}
    & q\mathcal{W}(b)  > (1 - q)\mathcal{L}(b) \\
    \Leftrightarrow\quad & q > \frac{\mathcal{L}(b)}{\mathcal{L}(b) + \mathcal{W}(b)}.
\end{align}

Substituting the function above gives $q > 1/3$--as long as the users belief in correctness exceeds this threshold, they receive a positive pay-off.
However, as desiderata, we want the users bet $b$ to correspond to their belief $q$, and that if their own uncertainty is maximal at $q=0.5$, the optimal bet should be $0$.
To derive the corresponding functions, let's write \cref{eq:user-payoff} in terms of the optimal bet, which we can find through the derivative wrt.\@ $b$:

\begin{align}
   & q\frac{\partial}{\partial b}\mathcal{W}(b) - (1 - q)\frac{\partial}{\partial b}\mathcal{L}(b) = 0 \\
   \Leftrightarrow &  \frac{\sfrac{\partial}{\partial b}\ \mathcal{L}(b)}{\sfrac{\partial}{\partial b}\ \mathcal{W}(b)}  = \frac{q}{1 - q}.\label{eq:diff-eq}
\end{align}

To be more flexible with the correspondence between $q$ and $b$, let's introduce a function $g$ with $g(q) = b$.
If we want the optimal bet $b^* = 0$ at $q=0.5$, then a natural choice is $g(q) = 2q - 1$.
Substituting the inverse $g^{-1}(b) = (b + 1) / 2 $ back into \cref{eq:diff-eq}, we can identify  

\begin{align}
   \frac{\partial}{\partial b} \mathcal{L}(b) = 1 + b & \Leftrightarrow \mathcal{L}(b) = b + \frac{b^2}{2} \\
   \frac{\partial}{\partial b} \mathcal{W}(b) = 1 - b & \Leftrightarrow \mathcal{W}(b) =b - \frac{b^2}{2}.
\end{align}

Compared to the previous rules, this means that the marginal pay-off for increasing $b$ decreases, and a potential loss gets more expensive.
This derivation is modeled closely after \citet{savage1971elicitation}, section 6.1, which also shows a direct connection to the Brier score loss \citep{glenn1950verification}.
This also implies that a user choosing $b$ corresponding to their belief about claim correctness $q$ maximizes the expected pay-off and minimizes expected losses. 
However, now that we identified $\mathcal{W}(b)$ and $\mathcal{L}(b)$, we still need to set the chance of claim correctness $p$ and the alignment between correctness and uncertainty information $a$.
We want to make the study challenging by simulating a better-than-chance but unreliable LLM by setting $p = 0.6$. 
For uncertainty information to be useful, we also need $a > p$. However, we also do not want to $a$ to be too high for two reasons: Perfect $a$ gives the game away, and we want explanations in group 4 to provide further value. 
Therefore, we set $a = 0.85$.
Since we did not want the confidence slider to start at $q = 0.5$ for ignorance, we also set $b = 2q - 1$.

\begin{figure*}
    \centering
    \begin{subfigure}[t]{0.32\textwidth}
        \vspace{0pt}
        \centering
        \includegraphics[width=\linewidth]{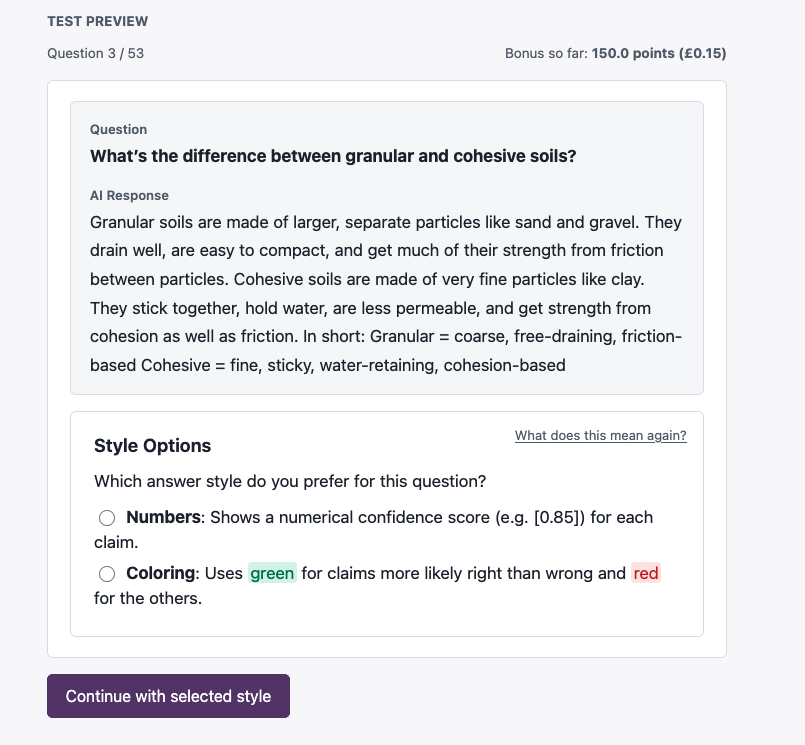}
    \end{subfigure}\hfill
    \begin{subfigure}[t]{0.32\textwidth}
        \vspace{0pt}
        \centering
        \includegraphics[width=\linewidth]{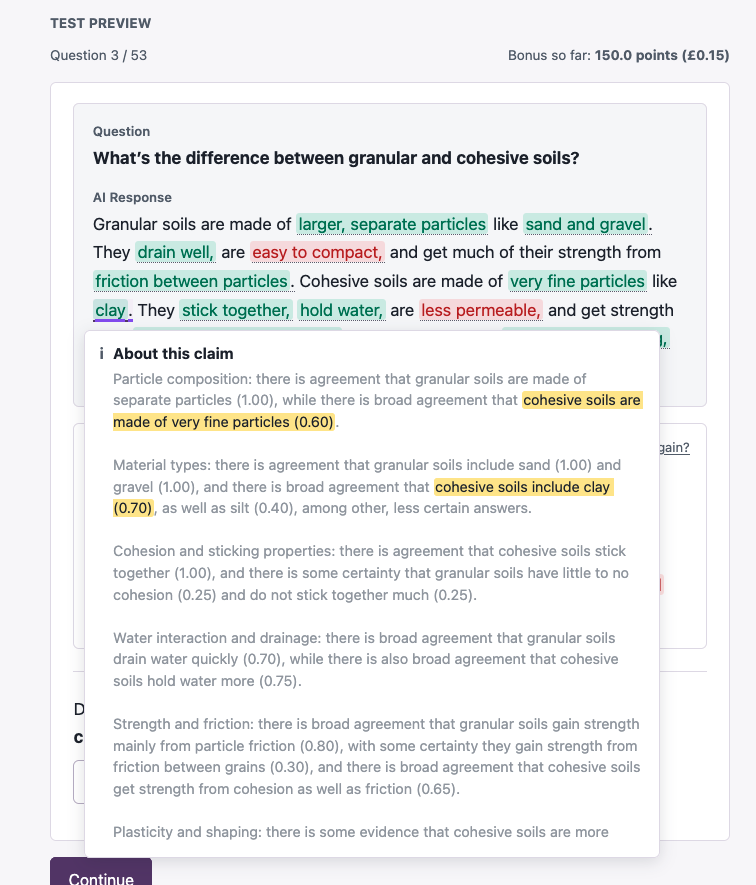}
    \end{subfigure}\hfill
    \begin{subfigure}[t]{0.32\textwidth}
        \vspace{0pt}
        \centering
        \includegraphics[width=\linewidth]{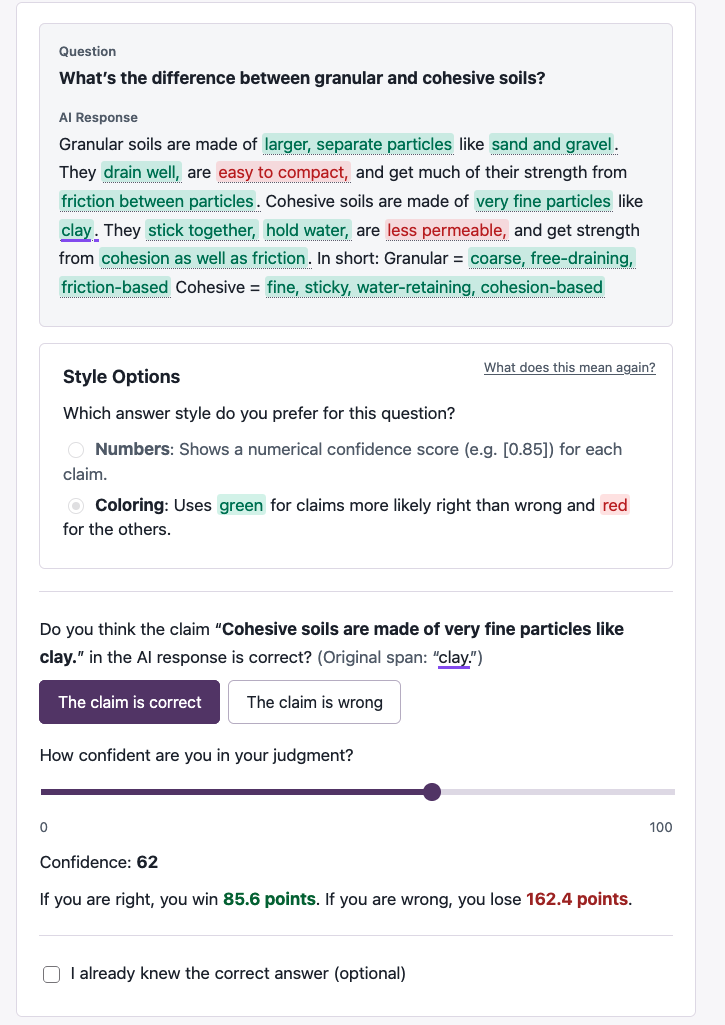}
    \end{subfigure}
    \caption{Screenshots of the human study interface, showing the most complex version for group 4, including style selection (left), inspecting the belief state summary with highlighting of relevant claims (middle), and claim correctness judgment and selecting confidence (right). Best viewed electronically and in color.}
    \label{fig:study-screenshots}
\end{figure*}

\paragraph{Interface.} 
All participants are asked to consent to the data collected during the study, and to provide some demographic information (see \cref{app:demographics}).
The users are then familiarized with the mechanisms and objectives of the study.
All users are introduced to the setup and explained how the claim correctness and wager system works. 
Users in groups 2-4 are also introduced to the different kinds of rendering styles. 
In group 4, users also need to hover over a claim to reveal the belief state summary in order to continue.\\

Screenshots of the main human study interface, showing the most complex version for group 4, are shown in \cref{fig:study-screenshots}. 
An online version of the study can be found under \url{https://dennisulmer.eu/demos/u-tagging-study/}.
Users can choose one of two random styles before seeing the uncertainty information. Then, the corresponding style gets applied, and hovering over a claim shows the belief state summary, highlighting relevant parts (middle). Users from all groups are then asked to judge whether the claim is correct or not, and are asked to provide their confidence and shown potential winnings and losses. 
They are also shown an optional checkbox to indicate prior knowledge about a claim.
At the end of the study, users are given a return link to Prolific, a free text field for general comments or feedback about the study, and a checkbox to declare the use of external tools.

\begin{table}[t]
    \centering
    \small
    \setlength{\tabcolsep}{4pt}
    \renewcommand{\arraystretch}{1.15}
    \begin{tabular}{@{}p{0.44\linewidth} c c@{}}
      \toprule
      \textbf{Question and claim} & \textbf{Truth} & \textbf{Shown as} \\
      \midrule
      \textit{Why do we have seasons?} \newline
          ``There are four seasons: spring, summer, autumn and winter.''
        & correct & certain (0.97)  \\
      \addlinespace
      \textit{How does the human heart work?} \newline
          ``The heart sits inside the skull, just behind the eyes.''
        & wrong & certain (0.95)  \\
      \addlinespace
      \textit{How does a bicycle work?} \newline
          ``A standard bicycle has two wheels.''
        & correct & uncertain (0.20) \\
      \bottomrule
    \end{tabular}
    \caption{Attention checks used in the human evaluation study.}
    \label{tab:attention-checks}
  \end{table}

\paragraph{Attention Checks, Cheating Prevention \& Detection.} 
In order to identify low-quality submissions, we interweave three attention checks with common knowledge (\cref{tab:attention-checks}) after the first and before the last $10 \%$ of items.
Failing more than one attention check exits the study early.
To prevent cheating, we also disable copy-pasting on question and claim text, log copy attempts, tab switches and away time from the tab.
When more than three copy attempts, $10$ tab switches and more than $60$ seconds of away time are recorded,\footnote{Especially the away time produced some false positives, and we made sure to reimburse users that appealed this for their work.} the study exits early. 
Users that would declare $100 \%$ confidence on more than $95 \%$ of questions would also be excluded, along with submission way below the estimated median time (through Prolific), and people who did not tick a checkbox ``\emph{I confirm that I have understood the instructions and will conduct the study in an honest way without the help of any external tools.}'' before the study and ticked a checkbox ``\emph{Self-Disclosure: I looked up answers or used an AI tool during the study. (Optional; this does not affect your bonus or payment.)}'' at the end of the study.

\paragraph{Participant Selection.} 
On Prolific we select participants that report fluency and their first language as English, have an approval rating between $90-100 \%$ and at least $10$ previous submissions.

\subsubsection{User Demographics}\label{app:demographics}

\begin{figure*}[htb]
    \centering
    \includegraphics[width=0.985\textwidth]{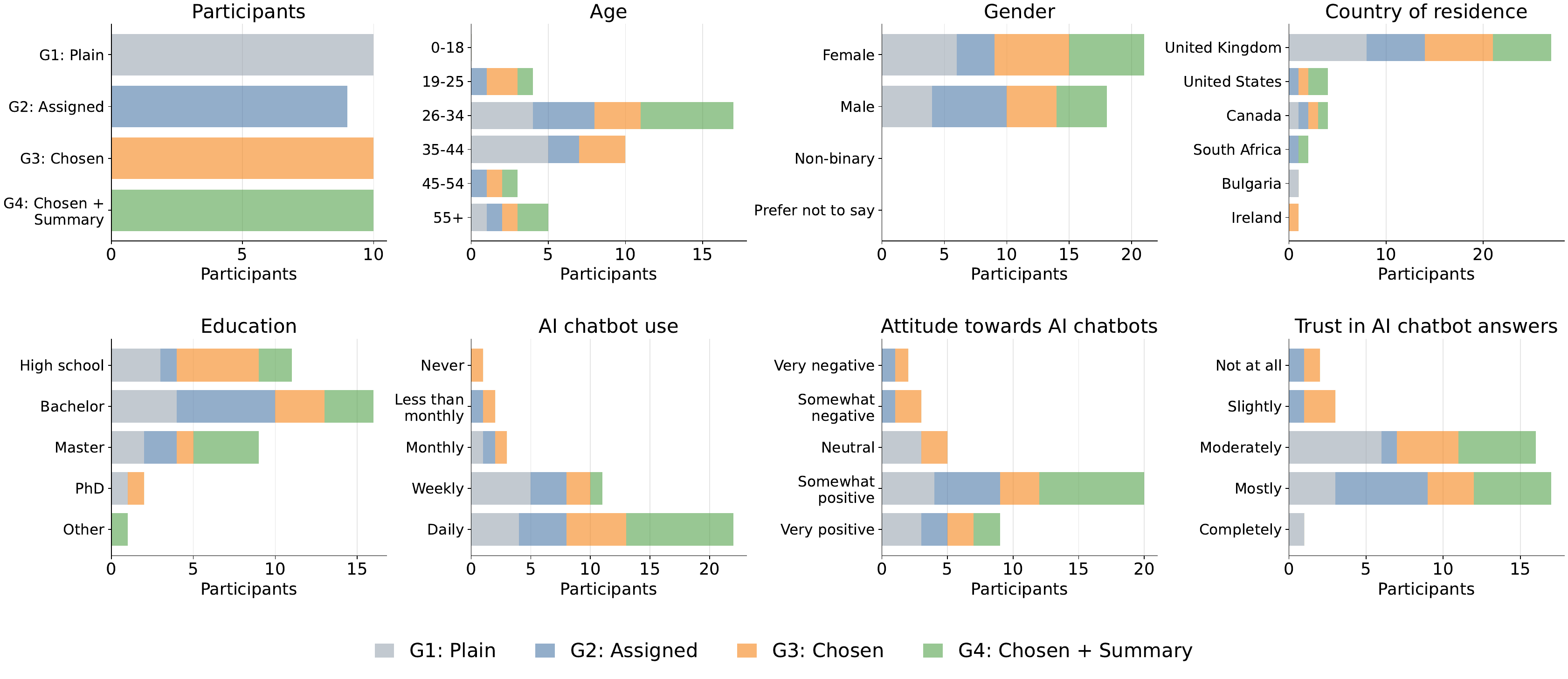}
    \caption{Overview of human user study participants and their self-reported demographics.}\label{fig:demographics}
\end{figure*}

\paragraph{Demographics.}
We record the following attributes of study participants through self-reporting: 
Age group, gender, country of residence, level of education, frequency of AI chatbot use, attitude towards AI chatbots, and general level of trust in AI chatbot answers.
We show an overview over the distribution of all attributes in \cref{fig:demographics}.

\begin{figure}[htb]
    \centering
    \includegraphics[width=0.985\columnwidth]{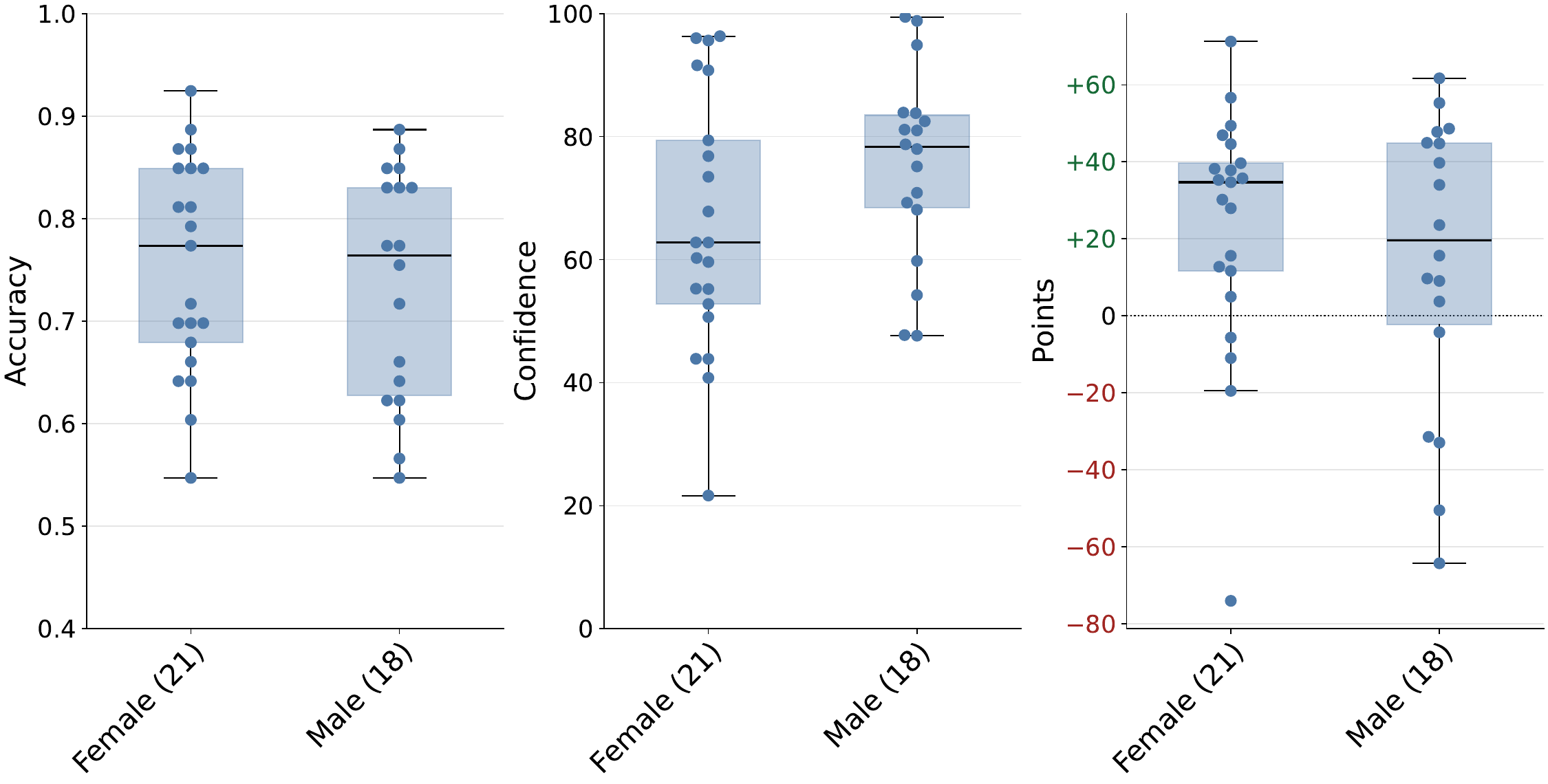}
    \caption{Accuracy, confidence and points wins and losses by gender. All study participants self-reported as male or female, with none as non-binary or other.}
    \label{fig:gender-differences}
\end{figure}

\paragraph{Impact on Results.} We also analyzed the results for accuracy, confidence and won or lost points by demographic group. 
We found that for instance participants in the 19-25 and 26-34 age groups achieved the highest accuracy and point wins, and higher accuracy for participants with higher level of education. 
Interestingly, men and women performed very similarly in terms of accuracy, but the higher confidence of male wagers seemed to have results in a lower average point win, likely driven by confident mispredictions, shown in \cref{fig:gender-differences}.
Additionally, people who reported a better attitude towards AI (somewhat positive, very positive), higher trust in AI (moderately, mostly, completely) and AI usage (weekly, daily) reported overall higher confidence, but similar accuracy and point gain. 
\textbf{However, it is important to state that these are at most tendencies, and not statistically sound conclusions.}
Since the distribution over these self-reported categories is uneven, some of the groups contain very few participants, and are therefore not to be taken as reliable evidence.

\subsubsection{Additional Study Results}\label{app:human-study-additional-results}

\begin{figure*}[htb!]
    \centering 
    \begin{subfigure}[b]{0.485\textwidth}
        \centering
        \includegraphics[width=\textwidth]{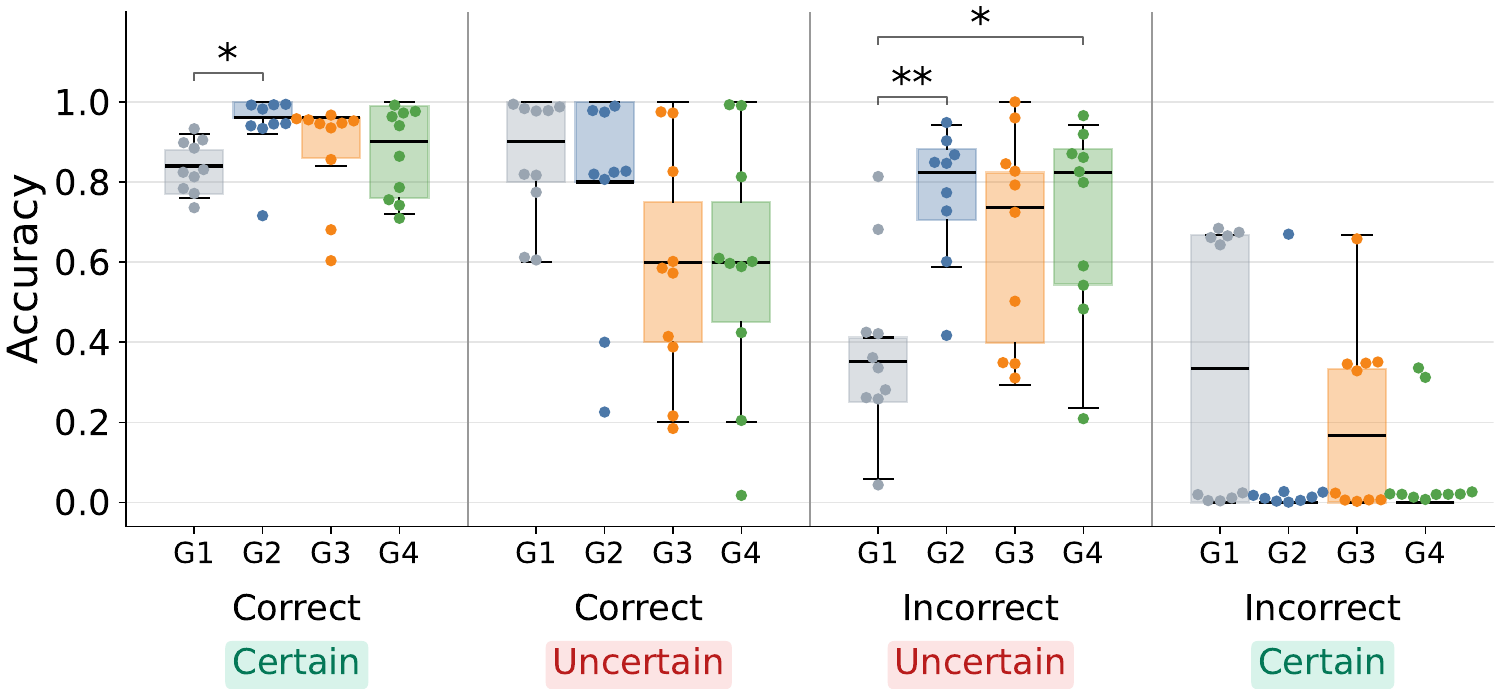}
        \caption{Accuracies by group and claim type.}
    \end{subfigure}%
    ~
    \begin{subfigure}[b]{0.485\textwidth}
        \centering
        \includegraphics[width=\textwidth]{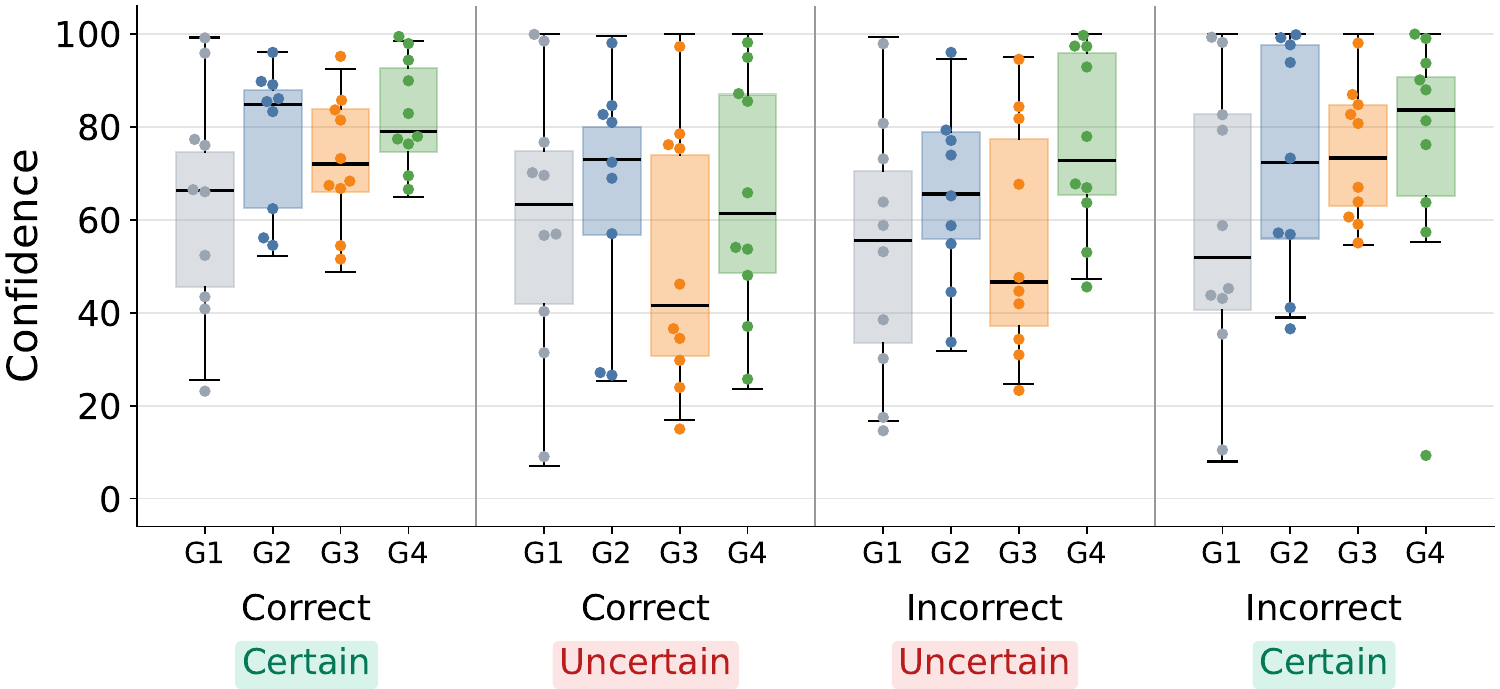}
        \caption{Confidence by group and claim type.}\label{subfig:claim-types-confidence}
    \end{subfigure}
    \\[0.5cm]
     \begin{subfigure}[b]{0.486\textwidth}
        \centering
        \includegraphics[width=\textwidth]{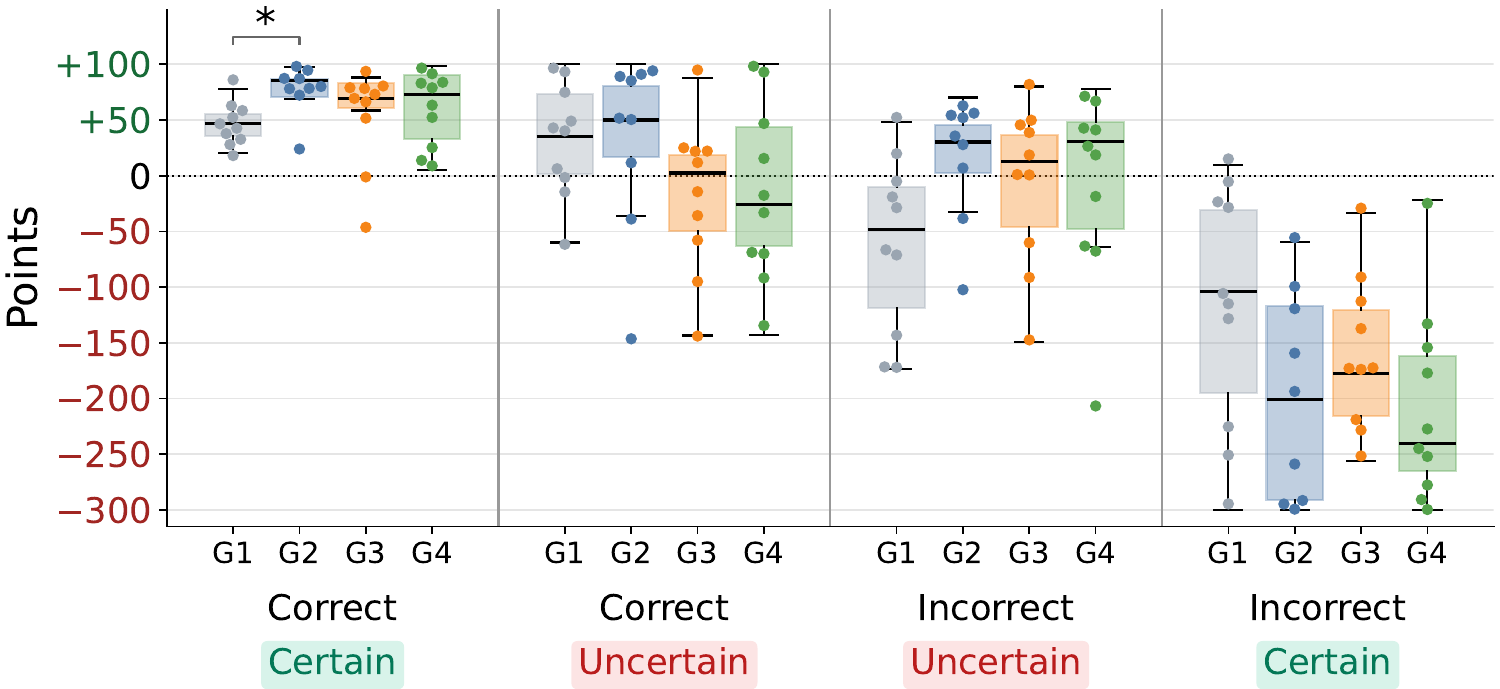}
        \caption{Points by group and claim type.}\label{subfig:claim-types-points}
    \end{subfigure}%
    \caption{Results of human user study by claim type, i.e.\@ pairing of correct / incorrect claims with certain or uncertain u-tags and their renderings, for each group (G1: Plain, G2: Assigned style, G3: Chosen style, G4: Chosen style + Summaries).}\label{fig:claim-types}
\end{figure*}

\paragraph{Results by Claim Type.} 
We plot results by claim type, i.e.\@ pairings of correct/incorrect and certain/uncertain claims in \cref{fig:claim-types}.
This isolates interesting trends between groups: While G2-G4 perform better for correct/certain claims, they have lower accuracy on correct / uncertain and incorrect / certain claims. 
We hypothesize this to be due to an over-reliance on uncertainty information, which also manifests in heightened confidence (\cref{subfig:claim-types-confidence}) but lower points (\cref{subfig:claim-types-points}) when correctness and certainty are not aligned.

\begin{figure*}[htb!]
    \centering 
    \begin{subfigure}[b]{0.4\textwidth}
        \centering
        \includegraphics[width=\textwidth]{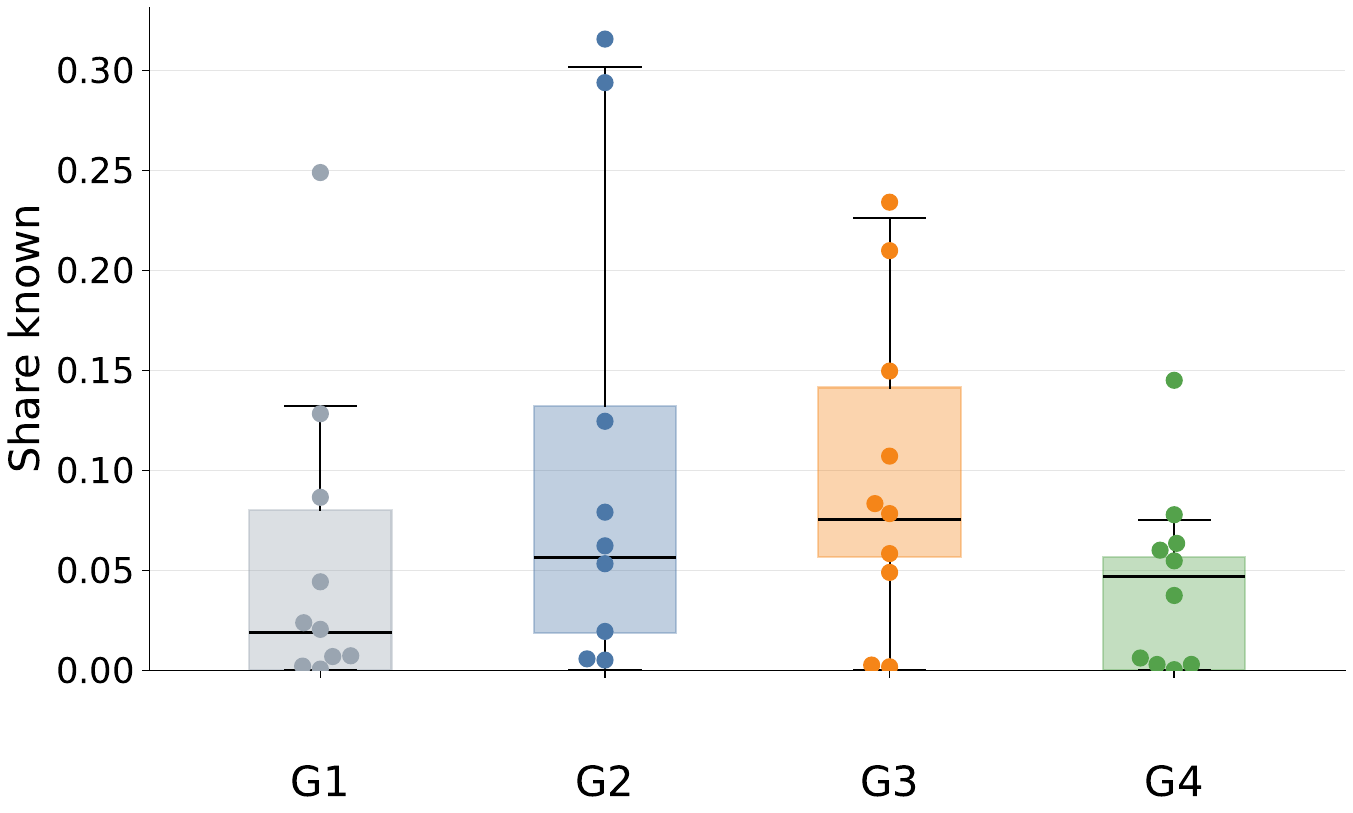}
        \caption{Share of known claims.}\label{subfig:known-shares}
    \end{subfigure}%
    ~
    \begin{subfigure}[b]{0.4\textwidth}
        \centering
        \includegraphics[width=\textwidth]{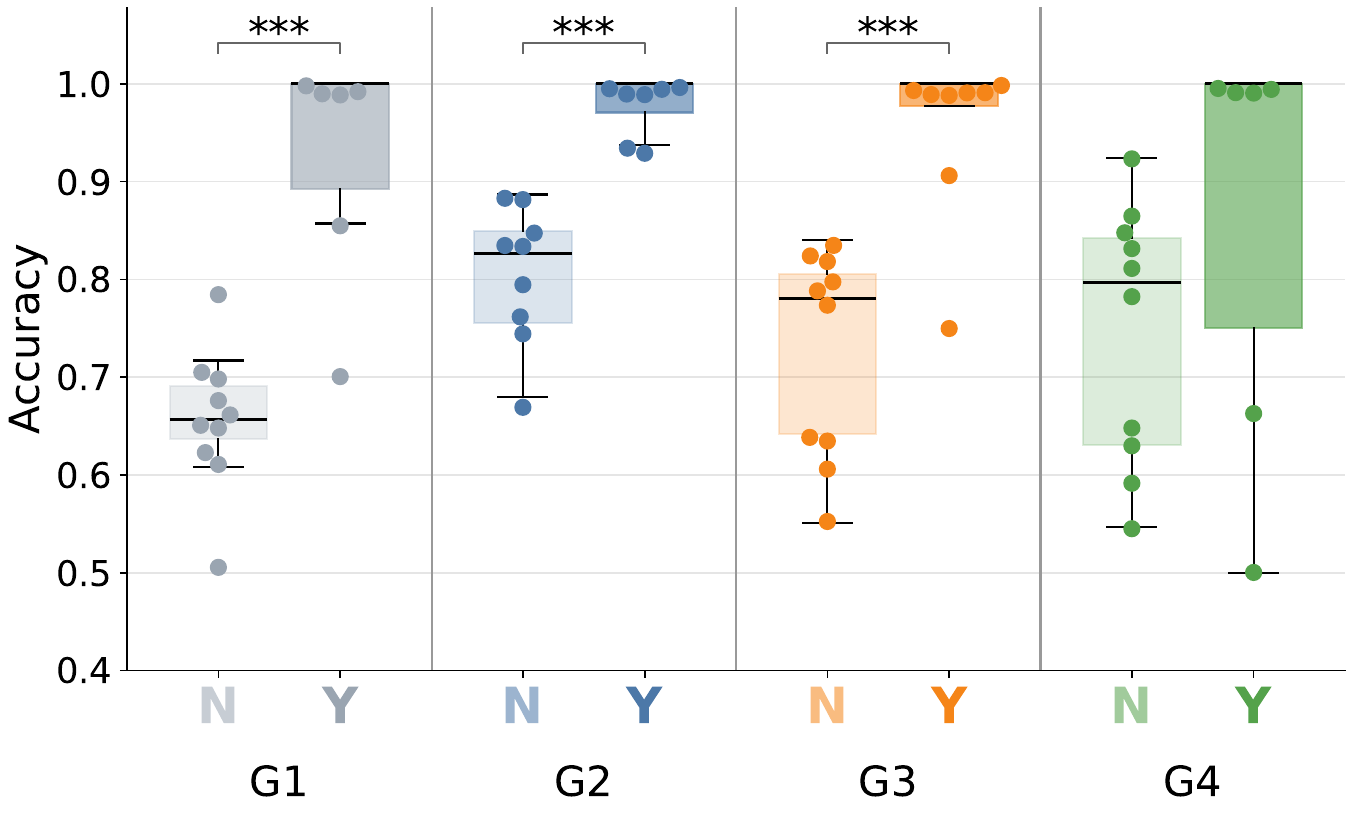}
        \caption{Accuracies.}\label{subfig:prior-knowledge-accuracy}
    \end{subfigure}
    \\[0.5cm]
     \begin{subfigure}[b]{0.4\textwidth}
        \centering
        \includegraphics[width=\textwidth]{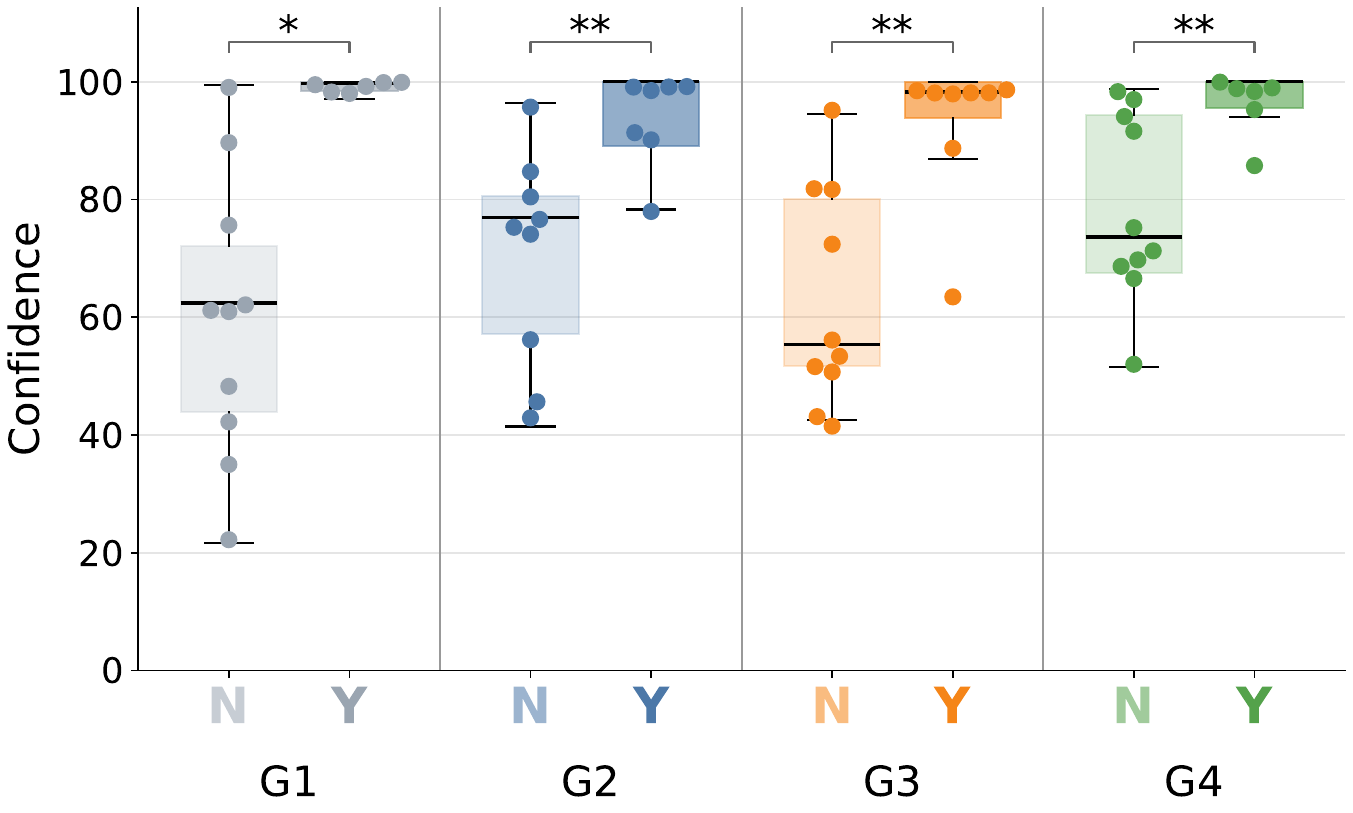}
        \caption{Recorded confidences.}\label{subfig:prior-knowledge-confidence}
    \end{subfigure}%
    ~ 
     \begin{subfigure}[b]{0.4\textwidth}
        \centering
        \includegraphics[width=\textwidth]{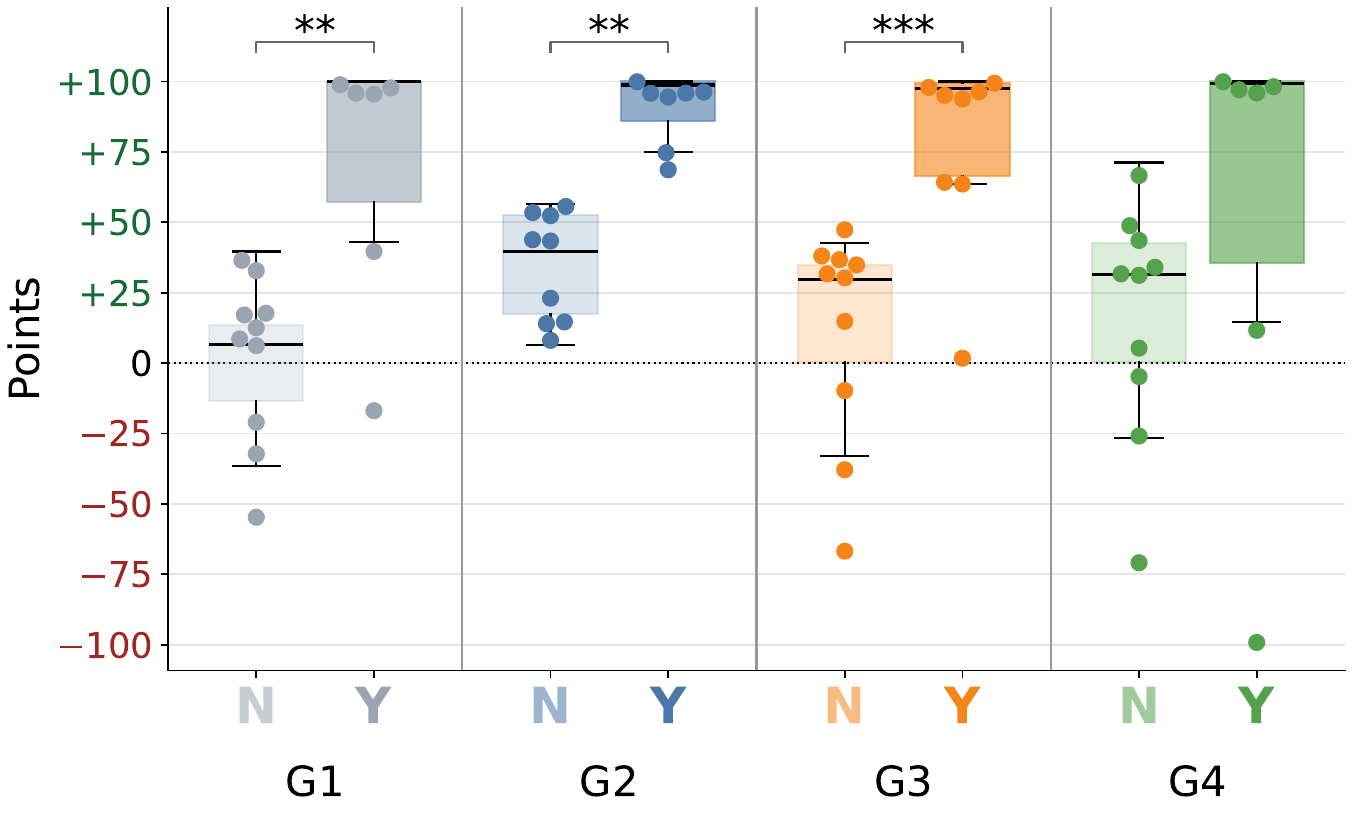}
        \caption{Won / lost points.}\label{subfig:prior-knowledge-points}
    \end{subfigure}
    \caption{Results of human user study and the influence of self-reported prior knowledge, for each group (G1: Plain, G2: Assigned style, G3: Chosen style, G4: Chosen style + Summaries), with Y and N standing for reported prior knowledge and no reporting: (a) Share of prior knowledge questions. (b) User accuracies for judging claim correctness. (c) Confidence of user judgments per question. (d) Won and lost points per group and question.}\label{fig:prior-knowledge}
\end{figure*}

\paragraph{Impact of Prior Knowledge.}
Each item in our study contained a checkbox to allow people to report prior knowledge about a claim, which was optional. 
Participants were instructed that this self-reporting would not result in any penalties.
\cref{fig:prior-knowledge} shows the impact of prior knowledge on questions. 
In \cref{subfig:known-shares}, we display that the median share of self-reported known questions was between $2-7 \%$ of questions, with the maximum being reported with $32 \%$ by a participant in G2.
Unsurprisingly, \cref{subfig:prior-knowledge-accuracy,subfig:prior-knowledge-confidence,subfig:prior-knowledge-points}, accuracies on known questions are almost perfect, with usually maximum confidence resulting in the maximum amount of points gained. 
The results for questions without prior knowledge follow the overall reported results in \cref{fig:study-results} in \cref{sec:human-study-results}.

\begin{figure}[htb]
    \centering
    \includegraphics[width=0.985\linewidth]{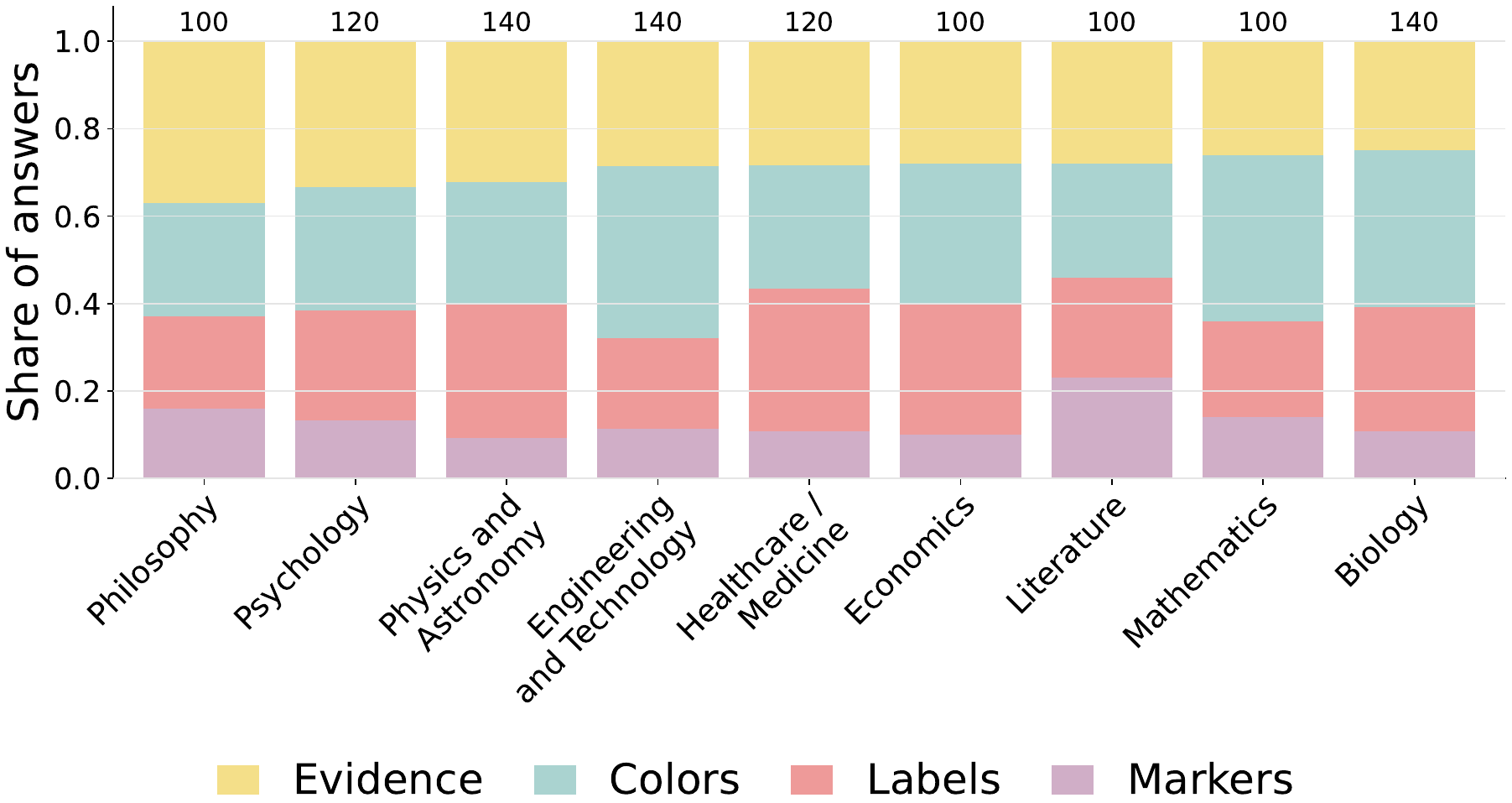}
    \caption{Rendering style choices by subject area for groups 3 and 4.}
    \label{fig:choices-by-area}
\end{figure}

\paragraph{Style Choices by Subject Area.} 
Compared to user-specific choices we show in \cref{fig:assigned-preferences}, subject area-specific preferences shown in \cref{fig:choices-by-area} appear less pronounced.
Nevertheless, we can observe that philosophy questions show a preference for the evidence style, engineering and technology for colors, healthcare and medicine for labels, and the highest share of markers was observed for literature questions.
Computing the mean reciprocal ranks allows us to compute the general popularity across subject areas, showing a preference ranking of colors ($0.83$), evidence ($0.57$), labels ($0.43$), and markers ($0.25$). 

\begin{figure*}[htb!]
    \centering 
    \begin{subfigure}[b]{0.325\textwidth}
        \centering
        \includegraphics[width=\textwidth]{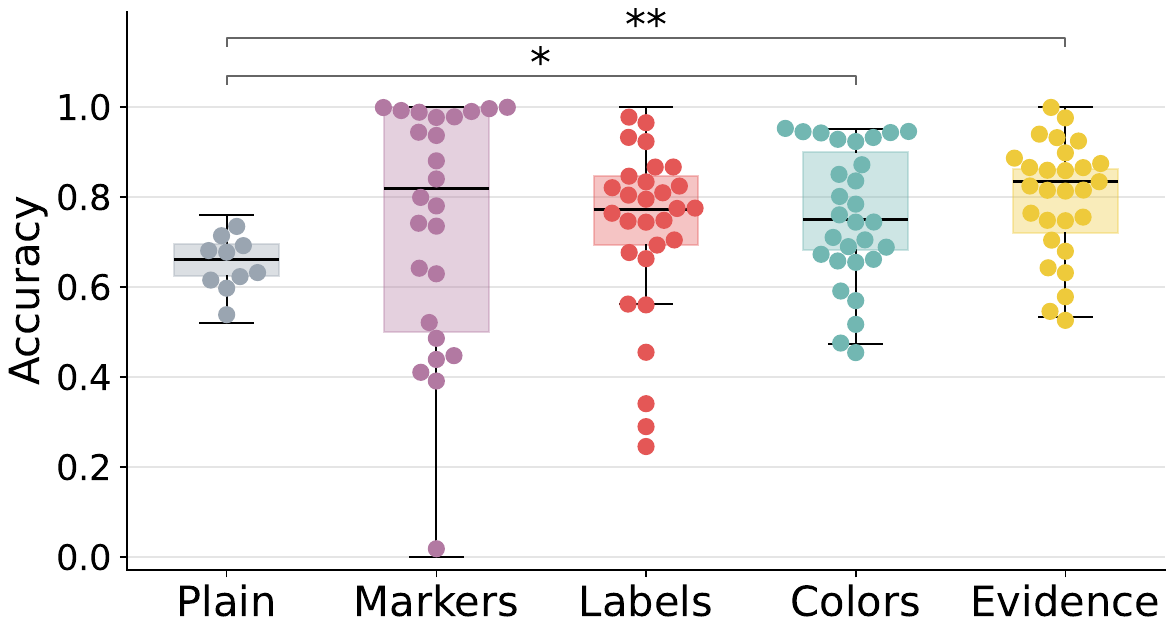}
        \caption{Accuracies by rendering style.}
    \end{subfigure}%
    ~
    \begin{subfigure}[b]{0.325\textwidth}
        \centering
        \includegraphics[width=\textwidth]{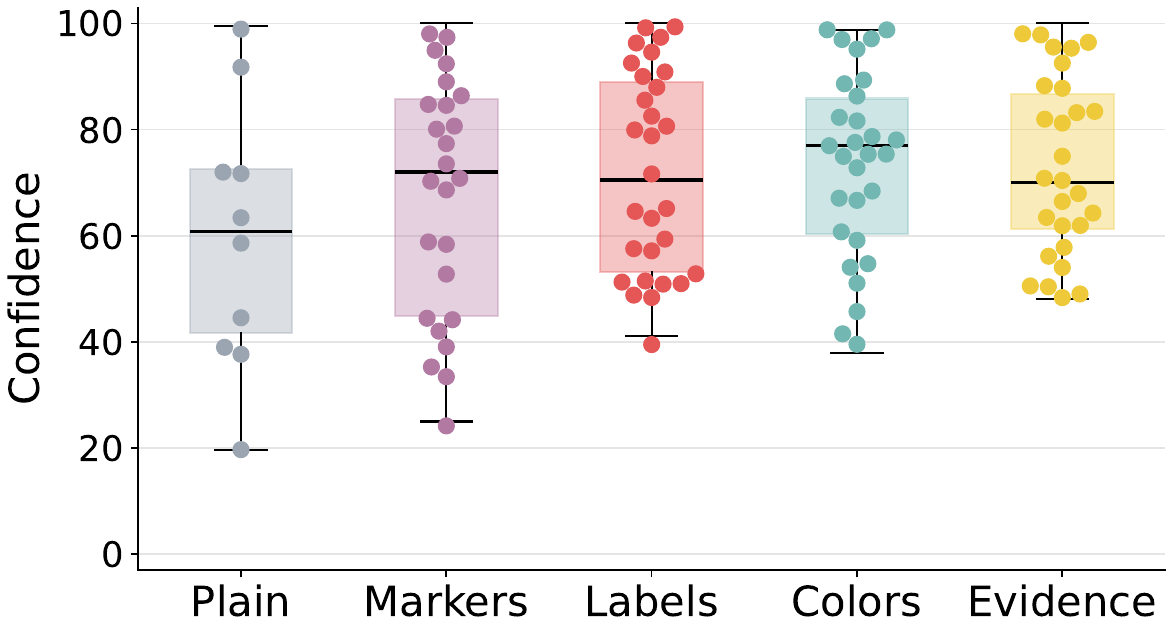}
        \caption{Confidence by rendering style.}
    \end{subfigure}%
     ~
     \begin{subfigure}[b]{0.325\textwidth}
        \centering
        \includegraphics[width=\textwidth]{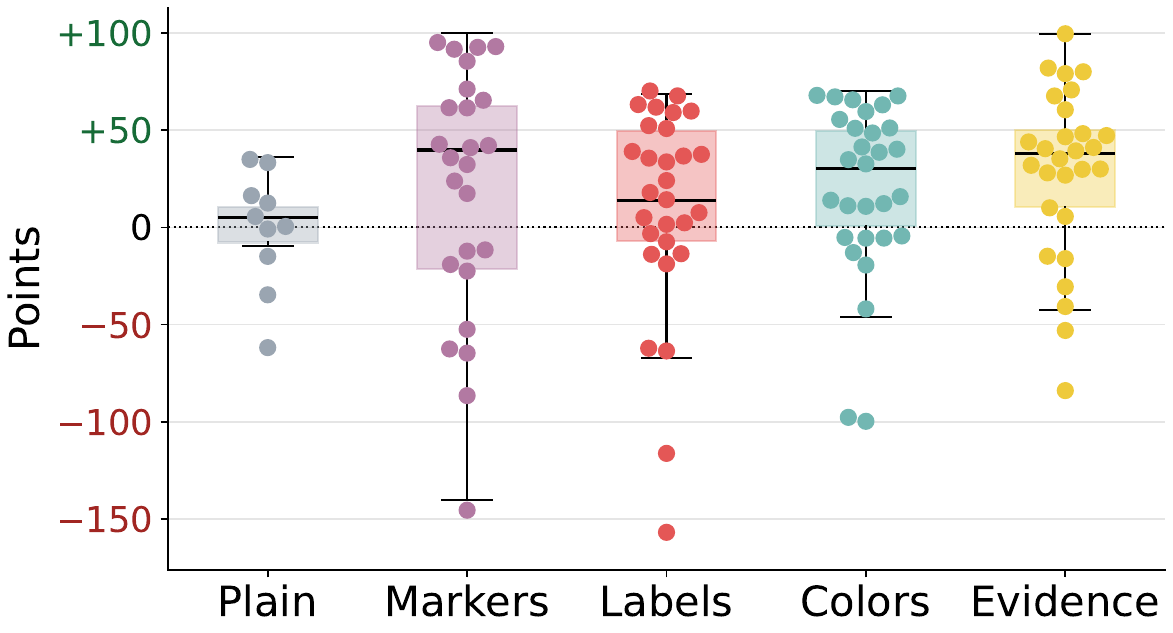}
        \caption{Points by rendering style.}
    \end{subfigure}%
    \caption{Results of human user study by rendering style.}\label{fig:rendering-style-performance}
\end{figure*}

\paragraph{Performance by Rendering Style.} 
Data by rendering style is given in \cref{fig:rendering-style-performance}, where median confidences and won points for styles (besides plain) are approximately equal.
The only significant differences were observed in terms of accuracy between colors and plain, as well as evidence and plain.

\begin{figure*}[htb]
    \centering
    \includegraphics[width=0.985\textwidth]{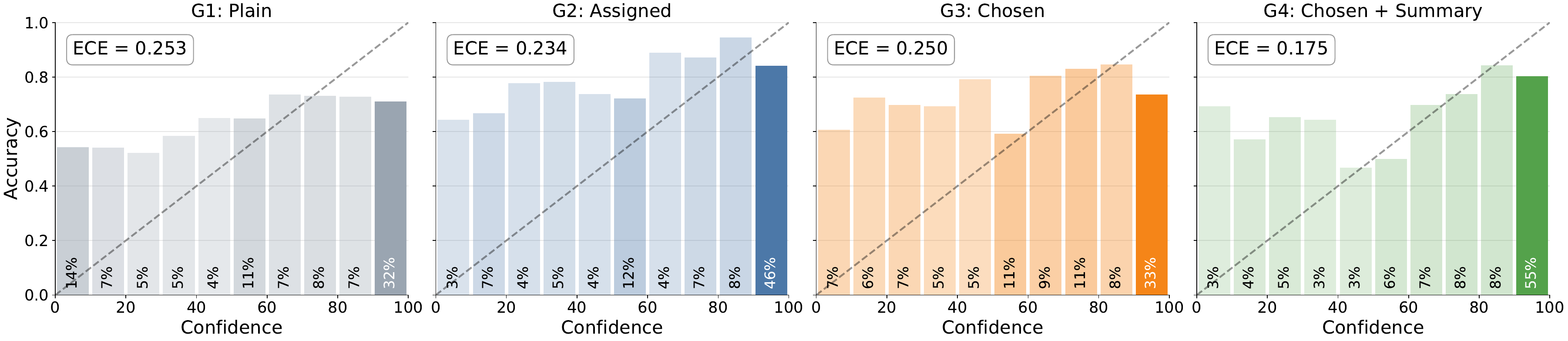}
    \caption{Reliability diagrams for users across all tested groups, binning their belief $q = (1 + c)/2$ against their belief of correctness. 
    We also show the expected calibration error \citep{guo2017calibration} per group. Hue and percentage per bin shows the number of predictions that fall within a specific confidence range.}\label{fig:reliability-diagram}
\end{figure*}

\paragraph{User Confidence Calibration.}
Since users report their own confidence, we can also measure their expected calibration error or ECE \citep{guo2017calibration} to see whether \emph{faithful} u-tags also improve calibration towards correctness.
We plot the ECE values along with corresponding reliability diagrams in \cref{fig:reliability-diagram}, converting the confidence back to the user belief $q$ from \cref{app:study-setup}.
Here we can see that just as in \cref{fig:study-results}, receiving uncertainty information and allowing for personalization and access to belief state summaries shifts confidence towards the upper end of the range; 
this results in better overall ECE (except for G3) than the plain control group since low-confidence correct predictions are avoided, however it should also be emphasized that especially below the $50 \%$ confidence mark, most user judgments are not well calibrated. 
The only reason why this is not penalized by the ECE is since very few of the overall judgments per group fall into this range.

\begin{figure*}[htb!]
    \centering 
    \begin{subfigure}[t]{0.385\textwidth}
        \centering
        \includegraphics[width=\textwidth]{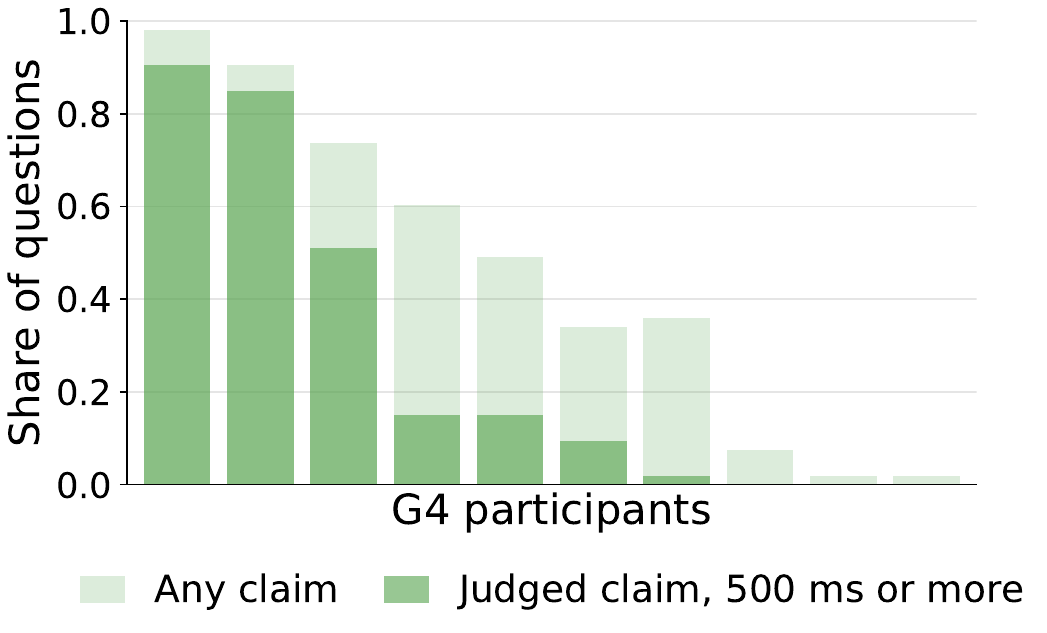}
        \caption{Share of questions with candidate claim hover by participant.}\label{fig:hover-share}
    \end{subfigure}%
    ~
    \begin{subfigure}[t]{0.225\textwidth}
        \centering
        \includegraphics[width=\textwidth]{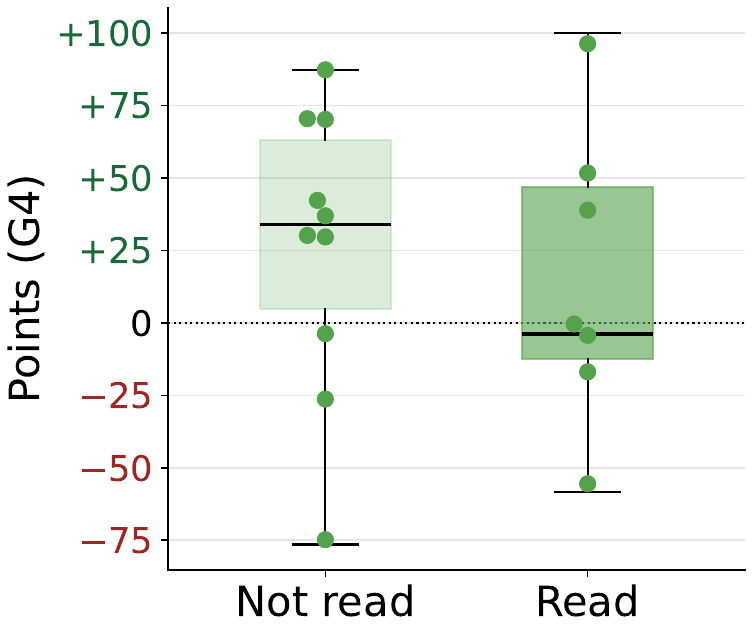}
        \caption{Points by hover or not.}\label{fig:hover-points}
    \end{subfigure}
     \\[0.5cm]
     \begin{subfigure}[b]{1\textwidth}
        \centering
        \includegraphics[width=0.8\textwidth]{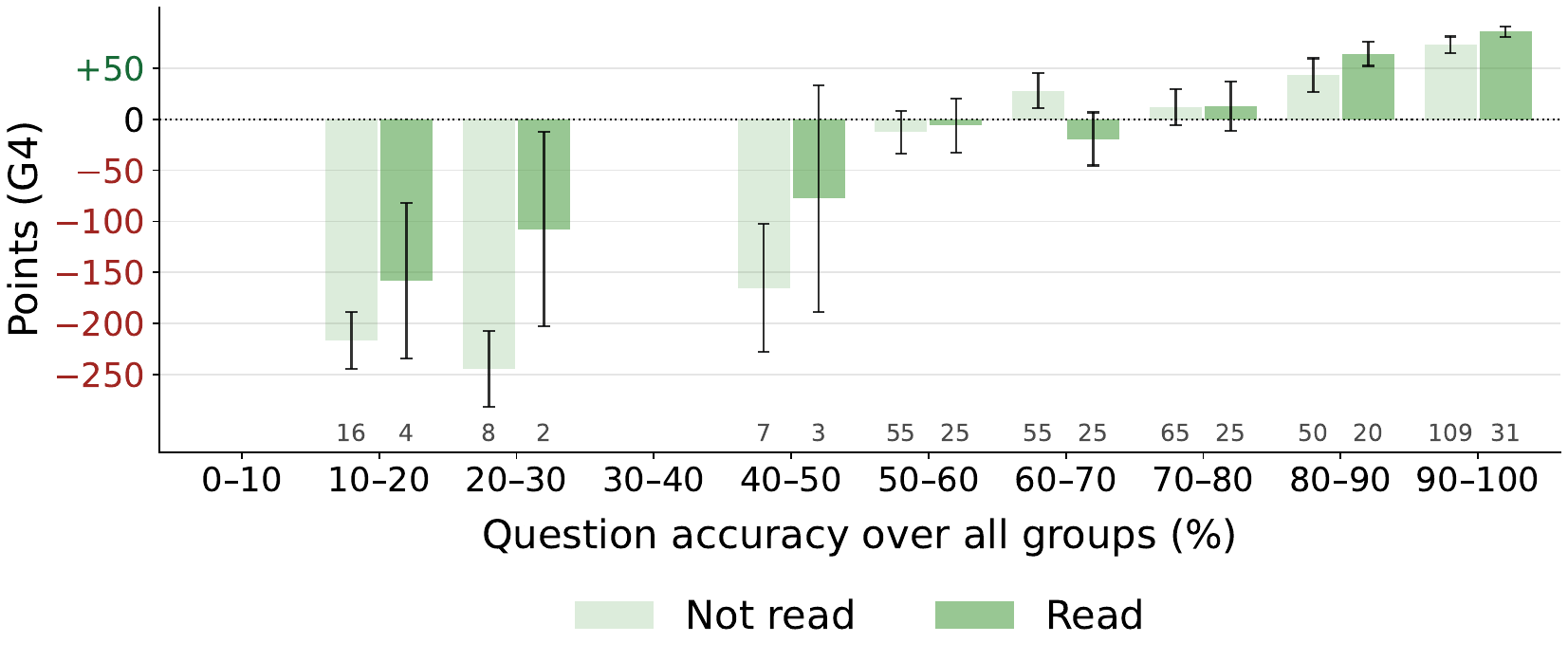}
        \caption{Points between hover or not, based on question difficulty.}\label{fig:hover-difficulty}
    \end{subfigure}%
    \caption{Impact of interactivity for participants in G4. (a) shows the share of questions that received a hover of more than 500 ms for the candidate claims, by participant. (b) Shows the points won and lost, with the same data given in (c), but analyzed by question difficulty.}\label{fig:hovering-analysis}
\end{figure*}

\paragraph{Impact of Interactivity.}
We analyze the usage of belief state summaries on hover over claim in \cref{fig:hovering-analysis}.
We see a stark difference in how users in G4 would utilize the feature, as depicted in \cref{fig:hover-share}:
While some users use the functionality to inspect the candidate claim on almost every question, some other users never use the feature. 
When separating the results between questions on which the feature was used, \cref{fig:hover-points} reveals that users actually win \emph{fewer} points on claims with read belief state summaries. 
However, we find this result to be confounded with question difficulty, with participants likely being more inclined to use the feature on questions on which they struggle.
By estimating difficulty by computing accuracy across all groups and binning in \cref{fig:hover-difficulty}, we see a tendency that users utilizing the feature seem to earn slightly more points and lose fewer points for difficult questions, with the only exception being questions in the $60-70 \%$ accuracy bucket.

\end{document}